%% file: main.tex
\documentclass[11pt,letterpaper]{article}
\usepackage{amsmath,amsfonts,amssymb,amsthm}
\usepackage{deepthink}
\usepackage{natbib}
\setcitestyle{authoryear,round,citesep={;},aysep={,},yysep={;}}

\input{math_commands.tex}

\renewcommand{\eqref}[1]{\textup{(\ref{#1})}}

\usepackage{hyperref}
\hypersetup{colorlinks=true, urlcolor=DTAccent, linkcolor=., citecolor=.}
\usepackage{url}
\usepackage{booktabs}
\usepackage{graphicx}
\usepackage{cleveref}
\usepackage{enumitem}
\usepackage{caption}
\usepackage{wrapfig}
\usepackage[most]{tcolorbox}
\usepackage{diagbox}
\usepackage{multirow}
\usepackage{needspace}
\usepackage{colortbl}
 \usepackage{amssymb}

\usepackage{amsthm,placeins}

\tcbset{paperbox/.style={unbreakable}}
\newtheorem{theorem}{Theorem}
\newtheorem{lemma}[theorem]{Lemma}
\newtheorem{proposition}[theorem]{Proposition}
\newtheorem{corollary}[theorem]{Corollary}
\theoremstyle{definition}

\newtheorem{observation}{Observation}
\theoremstyle{plain}
\tcolorboxenvironment{theorem}{paperbox}
\tcolorboxenvironment{lemma}{paperbox}
\tcolorboxenvironment{proposition}{paperbox}
\tcolorboxenvironment{corollary}{paperbox}
\tcolorboxenvironment{assumption}{paperbox}
\tcolorboxenvironment{observation}{paperbox}

\theoremstyle{remark}
\newtheorem{remark}{Remark}
\theoremstyle{plain}

\title{Raster or Random? Let the Data Decide}

\authorblock{
  \href{https://shilianghe007.github.io/}{\textbf{Lianghe Shi}}\textsuperscript{\textdagger},
  \href{https://reengh1.github.io/}{\textbf{GuangChen Li}}\textsuperscript{\textdagger},
  \href{https://www.huijiezh.com/}{\textbf{Huijie Zhang}},
  \href{https://umjiayx.github.io/}{\textbf{Yixuan Jia}},
  \href{https://qingqu.engin.umich.edu/}{\textbf{Qing Qu}}%
  \hfill{\scriptsize\color{gray}\textsuperscript{\textdagger}\,Joint first authors}
}
\affiliation{Department of Electrical Engineering and Computer Science, University of Michigan, Ann Arbor, USA}
\correspondence{Lianghe Shi (\href{mailto:lhshi@umich.edu}{lhshi@umich.edu})}
\authornote{}
\resources{\href{https://github.com/shilianghe007/RasterOrRandom}{Code}~|~\href{https://shilianghe007.github.io/raster-or-random/}{Project Page}}
\date{December 15, 2026}
\headerlogo{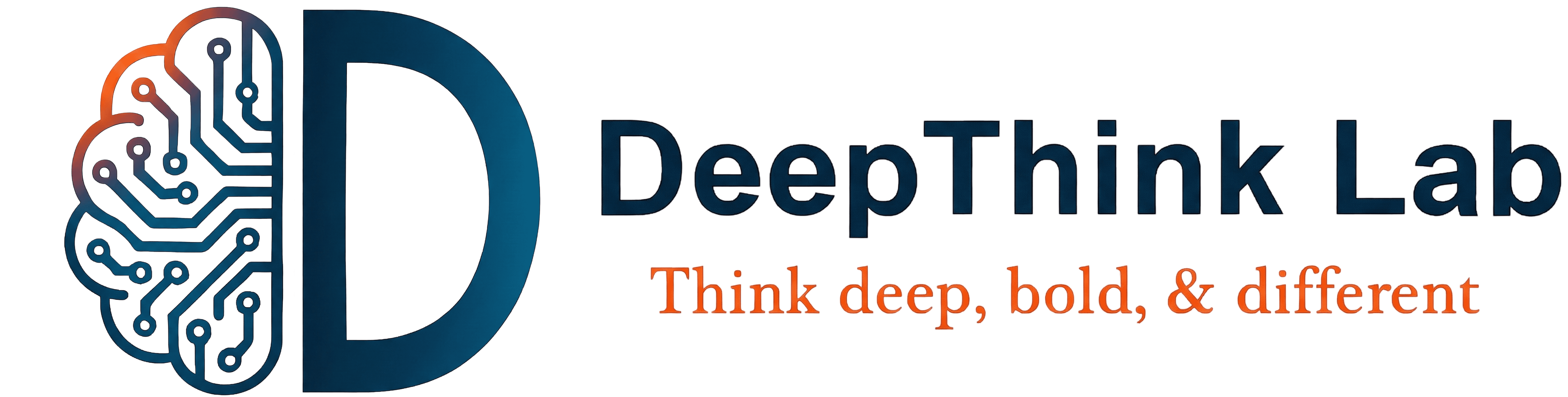}{https://deepthink-umich.github.io}

\abstracttext{
The choice between autoregressive (AR) and masked diffusion models is one of the most consequential design decisions in generative modeling, and at its core is a difference in generation order: AR models generate tokens in a fixed sequential order, masked diffusion models in random order. Yet this choice is still made by convention and trial and error, because what determines the best order remains unclear. In this work, we show that the answer lies in the dependency structure of the data. We introduce a unified framework that makes order the only variable: a shared causal-attention architecture takes the token order as an explicit input, holds everything else fixed, and decouples the training order from the inference order. This enables a controlled comparison that most prior work, which varies the attention pattern, training objective, and decoding schedule simultaneously, does not make. We complement real data with linear dynamical systems (LDS) and their shuffled counterparts, controlled proxies whose dependencies are aligned or misaligned with the token order. Across modalities, the AR order wins on language and ordinary LDS, whereas random order wins on images and shuffled LDS: the best order is the one matched to the dependency structure of the data. Decoupling training from inference further reveals two distinct mechanisms: during training, order diversity acts as data augmentation on image-like data but not on language; during inference, scattered orders prevent the accumulation of distribution shift along the generation trajectory. An information-theoretic analysis on LDS explains how the augmentation benefit depends on the dependency structure. Together, these results explain why AR models dominate language while diffusion-style models excel on images, and they turn the choice of generation order from an empirical heuristic into a principled design decision for new modalities.

}

\begin{document}

\makeDeepthinkHeader

\vspace{-6pt}
\noindent
\begin{minipage}{\linewidth}
\centering
\includegraphics[width=0.9\linewidth]{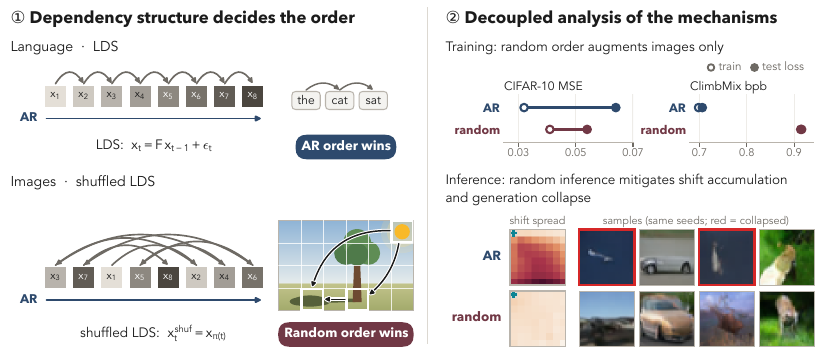}
\captionsetup{font=small,skip=3pt}
\captionof{figure}{\textbf{Overview.} \textbf{Left:} the dependency structure of the data (arrows) decides which order wins. In language and LDS, dependencies are sequential and AR order wins; in images and shuffled LDS, they link distant tokens (e.g., the sun and the trunk determine the shadow) and random order wins. \textbf{Right:} order plays different roles in training and inference. \emph{Training:} random order narrows the train--test gap on CIFAR-10, but not on ClimbMix, where there is almost no gap. \emph{Inference:} one random-order model is sampled in both orders; ``shift spread'' shows how perturbing one token (``+'') affects later tokens (\Cref{sec:emp-infer}). In AR order the shift accumulates and some samples collapse into near-constant images; random order mitigates both.
}
\label{fig:teaser}
\end{minipage}

\section{Introduction}

Autoregressive (AR) models and masked diffusion models are the two leading paradigms for generative modeling, and both achieve strong performance on images and language. Yet when and why one outperforms the other remains an open question, and without an answer, the choice of paradigm for a given modality rests on convention and costly trial and error. Resolving it would reveal which design choices actually drive performance, and provide principled guidance as generative models expand to new modalities. Prior work has compared the two paradigms along several axes, including decoding efficiency~\citep{feng2025mdmtheory,li2024promises,zhang2026genorder}, sample efficiency, scaling~\citep{fraij2025doubledescent,vonrutte2025scaling}, and downstream capabilities such as planning and reasoning~\citep{ye2024beyond,ni2026flexibility}. These comparisons, however, leave untouched the most basic distinction between the two: the generation order. AR models follow a fixed left-to-right order, whereas masked diffusion models reveal tokens progressively in flexible, often random orders. Order determines which dependencies a model can exploit at each generation step, and prior studies have observed that different modalities may favor different orders~\citep{fan2025fluid,xue2026any}, but these observations have not been explained. This raises a fundamental question:

\begin{tcolorbox}[paperbox]
\centering
   How does the order interact with the intrinsic dependency structure of a data modality, and to what extent can this interaction explain the relative strengths of each paradigm?
\end{tcolorbox}
Intuitively, the sequential structure of text may favor left-to-right generation, whereas the spatial dependencies of images, which lack a privileged one-dimensional order, may favor more flexible generation orders. However, addressing this question is challenging because the generation order is intertwined with many other choices in training and inference. Existing AR and masked diffusion methods differ in attention mechanisms, architectures, and training procedures, making it difficult to isolate the effect of the generation order. Moreover, cross-modality comparisons introduce additional confounding factors, including data scale, dimensionality, and distribution. Therefore, empirically observed performance differences cannot be readily attributed to the alignment between the generation order and data structure. These challenges call for a unified framework that isolates the role of orders while controlling other relevant factors.

\paragraph{Our contributions.}
To address these challenges, we introduce a unified framework for systematically studying the role of generation order in language and image generation, showing that the internal structure of the modality largely affects how the generation order behaves. First, we adopt a causal-attention network for both modalities that supports arbitrary token orders while keeping the architecture and other modeling choices fixed. This design also decouples training order from inference order, allowing us to examine their individual contributions. Second, to highlight the internal order structure of data and control other factors, we introduce a linear dynamical system (LDS) framework with a predefined internal order, which provides a tractable but simplified setting for both empirical and theoretical analysis. Our main findings are illustrated in \Cref{fig:teaser} and summarized as follows:

\begin{itemize}[leftmargin=*]
\item \textbf{The best generation order depends on the data's dependency structure.} We show that AR order outperforms random order on language, whose dependencies are naturally sequential, while random order outperforms raster order on images, whose spatial dependencies have no privileged order. We reproduce both trends on ordinary and shuffled LDS, establishing structure rather than modality as the cause. Our results yield a principled criterion, matching the order to the data structure, for a choice so far made empirically (\Cref{sec:observation}).
\item \textbf{Generation order plays distinct roles in training and inference.} We find that the benefit of random order arises from two separate mechanisms, which we isolate by decoupling the training order from the inference order. During training, we show that it acts as data augmentation that prevents overfitting and lowers test error, but only on image-like data. During inference, we show that it mitigates the accumulation of distribution shift along the generation trajectory. Our findings imply that the two orders can be chosen independently (\Cref{sec:analysis}).
\item \textbf{Theory links the benefit of random-order training to data structure.} We show, through an information-theoretic analysis on LDS, that random-order training exposes the model to more diverse token pairs, and that this diversity improves conditional estimation accuracy on shuffled LDS but brings no gain on ordinary LDS. Our analysis traces the augmentation effect directly to the dependency structure of the data, explaining why random-order training helps on images but not on language (\Cref{sec:lds-theory}).
\end{itemize}

Our findings reframe the debate between AR and masked diffusion models: much of the performance gap between the two paradigms can be attributed to generation order, a design axis that can be separated from architecture and training objective and chosen on its own terms. For practitioners, this means the order should be selected by examining the dependency structure of the data rather than inherited from the paradigm, which is especially relevant for emerging modalities such as video, audio, and scientific data, where no convention yet exists. Because training and inference orders serve different purposes, they also need not coincide: one can train with diverse orders to gain the augmentation benefit and sample with whichever order best limits shift accumulation, opening a design space of hybrid and data-adaptive orders. Finally, our LDS testbed offers an inexpensive way to predict which order suits a given dependency structure before committing to large-scale training.

\paragraph{Organization of the paper.} The rest of the paper is organized as follows. \Cref{sec:paradigms} reviews AR and masked diffusion models and relates them through the generation order. \Cref{sec:framework} introduces our unified framework and the language, image, and LDS data that we study. \Cref{sec:experiments} presents our empirical results: \Cref{sec:observation} compares the generation orders end to end, and \Cref{sec:analysis} decouples the training order from the inference order. \Cref{sec:lds-theory} explains the effect of random-order training through an information-theoretic analysis on LDS, and \Cref{sec:implications} discusses practical implications and limitations. Related work, experimental details, and additional results are given in \Cref{app:additional}, and all proofs are given in \Cref{app:lds-theory}.

\section{Preliminaries}
\label{sec:paradigms}

\paragraph{Generative tasks.} Given a sample $\bm{x}=(\bm{x}_0,\dots,\bm{x}_{T-1})$ consisting of $T$ tokens, generative models aim to approximate the joint data distribution $q(\bm{x})=q(\bm{x}_0,\dots,\bm{x}_{T-1})$ with a parameterized model $p_{\bm{\theta}}(\bm x)$ trained on a finite dataset.  In recent years, autoregressive and diffusion models have emerged as two leading paradigms for this task.

\begin{itemize}[leftmargin=*]
    \item \textbf{Autoregressive models.} Let $\bm x_{<t} = (\bm x_0, \cdots, \bm x_{t-1})$. By factorizing the joint data distribution  $ q(\bm{x}) \;=\; \prod_{t=0}^{T-1}q(\bm x_t\mid \bm x_{<t})$ along the left-to-right order, an autoregressive (AR) model learns the conditional distribution $q(\bm x_t\mid \bm x_{<t})$ through next-token prediction and  generates tokens sequentially. Specifically, the AR model is learned by  
\begin{equation}
\min_{\bm \theta} \; \mathcal{L}_{\mathrm{AR}}(\bm \theta)=\mathbb{E}_{\bm x}\sum_{t=0}^{T-1}-\log p_{\bm \theta}(\bm x_t\mid \bm x_{<t}).
\label{eq:ar}
\end{equation}
\Cref{eq:ar} is the next-token prediction (NTP) loss that underlies large language models~\citep{radford2019gpt2,brown2020gpt3,touvron2023llama}. Beyond language, NTP has also become increasingly popular for image generation. By flattening the 2D grid in raster-scan order, AR models have been applied both directly to pixels~\citep{vandenoord2016pixelrnn} and to discrete tokens produced by a learned tokenizer~\citep{esser2021taming,sun2024llamagen}.
\item \textbf{Masked diffusion models.} 
A masked diffusion model instead generates data by starting from a totally masked sequence and then gradually unmasking (predicting) a random subset of masked tokens until all tokens have been unmasked. Training corrupts a sample by masking a random subset $M\subseteq\{0,\dots,T-1\}$ of its tokens and trains a bidirectional network to recover the masked tokens $\bm x_t$ with $t\in M$ from the visible ones $\bm{x}_{\bar M}$:
\begin{equation}
\mathcal{L}_{\mathrm{MD}}(\bm{\theta})=\mathbb{E}_{\bm{x}}\,\mathbb{E}_{M}\;\frac{T}{|M|}\sum_{t\in M}-\log p_{\bm{\theta}}(\bm{x}_t\mid \bm{x}_{\bar M}),
\qquad \bar M=\{0,\dots,T-1\}\setminus M,
\label{eq:md}
\end{equation}
where the masking ratio $|M|/T$ is drawn from a schedule; for a uniform schedule, \Cref{eq:md} is a variational bound on $-\log p_{\bm{\theta}}(\bm{x})$~\citep{austin2021d3pm,sahoo2024mdlm}. This paradigm was first established for image generation with discrete~\citep{chang2022maskgit,chang2023muse} and continuous tokens~\citep{li2024mar}, and has been scaled to language~\citep{lou2024sedd,nie2025llada}.
\end{itemize}

\paragraph{Relation between AR and masked diffusion.}
When restricted to unmasking exactly \emph{one position per step}, masked diffusion reduces to AR sampling along the unmasking order. To see this, let $\Pi$ be a permutation of $\{0,\dots,T-1\}$, where $\Pi(t)$ denotes the position generated at step $t$. Each token $\bm{x}_{\Pi(t)}$ is then generated conditioned on the previously generated tokens $\bm{x}_{\Pi(<t)}$.
Under the uniform schedule, \Cref{eq:md} equals the AR objective averaged over uniformly random orders:
\begin{equation}
\mathcal{L}_{\mathrm{MD}}(\bm{\theta})
=
\mathbb{E}_{\bm{x}}\,
\mathbb{E}_{\Pi\sim\mathrm{Unif}(\mathcal{S}_T)}
\sum_{t=0}^{T-1}
-\log p_{\bm{\theta}}\big(
\bm{x}_{\Pi(t)} \mid \bm{x}_{\Pi(<t)}
\big),
\label{eq:anyorder}
\end{equation}
where $\mathcal{S}_T$ is the set of all permutations of $\{0,\dots,T-1\}$.
Thus, single-token masked diffusion is equivalent to an any-order AR model~\citep{uria2014deep,yang2019xlnet}, as formalized by~\citet{hoogeboom2022ardm}.
Comparing \Cref{eq:ar,eq:anyorder} reveals a key distinction: standard AR trains and generates in a fixed left-to-right order, whereas masked diffusion trains over all orders and, under uniform single-token unmasking, generates along a random one. More related work can be found in \Cref{sec:apx}.

In practice, AR and masked diffusion methods also differ in attention mechanisms (causal versus bidirectional), architectures, and training procedures. Therefore, their performance gap cannot be attributed to generation order alone.
This motivates a unified framework that isolates the effect of order while holding other modeling and training choices fixed, which we introduce next.

\needspace{8\baselineskip}
\section{A Unified Framework for Studying Generation Order}
\label{sec:framework}

\subsection{A Unified Framework}

\begin{figure}[t]
\centering
\includegraphics[width=\linewidth]{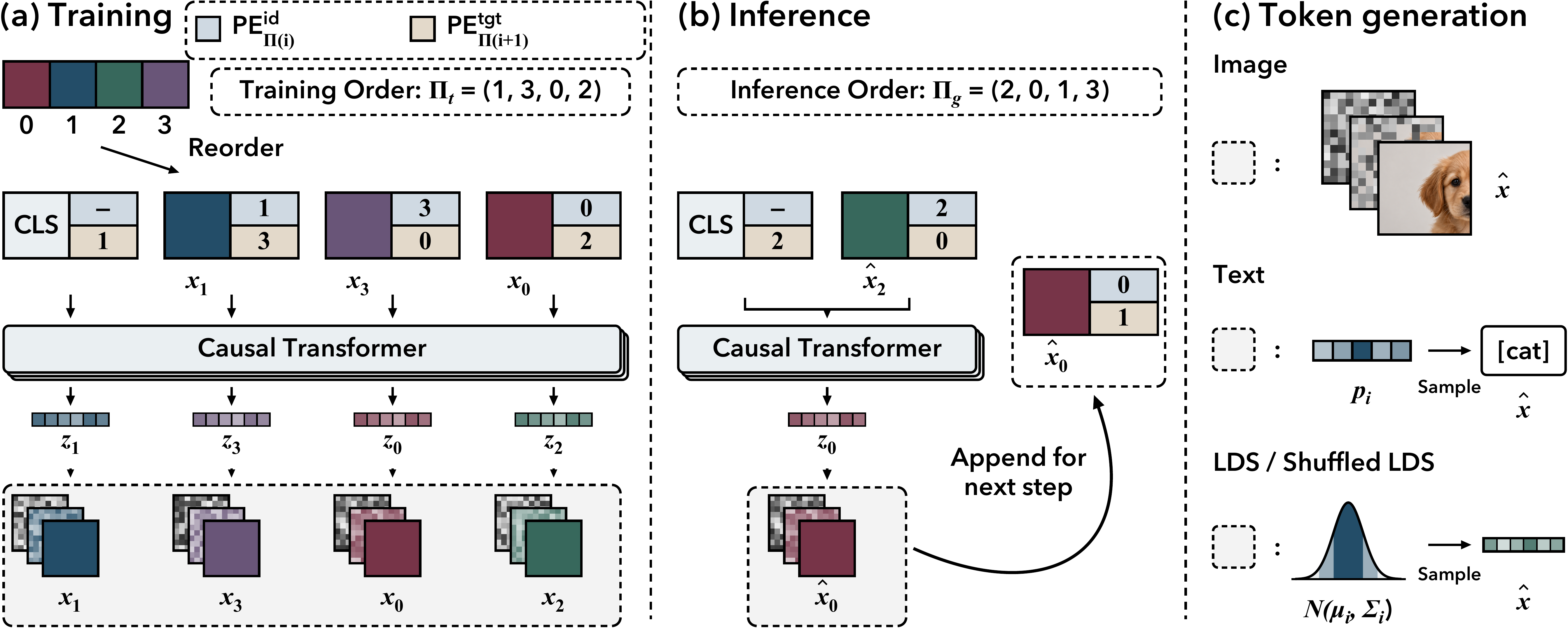}
\caption{\textbf{An illustration of the unified architecture.} 
\textbf{(a)} Training: the tokens are permuted into the order $\Pi_t$, each carrying its identity and target embeddings, and the model aims to predict the next token. \textbf{(b)} Inference: the sequence grows one token per step following the inference order, and each sampled token is appended with its own two embeddings. 
\textbf{(c)} Token generation across modalities: image patches are generated
by iterative denoising, text tokens are sampled from a categorical
distribution, and LDS tokens from a Gaussian distribution.}
\label{fig:arch}
\end{figure}

Our framework makes the order the only variable: a single causal architecture takes the order $\Pi$ as an explicit input, holds everything else (attention pattern, parameter count, sequence length, and the number of generation steps) fixed, and decouples the training order from the inference order (see \Cref{fig:arch}; adapted from MAR~\citep{li2024mar}). Throughout, \textit{AR} denotes the left-to-right order for text and the raster scan for images, and \textit{random} denotes the any-order paradigm of \Cref{eq:anyorder}. Using causal attention costs little: trained with the same recipe, a bidirectional MAR improves FID by at most $4.5$, far less than the effect of the order (\Cref{app:bidir}).

\paragraph{A unified training objective.} For any order $\Pi$, the model $f_{\bm{\theta}}$ is trained to predict each token from the tokens that precede it in $\Pi$:
\begin{equation}
\mathcal{L}({\bm{\theta}})=\mathbb{E}_{{\bm{x}},\Pi}
\sum_{t=0}^{T-1}\ell({\bm{z}}_t,{\bm{x}}_{\Pi(t)}),
\qquad
{\bm{z}}_t=f_{\bm{\theta}}\big(\;{\bm{x}}_{\Pi(0)},\dots,{\bm{x}}_{\Pi(t-1)};\,\Pi\big),
\label{eq:train-loss}
\end{equation}
where ${\bm{z}}_t$ is the prediction at step $t$ and $\ell$ is a task-specific loss specified below. The two paradigms of \Cref{sec:paradigms} are two choices of the order distribution in \Cref{eq:train-loss} and nothing else: with $\Pi$ fixed to the identity (the AR order), \Cref{eq:train-loss} is the AR objective of \Cref{eq:ar}; with $\Pi\sim\mathrm{Unif}(\mathcal{S}_T)$ resampled for every sample, it is the any-order objective of single-token masked diffusion in \Cref{eq:anyorder}. The same recipe accepts any other order distribution, such as the reverse order or a single random permutation $\bar\Pi$ shared by all samples, which we compare later. Throughout this paper, we refer to this loss of \Cref{eq:train-loss} as the teacher-forcing loss.

\paragraph{Implementation.} The backbone $f_{\bm{\theta}}$ is a causal transformer that reads the tokens in the order $\Pi$, i.e.\ $({\bm{x}}_{\Pi(0)},\dots,{\bm{x}}_{\Pi(T-1)})$, so that a single causal pass supervises all $T$ terms of \Cref{eq:train-loss}. The order is injected through two learnable position embeddings indexed by the \emph{original} token position: token ${\bm{x}}_{\Pi(t)}$ carries $\mathrm{PE}^{\mathrm{id}}_{\Pi(t)}+\mathrm{PE}^{\mathrm{tgt}}_{\Pi(t+1)}$, where the identity embedding identifies the position the token comes from and the target embedding the position the model must produce next. The same pair of position encodings is used in $\sigma$-GPT~\citep{pannatier2024sigma} and RAR~\citep{yu2025randomized}. The loss $\ell$ follows the modality. For images, we follow MAR and place a per-token diffusion head over the backbone, which denoises the target token conditioned on ${\bm{z}}_t$: $\ell({\bm{z}}_t,{\bm{x}}_{\Pi(t)})=\mathbb{E}_{\tau,{\bm{\epsilon}}}\big\|{\bm{\epsilon}}-{\bm{\epsilon}}_{\bm{\theta}}({\bm{x}}_{\Pi(t)}^{(\tau)},\tau\,\big|\,{\bm{z}}_t)\big\|^2$, where $\tau$ is the diffusion timestep (distinct from the token index $t$), ${\bm{\epsilon}}\sim\mathcal{N}(\bm{0},\bm{I})$ is the injected Gaussian noise, and ${\bm{x}}_{\Pi(t)}^{(\tau)}$ is the target token noised to level $\tau$. For language, ${\bm{z}}_t$ is a probability vector over $\mathcal V$ and $\ell$ is the cross-entropy. For (shuffled) LDS, ${\bm{z}}_t=({\bm{\mu}}_t,\bm \Sigma_t)$ is a predicted mean and covariance and $\ell({\bm{z}}_t,{\bm{x}}_{\Pi(t)})=-\log\mathcal{N}({\bm{x}}_{\Pi(t)};{\bm{\mu}}_t,\bm \Sigma_t)$.

\paragraph{Inference.} Generation follows a given order $\Pi$ one token per step: at step $t$ the model reads the $t$ tokens generated so far (plus a class token, if any), outputs ${\bm{z}}_t$, samples ${\bm{x}}_{\Pi(t)}$ from the task head, and appends the sampled token with its own two embeddings. Since the order is an explicit input, a model trained under one order can generate under any other. Training order and inference order are therefore decoupled, which allows us to report the full training order $\times$ inference order matrix and attribute an effect to either stage.

\subsection{Data Models and Their Intrinsic Orders}\label{subsec:data-order}
Using our unified framework, we investigate how generation order interacts with the data's underlying dependency structure in language, images, and a synthetic data family that isolates these structural differences.

\paragraph{Language and image modalities.} For language, discrete tokens $\bm{x}_t\in\mathcal V$ are indexed in reading order, naturally aligning the index with sequential dependencies. For images, continuous patch tokens $\bm{x}_t\in\mathbb R^{d}$ are indexed in raster order over a $\sqrt T\times\sqrt T$ grid. This serialization need not align with visual dependencies arising from objects and scene geometry.  For language, we train GPT-style decoders ($0.68$B parameters) on ClimbMix and measure end-to-end quality by MAUVE~\citep{pillutla2021mauve}. For images, we train MAR-style causal Transformers (MAR-Base, $206$M parameters) on CIFAR-10 in pixel space and use the FID score to measure image generation quality. Detailed setup is provided in \Cref{app:setup}.

\paragraph{Synthetic data modeling real-world dependencies.} To isolate the role of this alignment from differences in dimensionality and tokenization, we introduce a synthetic family that fixes the underlying dependency structure while varying its alignment with the token order.
\begin{itemize}[leftmargin=*]
    \item \textbf{Linear dynamical system (LDS).} As a tractable proxy for language, whose sequential dependencies align with the reading order, we use an \emph{ordinary LDS}:
\begin{equation}
    \bm{x}_0 \sim \mathcal{N}(\bm{0},\bm{I}_d), \qquad
    \bm{x}_t = \bm{F}\bm{x}_{t-1} + \bm{\epsilon}_t, \qquad
    \bm{\epsilon}_t \overset{\mathrm{iid}}{\sim}
    \mathcal{N}(\bm{0},\sigma^2\bm{I}_d),
    \qquad t=1,\ldots,T-1,
    \label{eq:lds}
\end{equation}
where $\rho(\bm{F})$ denotes the spectral radius of $\bm{F}$ and $\rho(\bm{F})<1$ ensures stable dynamics. 
\item \textbf{Shuffled linear dynamical system (shuffled LDS).} To capture the misalignment between raster order and visual dependencies in images, we construct a \emph{shuffled LDS} using a fixed permutation $\pi$ of $\{0,\ldots,T-1\}$ shared across all samples:
\begin{equation}
    \bm{x}^{\mathrm{shuf}}_t = \bm{x}_{\pi(t)},
    \qquad t=0,\ldots,T-1,
    \label{eq:shuffled_lds}
\end{equation}
where the permutation $\pi$ determines the inner data structure and is distinct from the generation order $\Pi$.
Shuffling preserves the underlying dependencies while disrupting their alignment with token indices: directly linked tokens can become distant in the observed sequence. This mirrors a key property of rasterized images, where shared objects and scene geometry induce dependencies between patches that are far apart in token order. Shuffled LDS captures this misalignment without modeling the full spatial structure of images. \Cref{app:multiple-data-permutations} extends this construction to a finite pool of data permutations, instead of a single permutation.
\end{itemize}

Therefore, comparing LDS with shuffled LDS isolates the alignment between token order and data dependencies while holding the underlying dynamics, sequence length, and token dimensionality fixed. In our experiments, we will report results for each modality alongside its synthetic proxy: ordinary LDS for language and shuffled LDS for images. Their known ground-truth densities $q$ enable evaluation of generation quality using the per-token reverse KL, $\mathcal{K}_{\mathrm{rev}}
    = \frac{1}{T}\mathrm{KL}\!\left(p_{\bm{\theta}}\,\|\,q\right)$. The detailed setup is provided in \Cref{app:setup}.

\section{Empirical Observation}
\label{sec:experiments}

\begin{table}[t]
\centering
\small
\setlength{\tabcolsep}{5pt}
\renewcommand{\arraystretch}{1.18}

\begin{tabular}{@{}lcccccccc@{}}
\toprule
\multirow{2}{*}{Training order}
& \multicolumn{4}{c}{Inference order}
& \multicolumn{4}{c}{Inference order} \\
\cmidrule(lr){2-5}\cmidrule(lr){6-9}
& rand. & AR & reverse & fixed-rand.
& rand. & AR & reverse & fixed-rand. \\
\midrule

& \multicolumn{4}{c}{\textbf{ClimbMix} (MAUVE$\uparrow$)}
& \multicolumn{4}{c}{\textbf{LDS}
  ($\mathcal{K}_{\mathrm{rev}}\downarrow$)} \\
\cmidrule(lr){2-5}\cmidrule(lr){6-9}

rand.
& 0.653 & 0.315 & 0.661 & 0.764
& 0.044 & 0.037 & 0.046 & 0.035 \\
AR
& 0.011 & \textbf{0.868} & 0.030 & 0.010
& 746.7 & \textbf{0.031} & 145.7 & 593.3 \\
reverse
& 0.009 & 0.013 & \textbf{0.810} & 0.011
& 341.5 & 277.3 & 0.044 & 274.4 \\
fixed-rand.
& 0.049 & 0.054 & 0.086 & 0.067
& 55.5 & 16.5 & 24.1 & 0.083 \\

\midrule
\addlinespace[8pt]

& \multicolumn{4}{c}{\textbf{CIFAR-10} (FID$\downarrow$)}
& \multicolumn{4}{c}{\textbf{Shuffled LDS}
  ($\mathcal{K}_{\mathrm{rev}}\downarrow$)} \\
\cmidrule(lr){2-5}\cmidrule(lr){6-9}

rand.
& \textbf{14.26} & 40.33 & 28.45 & \textbf{14.25}
& \textbf{0.038} & 0.040 & 0.047 & \textbf{0.032} \\
AR
& 225.1 & 23.17 & 161.6 & 241.3
& 109.2 & 0.079 & 33.1 & 190.3 \\
reverse
& 227.2 & 166.3 & 20.44 & 242.1
& 193.0 & 179.5 & 0.088 & 114.5 \\
fixed-rand.
& 185.6 & 172.1 & 160.9 & 23.09
& 124.7 & 202.8 & 112.5 & 0.080 \\
\bottomrule
\end{tabular}

\caption{\textbf{End-to-end generation quality on language, images, and (shuffled) LDS.}
Top: ClimbMix MAUVE ($\uparrow$) and ordinary-LDS reverse KL
$\mathcal{K}_{\mathrm{rev}}$ ($\downarrow$).
Bottom: FID ($\downarrow$) on $50$k generated CIFAR-10 images
in pixel space and shuffled-LDS reverse KL ($\downarrow$).
Rows indicate training order; columns indicate inference order,
with shared headers across both dataset blocks.
Generation perplexity and sample entropy are given in
\Cref{app:text-metrics}.
}
\label{tab:text-mauve}
\label{tab:fid-lds-kl}
\label{tab:fid}
\end{table}

Within our unified framework, we first evaluate end-to-end performance with matching training and inference orders in \Cref{sec:observation}. We then decouple the two in \Cref{sec:analysis}, to isolate their individual effects on generation quality.

\subsection{End-to-End Comparison: Generation Order Depends on Data Order}
\label{sec:observation}
We begin with an end-to-end question: when training and inference orders align, \emph{which generation order yields the best sample quality for each modality?} Our experiments in \Cref{tab:text-mauve} on language, images, and their synthetic counterparts reveal a consistent pattern:

\begin{observation}[\textbf{The best generation order depends on the data's dependency structure}]
\label{obs:lowdim}
AR order wins for language and ordinary LDS with natural sequential dependencies; random order wins for images and shuffled LDS without a privileged one-dimensional order.
\end{observation}
We establish this pattern within our controlled framework by comparing four token orders: two scan orders, \textbf{AR} and \textbf{reverse}, and two scattered orders, \textbf{random} and \textbf{fixed-random}. Random order draws a fresh permutation $\Pi$ independently for each sample, whereas fixed-random order shares a fixed random permutation across all samples, separating the effects of order \emph{diversity} from scattered \emph{geometry}. We name a model by its training order: the \emph{random model} is the model trained with random orders, and the \emph{AR}, \emph{reverse}, and \emph{fixed-random models} are defined likewise; we call the latter three \emph{single-order models}. All models within a modality share the same architecture and capacity, the same training data, and the same training budget and checkpoint-selection rule (\Cref{app:setup}); all training and inference settings are held fixed except for token order.
\begin{itemize}[leftmargin=*]
    \item \textbf{AR order wins for the language modality.}
\Cref{tab:text-mauve} reports MAUVE for every training-order vs. inference-order pair. Among the diagonal entries, where training and inference orders match, the AR model performs best, achieving $0.868$ against a ceiling of $0.89$. By contrast, the random model reaches at most $0.764$ across all inference orders. Generation perplexity yields the same conclusion (\Cref{app:text-metrics}). Ordinary LDS, whose sequential dependencies align with token order, corroborates this result: AR training paired with AR generation achieves the lowest reverse KL.
    \item \textbf{Random order wins for the image modality.}
The corresponding comparison on CIFAR-10 reverses the ranking (\Cref{tab:fid-lds-kl}): random-order training and inference achieve the best FID ($14.26$), outperforming every single-order model evaluated in its training order ($20.4$--$23.2$). Shuffled LDS, which disrupts the alignment between token order and sequential dependencies, reproduces this pattern: random-order training yields the lowest reverse KL, outperforming every single-order model even in its own training order.
\end{itemize}

To explain why random order helps in images but not in language, the next
subsection decouples the training and inference stages. The motivation for
this decoupling comes from reading \Cref{tab:fid-lds-kl} both by row and by
column, which separates two effects that the end-to-end comparison conflates. Specifically, holding the inference order (column) fixed at fixed-random, random-order training beats fixed-random training by $8.8$ FID ($14.25$ vs.\ $23.09$), indicating that a diverse training distribution acts as a regularizer during training. Holding the model (row) fixed to the random model, random inference beats AR inference by $26.1$ FID ($14.26$ vs.\ $40.33$), while fixed-random inference matches random inference; the gain at inference therefore comes from the scattered geometry of the order, not from its diversity. Order diversity helps at training time and is irrelevant at inference time, and the end-to-end preference is the sum of these two stage-specific effects.

\begin{table}[t]
\centering
\small
\setlength{\tabcolsep}{5pt}
\renewcommand{\arraystretch}{1.18}

\resizebox{\linewidth}{!}{%
\begin{tabular}{@{}l>{\columncolor{gray!12}}c@{\hspace{10pt}}cccc
                       @{\hspace{8pt}}>{\columncolor{gray!12}}c@{\hspace{10pt}}cccc@{}}
\toprule
\multirow{2}{*}{Training order}
& \multicolumn{1}{c}{\multirow{2}{*}{Train loss}}
& \multicolumn{4}{c}{Test loss by inference order}
& \multicolumn{1}{c}{\multirow{2}{*}{Train loss}}
& \multicolumn{4}{c}{Test loss by inference order} \\
\cmidrule(lr){3-6}\cmidrule(lr){8-11}
& \multicolumn{1}{c}{} & rand. & AR & reverse & fixed-rand.
& \multicolumn{1}{c}{} & rand. & AR & reverse & fixed-rand. \\
\midrule

& \multicolumn{5}{c}{\textbf{CIFAR-10} (MSE$\downarrow$)}
& \multicolumn{5}{c}{\textbf{ClimbMix} (bpb$\downarrow$)} \\
\cmidrule(lr){2-6}\cmidrule(lr){7-11}

rand.
& 0.041
& \textbf{0.054} & \textbf{0.052} & \textbf{0.052} & \textbf{0.054}
& 0.914
& \textbf{0.916} & 0.907 & 0.939 & 0.916 \\
AR
& 0.032
& 0.237 & 0.064 & 0.210 & 0.244
& 0.698
& 2.382 & \textbf{0.706} & 1.898 & 2.383 \\
reverse
& 0.032
& 0.239 & 0.209 & 0.064 & 0.239
& 0.723
& 2.388 & 1.887 & \textbf{0.731} & 2.389 \\
fixed-rand.
& 0.033
& 0.150 & 0.158 & 0.167 & 0.066
& 0.900
& 2.262 & 2.170 & 2.190 & \textbf{0.906} \\
\midrule
& \multicolumn{5}{c}{\textbf{Shuffled LDS}
  ($\widehat{\mathcal{K}}_{\mathrm{fwd}}\downarrow$)}
& \multicolumn{5}{c}{\textbf{LDS}
  ($\widehat{\mathcal{K}}_{\mathrm{fwd}}\downarrow$)} \\
\cmidrule(lr){2-6}\cmidrule(lr){7-11}

rand.
& 0.014
& \textbf{0.037} & \textbf{0.039} & \textbf{0.044} & \textbf{0.030}
& 0.019
& \textbf{0.041} & 0.034 & 0.043 & \textbf{0.033} \\
AR
& 0.004
& $\infty$ & 0.078 & 180.0 & $\infty$
& $-0.009$
& 158.7 & \textbf{0.031} & 68.4 & 146.4 \\
reverse
& 0.000
& $\infty$ & $\infty$ & 0.083 & 242.1
& $-0.001$
& 158.3 & 283.7 & \textbf{0.042} & 121.3 \\
fixed-rand.
& $-0.019$
& $\infty$ & $\infty$ & 102.3 & 0.076
& 0.014
& $\infty$ & 144.4 & 58.4 & 0.079 \\
\bottomrule
\end{tabular}%
}

\caption{\textbf{Teacher-forcing training and test losses.}
Top: diffusion MSE on CIFAR-10 and cross-entropy in bpb on ClimbMix.
Bottom: empirical forward KL
$\widehat{\mathcal{K}}_{\mathrm{fwd}}$ on shuffled and ordinary LDS.
Rows indicate training order; column headers apply to both dataset blocks.
Training losses are evaluated using the corresponding training order on training data;
test losses are reported under the indicated inference orders.
Values above $1000$ are displayed as $\infty$.}
\label{tab:tf}
\label{tab:mse}
\label{tab:bpb}
\label{tab:lds-forward-kl}
\end{table}

\subsection{Decoupled Comparison: Effects of Training and Inference Order}
\label{sec:analysis}

In this section, by disentangling training and inference orders, we observe the following patterns:
\begin{observation}[Effects of Training and Inference Orders]
\label{obs:decoupled}
\leavevmode

\begin{itemize}[leftmargin=*]
    \item \textbf{Training (\Cref{sec:emp-train}):} On image-style data,
    random-order training acts as data augmentation: it diversifies the
    training distribution and thereby improves generalization. However, it hurts performance on
    language-style data.
    \item \textbf{Inference (\Cref{sec:emp-infer}):} Random-order sampling
    mitigates the accumulation of token-wise shift along the generation
    trajectory, preventing samples from collapsing into near-constant
    images. This points toward new sampling strategies at inference time.
\end{itemize}
\end{observation}

\subsubsection{Training Stage: Data Augmentation}
\label{sec:emp-train}
\label{sec:text-train}
This section provides multiple perspectives to demonstrate that training with random order works as data augmentation on images and shuffled LDS, while it hurts performance on the language modality.
The metrics we report in \Cref{tab:tf} (i.e., MSE, bpb, and $\widehat{\mathcal{K}}_{\mathrm{fwd}}$) are all teacher-forcing losses of \Cref{eq:train-loss} in different modalities. For LDS and shuffled LDS, we subtract the entropy $H(q)$ of the known true density $q$ from this loss and report the empirical forward KL per token,
\begin{equation}
\widehat{\mathcal{K}}_{\mathrm{fwd}}
=\frac{1}{T}\big(\widehat{\mathcal{L}}(\bm{\theta})-H(q)\big),
\label{eq:lds-kl-fwd}
\end{equation}
where $\widehat{\mathcal{L}}(\bm{\theta})$ is the loss of \Cref{eq:train-loss} averaged over the evaluated sequences. On test data, it estimates $\frac{1}{T}\mathrm{KL}\!\left(q\,\|\,p_{\bm{\theta}}\right)$; on training data, it can be slightly negative, since the model has been fitted to these sequences.

\begin{figure}[t]
\centering
\includegraphics[width=\linewidth]{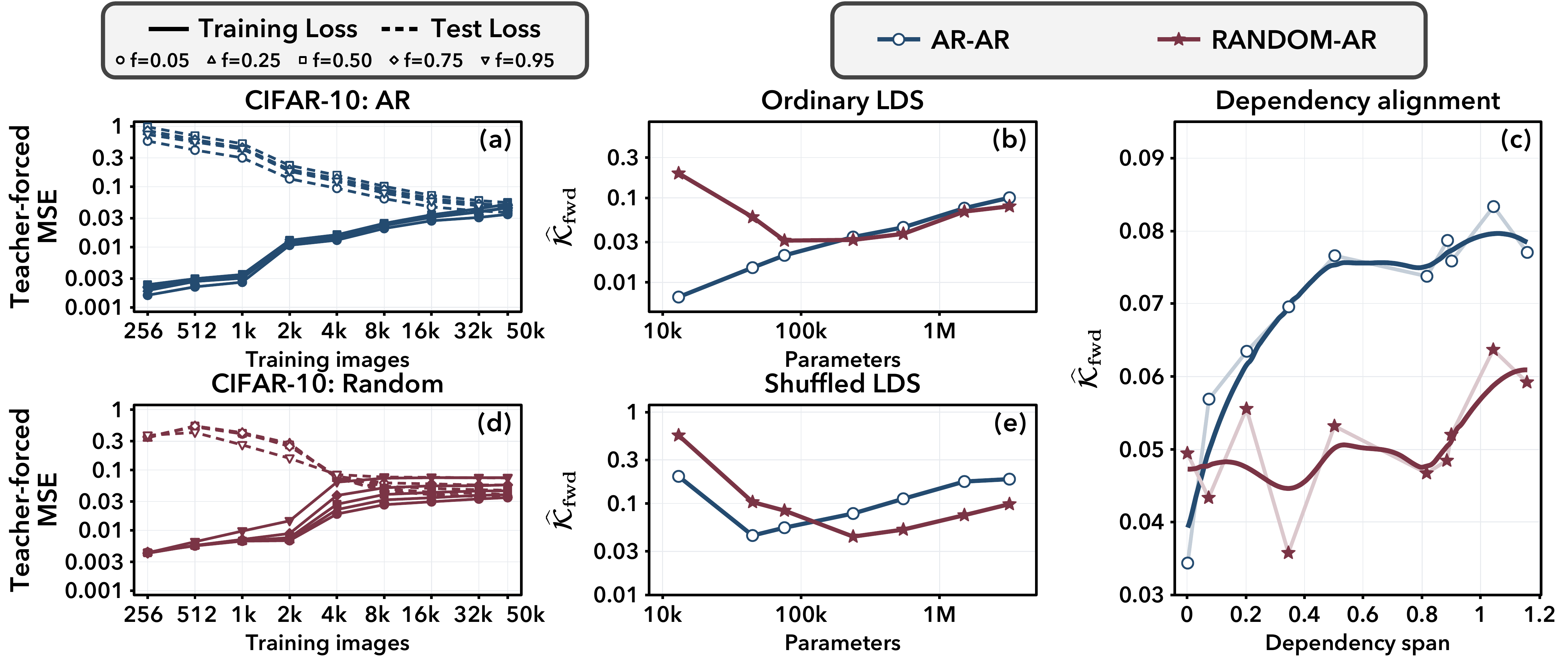}
\caption{\textbf{(a, d)} \textbf{Generalization gap} on CIFAR-10, MAR-Tiny ($36$M parameters): teacher-forcing diffusion MSE on training (solid) and test (dashed) images versus training-set size, grouped by masked fraction $f$, for the AR model \textbf{(a)} and the random model \textbf{(d)}.
\textbf{(b, e)} \textbf{Test $\widehat{\mathcal{K}}_{\mathrm{fwd}}$} versus model capacity on ordinary LDS \textbf{(b)} and shuffled LDS \textbf{(e)}.
\textbf{(c)} \textbf{Test $\widehat{\mathcal{K}}_{\mathrm{fwd}}$} versus the dependency span $\nu(\pi)$ of partially shuffled LDS at fixed training-set size and model capacity. \textbf{Legend labels} in (b, c, e) read training order--inference order: Random--AR is the random model evaluated under the AR order.}
\label{fig:mse-tiny}
\end{figure}

\paragraph{Image modality: random-order training acts as data augmentation.} The claim is supported by the following observations.
\begin{itemize}[leftmargin=*]
    \item \textbf{Lower test error.} In \Cref{tab:tf}, the model trained
    with diverse random orders achieves the lowest test MSE under every inference order (rand.\
    row, ${\approx}\,0.052$), outperforming each single-order model even on
    its own training order (diagonal, ${\approx}\,0.064$). The fixed-random
    model, trained on one scattered permutation, behaves like the other
    single-order models. The gain therefore stems from the diversity of
    training orders, not from scattered geometry.
    \item \textbf{Smaller generalization gap and less memorization.}
    Single-order models show a large gap between training error (``Train
    loss'' columns) and test error (diagonal), a sign of severe overfitting.
    As \Cref{fig:mse-tiny}(a,\,d) shows, the gap shrinks with more training images,
    and random-order training reaches generalization with far fewer samples
    than AR training (see \Cref{app:img-train} for the effect of model size).
    This mirrors how diffusion models move from memorization to
    generalization as the training set
    grows~\citep{zhang2024emergence,kadkhodaie2024generalization,li2024understanding,bonnaire2026diffusion,wang2026breaking,zhang2026generalization}. A
    memorization score (\Cref{app:img-mem}) confirms that, with limited
    data, the AR model replicates training images more often than the
    random model.
    \item \textbf{Larger scale and higher resolution.} Both observations
    hold on ImageNet-100 at $256\times256$ with a MAR-Large-size model: the
    random model attains the lowest test MSE under every inference order, a
    train--test gap about three times smaller than that of the single-order
    models, and FID $20.51$ against $50.90$ for the AR model
    (\Cref{app:in100}).
\end{itemize}

\paragraph{Language modality: no clear data augmentation effect.} The ClimbMix block of \Cref{tab:tf} shows no such effect on text. The AR model attains a better test bpb than the random model ($0.706$ vs.\ $0.907$). There is also no generalization gap to regularize since language models are usually trained on large-scale data with few epochs and do not overfit. Even with little data and a large training budget, we do not see a clear augmentation effect: over $40$ passes on a $225$M-token subset, the models overfit, yet the random model has the largest generalization gap and the scan orders still generate better (\Cref{app:text-reuse}). In this case, the additional factorizations that random order must learn are only a burden, requiring larger models and more training compute. \cite{prabhudesai2026diffusion} observe that diffusion beats AR when a large model is trained on limited data with sufficient compute. Masked diffusion is also reported to surpass AR~\citep{ni2025diffusion} or to overfit less~\citep{samuel2026dual} when data are reused, and adding right-to-left sequences lowers the validation loss of AR training~\citep{chen2026demystifying}. However, the ordinary LDS in \Cref{fig:mse-tiny}(b) and the ClimbMix results in \Cref{app:text-reuse} show that the random-order training provides no clear augmentation, even with enough capacity and compute.

\paragraph{LDS and shuffled LDS: similar data augmentation effects.} \Cref{tab:lds-forward-kl} reproduces the real-data results on synthetic data. On shuffled LDS, random training has the same augmentation effect as on images: the random model attains the lowest test $\widehat{\mathcal{K}}_{\mathrm{fwd}}$ under every inference order, surpassing each single-order model even on its own order. On ordinary LDS, as on language, random training does not help and the AR model attains the best test KL. \Cref{fig:mse-tiny}(b,\,e) varies the model capacity. Random training, which learns every factorization, requires more capacity and compute than AR training: on shuffled LDS it overtakes AR once the capacity is sufficient, whereas on ordinary LDS it never reaches the best AR model at any tested capacity. To interpolate between the two settings, we construct partially shuffled datasets and quantify the degree of disorder: $\nu(\pi)=\frac{3}{T-2}\big[\frac{1}{T-1}\sum_{t=0}^{T-2}|\pi^{-1}(t+1)-\pi^{-1}(t)|-1\big]$, where $\pi^{-1}(t)$ is the observed position of latent state $t$, so that ordinary LDS has $\nu=0$ and a uniformly random permutation has $\mathbb{E}[\nu]=1$. \Cref{fig:mse-tiny}(c) recovers the two endpoints and shows that the advantage switches in between.
\Cref{sec:lds-theory} provides a theoretical analysis of this pattern.
\FloatBarrier

\subsubsection{Inference Stage: Shift Accumulation}
\label{sec:emp-infer}
In this subsection, we fix the training order and investigate the effects of order during sampling. We show that, compared with scan orders, random-order sampling mitigates shift accumulation and prevents samples from collapsing into near-constant images.

\paragraph{Gap between teacher-forcing loss and FID.} \Cref{tab:tf} shows that the random model attains nearly the same teacher-forcing MSE under every inference order, yet its FID varies from $14$ to $40$ (random-model row of the CIFAR-10 block in \Cref{tab:fid-lds-kl}). The teacher-forcing loss scores each token given a ground-truth prefix, whereas at inference the model conditions on its own previous outputs~\citep{bengio2015scheduled}, so a shift in an early token is passed on to the tokens that follow. Intuitively, under the AR order, every new token is an adjacent extension of the tokens just generated and therefore inherits and amplifies their pixel shift, whereas under a scattered order the tokens do not shift along one direction due to the disorder. This is visible in the samples (\Cref{fig:samples-order}): images generated in random order are more detailed and diverse, while AR-generated images of the same model are more monotonous and lack variation.

\needspace{14\baselineskip}
\begin{wraptable}{r}{0.33\linewidth}
\centering
\small
\setlength{\tabcolsep}{6pt}
\renewcommand{\arraystretch}{1.1}
\begin{tabular}{l|cc}
\toprule
Order & $\bar R$ & FID \\
\midrule
random      & 1.52 & 14.26 \\
fixed-rand. & 1.48 & 14.25 \\
reverse     & 5.40 & 28.45 \\
AR          & 6.50 & 40.33 \\
\bottomrule
\end{tabular}
\captionsetup{justification=raggedright,singlelinecheck=false}
\caption{Shift accumulation $\bar R$ and FID of the CIFAR-10 random model under four inference orders.}
\label{tab:propagation-cifar-lds}
\label{tab:injection}
\end{wraptable}

\paragraph{Measuring shift accumulation.} To quantify this effect, we measure the extent to which a shift in a token generated early affects the tokens generated later. We perturb the token sampled at one step by a small kick and track the deviation of every later token from an unperturbed rollout that shares the same order and sampling noise, so that any deviation is caused by the kick alone. $\bar R$ is the mean deviation per downstream step in units of the kick (definition and full statistics in \Cref{app:img-infer}). \Cref{tab:propagation-cifar-lds} reports the random model under the four inference orders. AR inference attains the highest $\bar R=6.5$, four times that of the scattered orders, and the ordering of $\bar R$ across inference orders coincides exactly with the ordering of FID. The inference-stage benefit of random order on images is thus the mitigation of shift accumulation. This does not depend on the particular permutation: five further fixed-random permutations and the structured Halton order~\citep{besnier2025halton} stay at $\bar R\le1.73$ and FID $\le14.84$ (\Cref{app:perm-sens}). 

The same holds for a bidirectional masked model: under the official MAR-L on ImageNet $256\times256$, the scattered orders reach FID $2.64$--$2.72$ and the scan orders $4.57$--$7.35$, with $5$--$6$ times the $\bar R$ (\Cref{app:bidir}). RandAR~\citep{pang2025randar} and SAR~\citep{liu2024customize} also find AR sampling much worse than random sampling for random-order models on ImageNet (FID $4.82$ vs.\ $2.25$ and $22.95$ vs.\ $7.76$). The same injection experiment on language, where scan orders amplify a single error as they do on images, is given in \Cref{app:text-infer}.

\section{Why Alignment Changes the Benefit of Random Order}
\label{sec:lds-theory}
\Cref{sec:emp-train} shows that the random model learns better conditional distributions $p_{\bm\theta}(\bm x_{\pi(t)}|\bm x_{\pi(<t)})$ than the AR model on shuffled LDS but not on ordinary LDS. This section analyzes the mechanism through a simplified conditional-distribution estimation model.

\paragraph{One-token condition.} The actual transformer in our unified framework predicts each new token conditioned on all previously observed tokens, which means the distribution is conditioned on a varying-length revealed context $\bm x_{\pi(<t)}$, making it hard to do the theoretical analysis. To simplify the theoretical analysis, we make an assumption that the model predicts the next token solely based on the immediately preceding token---the model has the context window of one. And the model learns the conditional distribution $p_{\bm\theta}(\bm x_{\pi(t)}|\bm x_{\pi(t-1)})$.

For example, in a training order of \((\bm{x}_2,\bm{x}_1,\bm{x}_3, \bm x_5, \bm x_4)\), the model predicts $\bm{x}_3$ only based on the previous token $\bm{x}_1$. And the training data then includes the data pairs of $(\bm{x}_2,\bm{x}_1),(\bm{x}_1,\bm{x}_3), (\bm{x}_3,\bm x_5), (\bm x_5,\bm x_4)$.

\paragraph{Training data.} We further assume that the estimation of $\bm{B}_k$ and $\bm{S}_k$ in the lag-$k$ conditional $p_{\bm \theta}(\bm x_{t+k}|\bm x_t)$ is only based on lag-$k$ pairs that appear consecutively during training but not on pairs of any other lag $m\neq k$. 
For instance, for the training data pairs of $(\bm{x}_2,\bm{x}_1)$, $(\bm{x}_1,\bm{x}_3)$, $(\bm{x}_3,\bm x_6)$, $(\bm x_6,\bm x_4)$, $(\bm x_4,\bm x_5)$, only $(\bm x_4,\bm x_5)$ benefits the estimation of $\bm{B}_1$ and $\bm{S}_1$, while other pairs, such as $(\bm{x}_3,\bm x_6)$, do not contribute to estimating $\bm{B}_1$ and $\bm{S}_1$. We defer the experiments to \Cref{subsec:assumption_verify} that partially validate these simplifications and assumptions.
Next, we characterize the specific form of conditional distributions in LDS as follows.

\paragraph{Lag-$k$ conditionals.} By the construction of LDS in
Section~\ref{subsec:data-order}, the forward-time conditional ($k>0$) is a Gaussian distribution:
\[
\bm{x}_{t+k}\mid\bm{x}_t
\sim \mathcal N(\bm{B}_k\bm{x}_t,\bm{S}_k),
\qquad
\bm{B}_k=\bm{F}^k,
\qquad
\bm{S}_k=\sigma^2\sum_{r=0}^{k-1}\bm{F}^r(\bm{F}^r)^\top.
\]
Due to the time-invariant property of LDS, for a time gap $k$, the parameters of the conditional distribution of $\bm{x}_{t+k}$ given $\bm{x}_t$---$\bm{B}_k$ and $\bm{S}_k$---depend only on $k$ but not on the starting time $t$. Therefore the model only needs to learn the parameters of each lag-$k$ conditional, i.e., $\bm{B}_k$ and $\bm{S}_k$. And we denote the lag-$k$ conditional distribution as $q_k(\cdot\mid\bm{x}_t)$.

\paragraph{Error measure.} Since the conditional distribution in LDS is a Gaussian, the model fits a Gaussian $\widehat p_k(\cdot\mid\bm{x}) = \mathcal N(\widehat{\bm{B}}_k\bm{x},\widehat{\bm{S}}_k)$ for each lag \(k\), where $\widehat{\bm{B}}_k$ and $\widehat{\bm{S}}_k$ are the estimated parameters. Then we measure the expected KL between the true and fitted conditionals,
\[
\mathcal K_{\mathrm{fwd}}^k
=
\mathbb E_{\mathrm{train},\bm{x}}
\left[
\mathrm{KL}\!\left(
q_k(\cdot\mid\bm{x})
\,\|\,\widehat p_k(\cdot\mid\bm{x})
\right)
\right].
\]
The expectation covers training data, training orders, and an independent input \(\bm{x}\). Our goal is to lower-bound $\mathcal{K}^k_{\mathrm{fwd}}$ by the amount of information provided by training,
which we achieve through the Cram\'er--Rao inequality.
Since the Cram\'er--Rao inequality bounds the second moment of the estimation error,
we expand $\mathcal{K}^k_{\mathrm{fwd}}$ to second order around the true parameters
$\bm{\theta}_k = (\bm{B}_k, \bm{S}_k)$. Viewing the input-averaged KL
$f(\widehat{\bm\theta}_k) = \mathbb{E}_{\bm{x}}\big[\mathrm{KL}(q_k(\cdot \mid \bm{x}) \,\|\, \hat{p}_k(\cdot \mid \bm{x}))\big]$
as a function of the fitted parameters, a Taylor expansion around $\bm\theta_k$ gives
\[
f(\widehat{\bm\theta}_k)
= \underbrace{\tfrac12(\widehat{\bm\theta}_k-\bm\theta_k)^\top \nabla^2 f(\bm\theta_k)(\widehat{\bm\theta}_k-\bm\theta_k)}_{\mathcal{Q}_k}
+ R_k,
\]
since $f(\bm\theta_k) = 0$ (the two distributions coincide) and $\nabla f(\bm\theta_k) = \bm{0}$
(the KL is minimized at the interior point $\bm\theta_k$). Both identities hold regardless of how well the model is fitted.
The expansion therefore consists of a quadratic term and a higher-order remainder.

\begin{lemma}[Quadratic expansion of conditional KL]
Let $\mathcal{Q}_k$ denote the second-order Taylor term of
$\mathbb{E}_{\bm{x}}\big[\mathrm{KL}(q_k(\cdot \mid \bm{x}) \,\|\, \hat{p}_k(\cdot \mid \bm{x}))\big]$
around $\bm{\theta}_k$. Then
\begin{equation}
\mathcal{K}^k_{\mathrm{fwd}}
= \mathbb{E}_{\mathrm{train}}\,\mathcal{Q}_k
+ O\!\left(\mathbb{E}_{\mathrm{train}}\big[(\|\hat{\bm{B}}_k - \bm{B}_k\|_F + \|\hat{\bm{S}}_k - \bm{S}_k\|_F)^3\big]\right).
\end{equation}
\end{lemma}

The explicit form of $\mathcal{Q}_k$ and its derivation are given in Appendix~\ref{app:lds-quadratic}.
We next apply the (biased) Cram\'er--Rao inequality introduced above to $\mathbb{E}_{\mathrm{train}}\,\mathcal{Q}_k$
and obtain a lower bound $\mathcal{B}^{o}_{k,s}(E)$,
where $s \in \{\text{ordinary}, \text{shuf}\}$ denotes the dataset,
$o \in \{\text{AR}, \text{rand}\}$ the training protocol, and $E$ the number of training epochs;
the explicit form of $\mathcal{B}^{o}_{k,s}(E)$ and its derivation are given in Appendix~\ref{app:lds-information}.
Note that we do not require the estimator to be unbiased;
instead, we require it to remain responsive to changes in the parameters.
This condition is stated precisely in Appendix~\ref{app:lds-bias}.
\needspace{12\baselineskip}
\begin{theorem}
\label{thm:main}
Let the number of training epochs $E$ satisfy $1<E<\infty$.
In random-order training, a uniformly random order is sampled independently for each sequence at every epoch. We have
\begin{itemize}[leftmargin=*]
    \item \textbf{For shuffled LDS} and any $1\leq k<T$,
\begin{equation}
\mathcal B_{k,\mathrm{shuf}}^{\mathrm{rand}}(E)
<
\mathcal B_{k,\mathrm{shuf}}^{\mathrm{AR}}.
\label{eq:lds-theory-shuffled-bound}
\end{equation}
\item \textbf{For ordinary LDS ($k=1$).}
\begin{equation}
\mathcal B_{1,\mathrm{ordinary}}^{\mathrm{AR}}
<
\mathcal B_{1,\mathrm{ordinary}}^{\mathrm{rand}}(E).
\label{eq:lds-theory-natural-bound}
\end{equation}
\end{itemize}
\end{theorem}

\begin{remark}
    The proof of this inequality is given in Appendices~\ref{app:lds-order-information}--\ref{app:lds-bound-comparisons}.
    Intuitively, on shuffled LDS, random-order training provides the estimator with more Fisher information,
    and therefore yields better estimates than AR training.
    On ordinary LDS, this informational advantage disappears, and AR training yields better estimates.
\end{remark}
\begin{remark}
On ordinary LDS, when we generate in AR order, each transition has gap $k=1$, so we only need to consider $k=1$ for ordinary LDS in \Cref{eq:lds-theory-natural-bound}; while on shuffled LDS, step $t$ predicts $\bm{x}_{\pi(t)}$ from $\bm{x}_{\pi(t-1)}$, so the lag $k=\pi(t)-\pi(t-1)$ varies with $t$ and $\pi$.
We analyze the case of positive $k$s in \Cref{eq:lds-theory-shuffled-bound} and further discuss the case $k < 0$ in Appendix~\ref{app:lds-negative-lags}.
In this case, the conditional distribution of $\bm{x}_{t+k}$ given $\bm{x}_t$ depends on $t$,
which makes the analysis more involved.
Even so, we obtain conclusions similar to those for $k > 0$.
\end{remark}

\begin{remark}
\Cref{thm:main} compares the lower bounds of $\mathbb{E}_{\mathrm{train}}\,\mathcal{Q}_k$ in Eqs.~\eqref{eq:lds-theory-shuffled-bound} and \eqref{eq:lds-theory-natural-bound}. Based on this, Appendices~\ref{app:lds-exact-kl} and~\ref{app:lds-kl-decomposition} derive the full conditional KL $\mathcal{K}^k_{\mathrm{fwd}}$ and discuss the connection between the lag-$k$ conditional KL and the joint KL.
\end{remark}

\subsection{How Do the Assumptions and Theorem Apply to the Real Setting?}\label{subsec:assumption_verify}
\begin{figure}[t]
\centering
\includegraphics[width=0.8\linewidth]{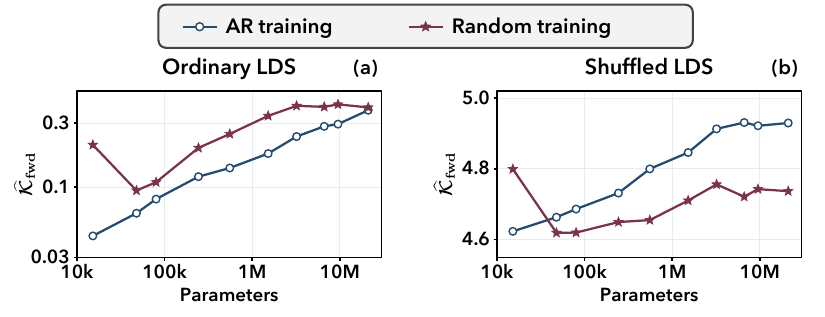}
\caption{LDS with single-token conditioning.
Random training broadens low-error conditional coverage, while ordinary
AR training already learns the lag-1 conditional used by the AR order.
\textbf{(a,b)} Teacher-forced estimates of test joint forward KL per
token under common AR evaluation, comparing matched capacities.}
\label{fig:lds-previous-token}
\end{figure}

\paragraph{One-token condition.}
Figure~\ref{fig:lds-previous-token} reports $\widehat{\mathcal{K}}_{\mathrm{fwd}}$ on LDS and shuffled LDS under the one-token condition as the model size varies.
As in the full-context setting, AR training performs best on LDS, whereas random-order training performs best on shuffled LDS,
and the overall trends match those in Figures~\ref{fig:mse-tiny}(b) and~\ref{fig:mse-tiny}(e).
All models are evaluated with the AR order, consistent with the full-context experiments.

\begin{figure}[t]
\centering
\includegraphics[width=\linewidth]{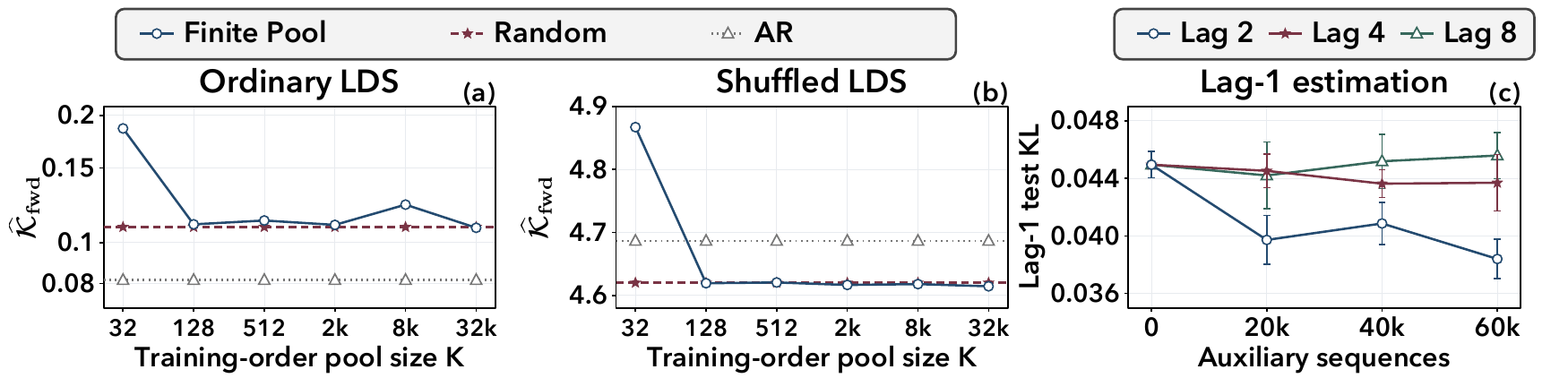}
\caption{\textbf{Training-order pools and auxiliary-lag observations.}
\textbf{(a,b)} $\widehat{\mathcal{K}}_{\mathrm{fwd}}$ under AR evaluation
for single-token settings trained with finite random order pools; horizontal
references show random and AR training.
\textbf{(c)} Lag-1 test KL on LDS when the lag-1 training data are augmented with auxiliary sequences at lag $k \in \{2, 4, 8\}$. A lag-$k$ sequence consists of the subsampled states $(x_1, x_{1+k}, x_{1+2k}, \dots)$. Points show the mean over three training seeds, and error bars denote $\pm 1$ standard deviation.}
\label{fig:lds-order-pool-auxiliary}
\end{figure}

\paragraph{Training data.}
Figure~\ref{fig:lds-order-pool-auxiliary}(c) shows how well the model fits the lag-1 conditional
when the lag-1 training data are mixed with data from other lags, as the amount of added data varies.
With the amount of lag-1 data fixed, adding lag-4 or lag-8 data has almost no effect on fitting the lag-1 conditional,
regardless of how much is added, while lag-2 data help only slightly.
This partially supports our assumption that the estimation of each lag-$k$ conditional relies mainly on lag-$k$ pairs.

\paragraph{Pair coverage.}
To further test the core insight of Theorem~\ref{thm:main}, namely that random orders expose more token pairs on shuffled LDS and thereby improve fitting,
we restrict training to a finite subset of random orders: the order of each training sequence is drawn from a fixed pool of random permutations.
Figures~\ref{fig:lds-order-pool-auxiliary}(a) and~(b) show that with a large pool, training performs on par with full random-order training,
whereas with a small pool, the overall performance degrades.
Since a smaller pool exposes fewer distinct pairs at each lag, this result is consistent with the mechanism identified by Theorem~\ref{thm:main}.

\FloatBarrier
\section{Practical Implications and Limitations}
\label{sec:implications}
We build a unified and fair framework for analyzing how the generation order should depend on the data structure.
For other modalities such as video, audio, weather dynamics~\citep{nguyen2026omnicast,chen2026flowdas,jia2026forcingdas}, and proteins,
the same framework can be used to propose improved training strategies.
We also quantify how different inference orders affect generation through the closed-loop response $\bar{R}$,
which motivates future work on sampling strategies that improve this metric.

On the theoretical side, our analysis relies on simplifying assumptions:
the model conditions only on the immediately preceding token,
and each lag-$k$ conditional is estimated only from lag-$k$ pairs.
Although our synthetic experiments partially support both assumptions,
a real transformer does not satisfy them by construction,
and our comparison is between Cram\'er--Rao lower bounds rather than the realized errors,
so a gap remains between the analysis and actual training.
Nevertheless, the analysis provides a way to quantify the implicit data augmentation induced by random orders,
through pair coverage and the resulting Fisher information,
offering a new perspective for the theoretical analysis of generation order.

\section*{Acknowledgments}
LS, HZ, YJ, and QQ acknowledge funding support from NSF IIS-2402950, NSF IIS-2312842, ARO W911NF-25-1-0047, and ONR N00014-25-1-2339. QQ also acknowledges support from the Google Research Scholar Award and the Google TPU Research Award. HZ acknowledges support from the Rackham Predoctoral Fellowship, and YJ acknowledges support from the Riethmiller Fellowship.
 This work used A100 GPUs at NCSA Delta GPU from the Advanced Cyberinfrastructure Coordination Ecosystem: Services \& Support (ACCESS) program, which is supported by U.S. National Science Foundation grants \#2138259, \#2138286, \#2138307, \#2137603, and \#2138296.

\bibliography{iclr2027_conference}
\bibliographystyle{iclr2027_conference}

\newpage
\appendix
\renewenvironment{figure}[1][]{%
  \par\addvspace{10pt}\noindent
  \begin{minipage}{\linewidth}
  \captionsetup{type=figure}%
}{%
  \end{minipage}\par\addvspace{10pt}%
}
\renewenvironment{table}[1][]{%
  \par\addvspace{10pt}\noindent
  \begin{minipage}{\linewidth}
  \captionsetup{type=table}%
}{%
  \end{minipage}\par\addvspace{10pt}%
}

\section{Appendix}
\label{app:additional}

\subsection{Related Work}
\label{sec:apx}
\paragraph{Masked diffusion and autoregressive generative models.}
\emph{Masked diffusion for images.} MaskGIT generates from a fully masked canvas
by iterative parallel decoding~\citep{chang2022maskgit}, Muse scales the same
recipe to text-to-image~\citep{chang2023muse}, and MAR replaces the discrete
tokenizer with a per-token diffusion head so that the same masked prediction
works on continuous tokens~\citep{li2024mar}; MAR is the architecture our
framework builds on.
\emph{Masked diffusion for language.} D3PM defines diffusion in discrete state
spaces~\citep{austin2021d3pm}, SEDD learns the ratios of the data distribution
instead of the transitions~\citep{lou2024sedd}, MDLM reduces the masked case to a
simple likelihood bound~\citep{sahoo2024mdlm}, and LLaDA carries it to the scale
of a modern language model~\citep{nie2025llada}.
Another line diffuses continuous token embeddings instead of masking
tokens~\citep{li2022diffusion}, and stronger pretrained embeddings improve its
generation quality~\citep{zhang2026scaling}.
\emph{Autoregressive image generation.} PixelRNN generates pixels in raster
order~\citep{vandenoord2016pixelrnn}, VQGAN puts a transformer over discrete
image tokens~\citep{esser2021taming}, LlamaGen shows that a plain language-model
architecture over such tokens rivals diffusion~\citep{sun2024llamagen}, and VAR
keeps the autoregressive factorization but predicts the next scale rather than
the next token~\citep{tian2024var}.
\emph{Any-order autoregressive generation.} A causal transformer can
generate in any order once each token is told which position comes next.
$\sigma$-GPT introduces this double position
encoding~\citep{pannatier2024sigma}, and RAR, RandAR, and ARPG bring random
orders to causal image
models~\citep{yu2025randomized,pang2025randar,li2026autoregressive}. Which order is
better for images is still unsettled: on ImageNet, random order improves the causal
variant of MAR~\citep{li2024mar}, whereas SAR obtains a better FID with raster
order~\citep{liu2024customize}.

\paragraph{Comparing autoregressive and diffusion generation.}
Which paradigm is better turns out to depend on the axis of comparison. On
efficiency, masked diffusion reaches near-optimal perplexity in a constant number
of steps but needs a step count linear in sequence length to get sequences right,
which erases its advantage over autoregressive decoding~\citep{feng2025mdmtheory};
the culprit is parallel decoding, whose tokens are drawn from their marginals and
ignore one another~\citep{li2024promises,zhang2026genorder}. On sample efficiency
and scaling the evidence is mixed, with discrete diffusion reported as both less
efficient~\citep{fraij2025doubledescent} and competitive~\citep{vonrutte2025scaling}.
On capability the sign flips with the task: diffusion wins on problems demanding
global consistency and long-horizon planning~\citep{ye2024beyond}, yet its
arbitrary-order freedom can weaken reasoning~\citep{ni2026flexibility}.

All of these compare \emph{systems}, which differ at once in attention pattern,
training objective, supervised positions per step and number of decoding steps,
so an end-to-end difference cannot be attributed to any one of them. We hold all
of them fixed and vary only the token order (\Cref{sec:framework}), and we
separate the training stage from the inference stage. That is what lets us show
that the same order choice is right on images and wrong on text for
\emph{different} reasons at the two stages, and it recasts the parallel-decoding
inconsistency above as a question about the reveal schedule rather than about
diffusion versus autoregression.
The works closest to ours also vary only the order within one
architecture. On text, AO-GPT~\citep{xue2026any} and \citet{hong2026understanding}
find that, with the same training budget, left-to-right order reaches a lower loss
than a fixed random order or varying random orders. On images,
SAR~\citep{liu2024customize} reports FID for all pairs of six training and
inference orders. $\sigma$-GPT~\citep{pannatier2024sigma} compares random with
left-to-right training on text, mazes, and flight trajectories. We study language,
images, and synthetic data in one framework, and explain what the order changes at
each stage.

\paragraph{Interpolating between autoregression and diffusion.}
A separate line combines the two rather than choosing, mostly by controlling when
information becomes available: adapting an autoregressive checkpoint into a
diffusion language model~\citep{gong2024diffullama}, making the noise level
position-dependent so earlier tokens denoise
first~\citep{wu2023ardiffusion,chen2024diffusionforcing}, generalizing what is
predicted per step from one token to an arbitrary subset or a learned mask
schedule~\citep{ren2025nextx,hong2026unifying}, and training both objectives
jointly to switch modes at inference~\citep{fu2026nemotron}. These occupy the
interior of the axis we study; we measure its two endpoints under one
architecture, separately at each stage.

\paragraph{Generation order in other modalities.}
The output order changes how well a sequence model learns, as
\citet{vinyals2015order} show on language modeling and on synthetic graphical
models.
The order of the training examples matters as well: curriculum
learning presents easy examples first~\citep{bengio2009curriculum}, and
\citet{shi2024closer} explain why making adversarial examples gradually harder
improves robustness.
What counts as the natural order varies with the modality. It is physically given
in raw audio, where WaveNet generates samples forward in
time~\citep{vandenoord2016wavenet}; it is a design variable over neural audio
codec tokens, where MusicGen offsets successive codebooks with a delay
pattern~\citep{copet2023musicgen} and SoundStorm fills them by confidence-based
parallel decoding~\citep{borsos2023soundstorm}; it is imposed by convention in 3D
geometry, where MeshGPT sorts vertices and faces canonically before
tokenizing~\citep{siddiqui2024meshgpt}; and it is deliberately randomized in
protein design, where ProteinMPNN samples a uniform decoding
permutation~\citep{dauparas2022proteinmpnn}.

\subsection{Experimental Setup}
\label{app:setup}

\paragraph{Language.} The text models are GPT-style decoders with 24 layers, width $1536$, 12 attention heads of dimension $128$, MLP ratio $4$, rotary position embeddings, a $32{,}768$-token vocabulary, and a $2048$-token context ($0.68$B non-embedding parameters; $1.39$B in total including the token, output, and per-layer value embeddings). They are trained on $8.8$B tokens of ClimbMix~\citep{diao2025climb} with a batch of $2^{20}$ tokens, one model per order with an identical recipe. The tokenizer is also the same for all orders, since the vocabulary size alone affects how well a pretrained model performs~\citep{he2025pre}. The order enters the model through two learned position embeddings as in \Cref{sec:framework}, so every model can be evaluated and can generate under every order. End-to-end quality is measured by \emph{MAUVE}~\citep{pillutla2021mauve}, a two-sample distance between generated and real text in GPT-2-large feature space (higher is better); two disjoint real sets score $0.89$ against each other, which is the ceiling at our sample size. We also report the \emph{generation perplexity} of the samples under an independently trained oracle model (lower is better). Sampling protocol and the definitions of both metrics are given in \Cref{app:text-metrics}, which also reports a replication with 12-layer, 768-wide models (6 heads; $85$M non-embedding, $0.29$B total parameters).

\paragraph{Images.} The image model is a causal MAR: a 24-layer, 768-wide Transformer with 12 heads (MAR-Base, the encoder and decoder of MAR-B merged into a single causal stack) followed by a per-token diffusion head, an MLP of $6$ blocks and width $1024$ that uses $100$ denoising steps at inference; $206$M parameters in total. A buffer of $16$ class tokens precedes the image tokens (class-conditional, label dropout $0.1$ during training, no classifier-free guidance at inference). Classifier-free guidance improves image quality by pushing samples toward the class mean and amplifying class-specific features~\citep{li2026towards}, and guidance can also be built into training~\citep{he2026swift}. We use neither, since the best guidance strength may differ between orders and would add a second variable to the comparison. Images are modeled directly in pixel space at $32\times32$ resolution and partitioned into $4\times4$ patches, yielding a sequence of $8\times8=64$ tokens per image. Every model is trained on CIFAR-10 for a budget of $800$ epochs with batch size $256$, base learning rate $2\times10^{-4}$, and EMA decay $0.9999$. Every $100$ epochs, we compute FID on $10$k samples generated with the EMA weights in the model's own training order (no guidance), against the CIFAR-10 training set. All reported CIFAR-10 results (FID, teacher-forcing losses, closed-loop injection, and samples) use the EMA weights of the checkpoint with the lowest such FID, and each model uses this one checkpoint under every inference order. The rule selects the final epoch for the random model, whose FID keeps improving ($16.1$ at the end of training), and epoch $300$ for the AR, reverse, and fixed-random models, whose FID degrades afterwards as they overfit (AR: $25.1$ at epoch $300$ versus $45.3$ at the end of training). Early stopping therefore favors the single-order baselines. Diffusion models trained on limited data follow a similar course: they improve first and start to memorize later~\citep{bonnaire2026diffusion,li2026evaluating}. The reverse and fixed-random runs were stopped after epochs $715$ and $720$, well after their selected checkpoints. MAR-Tiny, used for the training-set-size sweep of \Cref{fig:mse-tiny}, has 12 layers, width $384$, 6 heads, and a $4$-block, $768$-wide diffusion head ($36$M parameters). End-to-end quality is measured by FID on $50$k samples against the training set. \Cref{app:ffhq} replicates the image experiments on FFHQ and reaches the same conclusion.

\paragraph{Synthetic data.} Each LDS sequence has $T=16$ tokens of dimension $d=12$; $\bm F$ is a random matrix rescaled to spectral radius $0.9$, $\bm x_0\sim\mathcal N(\bm 0,\bm I_d)$, and the noise standard deviation is $\sigma=0.3$. Shuffled LDS applies one fixed permutation $\pi$ to every sequence. The models are causal Transformers with the order-controlled design of \Cref{sec:framework}, whose head outputs the mean and full covariance of a Gaussian and which are trained by the Gaussian negative log-likelihood of \Cref{eq:train-loss}; the capacity sweep of \Cref{fig:mse-tiny}(b,\,e) varies depth and width from $10^4$ to $2\times10^7$ parameters. For the tabulated results on both ordinary and shuffled LDS, we use 3-layer Transformers with hidden dimension 96. Both AR and random models are trained on 50,000 sequences for 2,000 epochs. Their known ground-truth densities allow us to evaluate free generation using the per-token reverse KL:
\begin{equation}
\mathcal{K}_{\mathrm{rev}}
=
\frac{1}{T}\mathrm{KL}(p_{\bm{\theta}}\|q)
=
\frac{1}{T}\mathbb{E}_{\bm y\sim p_{\bm{\theta}}}
\left[
\log\frac{p_{\bm{\theta}}(\bm y)}{q(\bm y)}
\right].
\label{eq:lds-kl-rev}
\end{equation}
Here, $\bm y=(\bm y_0,\ldots,\bm y_{T-1})$ is a generated sequence of $T$ tokens, $p_{\bm{\theta}}$ is the model distribution, and $q$ is the true data distribution. This metric measures the discrepancy between the generated and true distributions.

\subsection{FFHQ-32: Replication of \texorpdfstring{\Cref{sec:observation,sec:analysis}}{Sections \ref*{sec:observation} and \ref*{sec:analysis}}}
\label{app:ffhq}

\paragraph{Setup.}
We repeat the whole of \Cref{sec:observation,sec:analysis} on FFHQ~\citep{karras2019style} at $32\times32$, using the identical recipe: causal MAR-Base with a per-token diffusion head, pixel space, $4\times4$ patches ($8\times8=64$ tokens), 800 epochs, one model per token order, and the same four orders. Images are the official $128\times128$ thumbnails box-downsampled to $32\times32$; we keep the official split, training on images $00000$--$59999$ ($60$k) and holding out $60000$--$69999$ ($10$k) for the test MSE. FFHQ carries no labels, so the models are unconditional (one class token) --- the only deviation from the CIFAR-10 setup. FID uses $50$k samples against the $60$k training images; the reference distribution differs from CIFAR-10, so FID values are comparable only within this section. The closed-loop measurement uses the same $\delta=0.05$ kick, the same $8$ injection steps and $256$ trajectory pairs, and the $\delta=0$ control is again bit-identical.

\begin{figure}[htbp]
\centering
\includegraphics[width=0.95\linewidth,trim=0 97 0 0,clip]{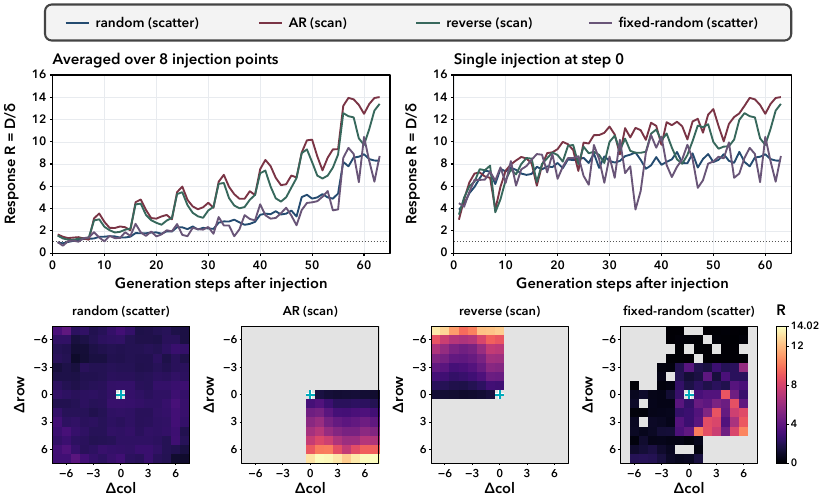}\\
\includegraphics[width=0.95\linewidth]{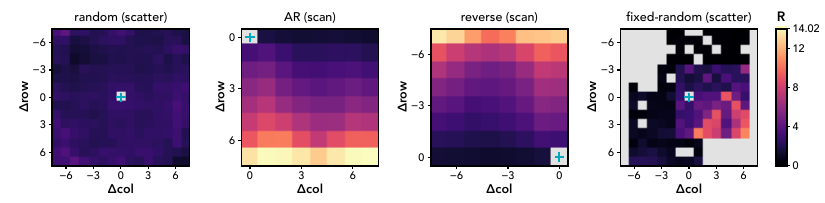}\\[2pt]
\caption{Closed-loop error injection on the FFHQ-32 random model, the counterpart of \Cref{fig:cloop}. \textbf{Top:} response $R(\Delta)$ versus steps after injection. \textbf{Bottom:} response as a function of the grid offset from the injected cell ($+$); as in \Cref{fig:cloop}, the AR and reverse maps show only the block that contains the later tokens, and gray marks offsets that no injection covers.}
\label{fig:ffhq-cloop}
\end{figure}

\paragraph{Results.}
All three conclusions of \Cref{sec:observation,sec:analysis} carry over. In \Cref{tab:ffhq-mse} the random model attains the lowest test MSE under every order, the single-order models' train-set advantage inverts at test time (AR $+52\%$, reverse $+51\%$, fixed-random $+89\%$, versus $+23\%$ for random order), and fixed-random behaves like the other single-order models. In \Cref{tab:ffhq-injection} and \Cref{fig:ffhq-cloop} scan orders amplify the injected error along the generation while scattered orders do not, and the ordering of the propagation totals $A$ again matches the ordering of FID. In \Cref{tab:ffhq-fid} order diversity alone is worth $7.9$ FID at the same fixed-random generation geometry ($5.62$ vs.\ $13.55$), scattered generation beats scan generation for the random model, and every single-order model collapses off its training order.

The one quantitative difference is the strength of the propagation: the scattered rows of \Cref{tab:ffhq-injection} match CIFAR-10 almost exactly ($A=80.4$ vs.\ $84.8$), but the scan rows are roughly halved ($148.7$ vs.\ $281$ for AR). Amplification relative to scattered generation drops from $3.3\times$ on CIFAR-10 to $1.8\times$ here, and the FID ratio moves with it ($2.83\times\!\to\!2.30\times$): on aligned faces the random model is correspondingly more robust to the inference order (worst-order FID $12.74$ versus $40.33$ on CIFAR-10). The excess inter-token correlation is weaker as well: AR generation raises the correlation between tokens by $+0.07$ over real FFHQ-32 images, about twice the value of the scattered orders ($+0.04$), compared with $+0.29$ versus $+0.07$--$+0.08$ on CIFAR-10; reverse generation shows no excess beyond the scattered orders ($+0.03$) even though it still amplifies the injected error in $R$ and $A$.

\begin{table}[htbp]
\centering
\begin{tabular}{lcccc}
\toprule
 & random & AR & reverse & fixed-random \\
\midrule
random       & \textbf{0.056} (0.045) & \textbf{0.055} & \textbf{0.055} & \textbf{0.056} \\
AR       & 0.213 & 0.062 (0.041) & 0.226 & 0.217 \\
reverse      & 0.212 & 0.228 & 0.062 (0.041) & 0.208 \\
fixed-random & 0.158 & 0.161 & 0.164 & 0.068 (0.036) \\
\bottomrule
\end{tabular}
\caption{Teacher-forcing diffusion MSE on the FFHQ-32 \emph{test} split (rows: training order; columns: inference order). Diagonal entries additionally show the \emph{training-set} MSE in parentheses. Compare \Cref{tab:mse}.}
\label{tab:ffhq-mse}
\end{table}

\begin{table}[htbp]
\centering
\resizebox{\columnwidth}{!}{%
\begin{tabular}{lcccc|c|c}
\toprule
& \multicolumn{6}{c}{FFHQ-32 (CIFAR-10)} \\
inference order
& $R$ (first 8) & $R$ (final 8)
& $A$ & $\bar R$ & excess corr. & FID \\
\midrule
fixed-random
& 1.32 & 1.62
& 78.2 (82.9) & 1.36
& $+0.04$ ($+0.07$)
& 5.62 (14.25) \\
random
& 1.25 & 1.68
& 80.4 (84.8) & 1.40
& $+0.04$ ($+0.08$)
& 5.55 (14.26) \\
reverse
& 1.59 & 4.82
& 131.8 (236) & 2.80
& $+0.03$ ($+0.19$)
& 10.33 (28.45) \\
AR
& 1.66 & \textbf{5.66}
& \textbf{148.7 (281)} & \textbf{3.19}
& $\mathbf{+0.07}$ ($\mathbf{+0.29}$)
& \textbf{12.74 (40.33)} \\
\bottomrule
\end{tabular}%
}
\caption{Closed-loop injection on the FFHQ-32 random model under four inference orders ($\delta=0.05$), with the CIFAR-10 values of \Cref{tab:injection-full} repeated for reference. $R$: response in units of the kick, averaged over $\Delta=1,\ldots,8$ and over the final 8 generation steps; $A$: total response; $\bar R$: mean response per downstream step; excess corr.: mean off-diagonal inter-token correlation of the generated samples minus that of real test images (FFHQ-32: $0.21$; CIFAR-10: $0.29$), computed as in \Cref{app:img-infer}.}
\label{tab:ffhq-injection}
\end{table}

\begin{table}[htbp]
\centering
\begin{tabular}{lcccc}
\toprule
 & random & AR & reverse & fixed-random \\
\midrule
random       & \textbf{5.55} & 12.74 & 10.33 & \textbf{5.62} \\
AR       & 282.0 & 11.08 & 242.6 & 298.3 \\
reverse      & 270.6 & 247.0 & 11.90 & 283.0 \\
fixed-random & 251.3 & 230.2 & 223.3 & 13.55 \\
\bottomrule
\end{tabular}
\caption{FID (50k samples) on FFHQ-32, pixel space (rows: training order; columns: inference order). Compare \Cref{tab:fid}.}
\label{tab:ffhq-fid}
\end{table}

\FloatBarrier
\subsection{ImageNet-100: Larger Scale and Higher Resolution}
\label{app:in100}

\paragraph{Setup.}
We repeat the training-order comparison of \Cref{tab:fid,tab:mse} on ImageNet-100, the $100$-class subset of ImageNet~\citep{deng2009imagenet} defined by \citet{tian2020contrastive}: $126{,}689$ training images and the $5{,}000$ validation images of these classes, center-cropped to $256\times256$. Images are encoded by the KL-16 VAE of \citet{li2024mar} into $16\times16=256$ latent tokens of dimension $16$, four times the sequence length of CIFAR-10. The model is a causal MAR of MAR-Large size: a 32-layer, 1024-wide Transformer with 16 heads (the encoder and decoder of MAR-L merged into a single causal stack, as for MAR-Base in \Cref{app:setup}), followed by a per-token diffusion head with $8$ blocks of width $1280$ that uses $100$ denoising steps at inference. A buffer of $64$ class tokens precedes the image tokens (label dropout $0.1$ during training, no classifier-free guidance at inference). We train one model each with the random, AR, and fixed-random orders; reverse is omitted because it behaves like AR in \Cref{tab:fid,tab:mse}. All three use batch size $512$, learning rate $2\times10^{-4}$ with a $30$-epoch linear warmup and no decay, and EMA decay $0.9999$, and are trained for $800$ epochs; evaluation uses the EMA weights. Each model is evaluated at its best checkpoint, selected by the online FID ($10$k samples under its training order, every $25$ epochs): epoch $800$ for random, $375$ for AR, and $325$ for fixed-random, so the two single-order models reach their best well before the end of their training. FID uses $50$k class-balanced samples against the training images. The teacher-forcing MSE follows \Cref{tab:mse}: the test loss is measured on the $5{,}000$ validation images and the training loss on $5{,}000$ training images, with $8$ stratified noise draws per token that are identical for all models.

\paragraph{Results.}
In \Cref{tab:in100-fid}, random-order training gives by far the best FID: $20.51$ under its own order, against $50.90$ for the AR model under AR order. Even under the same fixed-random order, the random model reaches $19.99$, far better than the $46.67$ of the model trained on that single order. \Cref{tab:in100-mse} shows that this advantage comes with less overfitting. The single-order models fit the training images better ($0.216$ and $0.231$) but generalize worse (test loss $0.294$ and $0.309$ under their own orders), a gap of $0.078$. The random model has the lowest test loss under every inference order and a gap of only $0.023$, about three times smaller. The two tables thus reproduce the CIFAR-10 findings of \Cref{tab:fid,tab:mse} at a larger scale and a higher resolution: random-order training reduces overfitting and gives better generation quality.

On the full ImageNet, random order improves the causal variant of
MAR, both with and without guidance~\citep{li2024mar}, whereas
SAR~\citep{liu2024customize} reports a better FID for AR than for random
training ($5.40$ vs.\ $7.76$). Its AR model likely overfits less than ours,
since it trains on about ten times as many images for a quarter of the
epochs. The augmentation method DistAug~\citep{jun2020distribution} likewise
gives large gains on CIFAR-10 but modest ones on ImageNet-64.

\begin{table}[h]
\centering
\begin{tabular}{lccc}
\toprule
 & \multicolumn{3}{c}{inference order} \\
\cmidrule(lr){2-4}
training order & random & AR & fixed-random \\
\midrule
random       & \textbf{20.51} & \textbf{39.85} & \textbf{19.99} \\
AR           & 249.5 & 50.90 & 228.9 \\
fixed-random & 234.1 & 179.7 & 46.67 \\
\bottomrule
\end{tabular}
\caption{FID ($50$k samples) on ImageNet-100 at $256\times256$, KL-16 latent space (rows: training order; columns: inference order). Compare \Cref{tab:fid}.}
\label{tab:in100-fid}
\end{table}

\begin{table}[h]
\centering
\begin{tabular}{lcccc}
\toprule
 & & \multicolumn{3}{c}{test loss by inference order} \\
\cmidrule(lr){3-5}
training order & train loss & random & AR & fixed-random \\
\midrule
random       & 0.255 & \textbf{0.278} & \textbf{0.277} & \textbf{0.278} \\
AR           & 0.216 & 0.612 & 0.294 & 0.608 \\
fixed-random & 0.231 & 0.546 & 0.572 & 0.309 \\
\bottomrule
\end{tabular}
\caption{Teacher-forcing diffusion MSE on ImageNet-100 (rows: training order). The training loss is evaluated under the training order on training images; test losses are evaluated on validation images under the indicated inference orders. Compare \Cref{tab:mse}.}
\label{tab:in100-mse}
\end{table}

\FloatBarrier
\subsection{Additional Training-Stage Results on Images}
\label{app:img-train}

\begin{figure}[t]
\centering
\includegraphics[width=\linewidth]{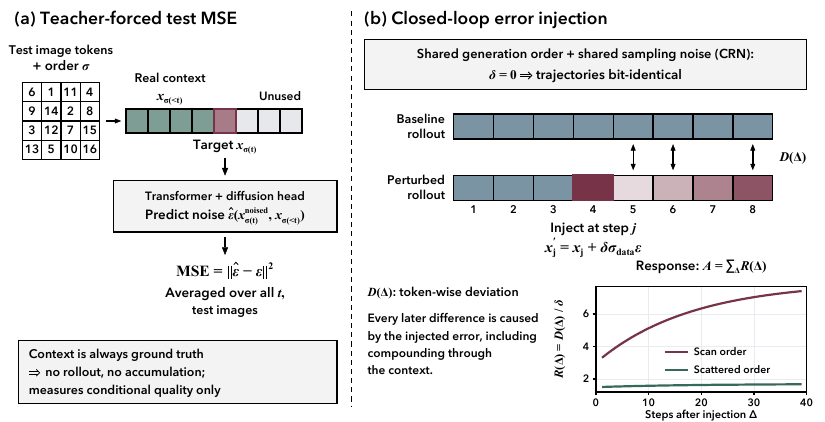}
\caption{How the two stage-specific quantities are measured. \textbf{(a)} Teacher-forcing test MSE: the tokens of a test image are arranged in the inference order $\Pi$; every position is predicted from its \emph{ground-truth} prefix and the diffusion noise-prediction MSE is averaged over positions and images. No rollout is involved, so this isolates the quality of the learned conditionals. \textbf{(b)} Closed-loop error injection: two rollouts share the inference order and all diffusion sampling noise; only the token sampled at step $t_0$ receives a small kick $\delta\,\sigma_{\mathrm{data}}\,\bm{\varepsilon}$. The token-wise deviation $D(\Delta)$ at every later step is caused solely by the injected error, including its compounding through the context; $R(\Delta)=D(\Delta)/\delta$ and $A=\sum_\Delta R(\Delta)$ summarize the propagation.}
\label{fig:schematic}
\end{figure}

\Cref{fig:schematic} illustrates the two stage-specific measurements used in \Cref{sec:emp-train,sec:emp-infer}: the teacher-forcing MSE, which scores every token from its ground-truth prefix without any rollout, and closed-loop error injection, which perturbs a single sampled token and tracks its effect on the rest of the generation.

\begin{figure}[t]
\centering
\includegraphics[width=\linewidth]{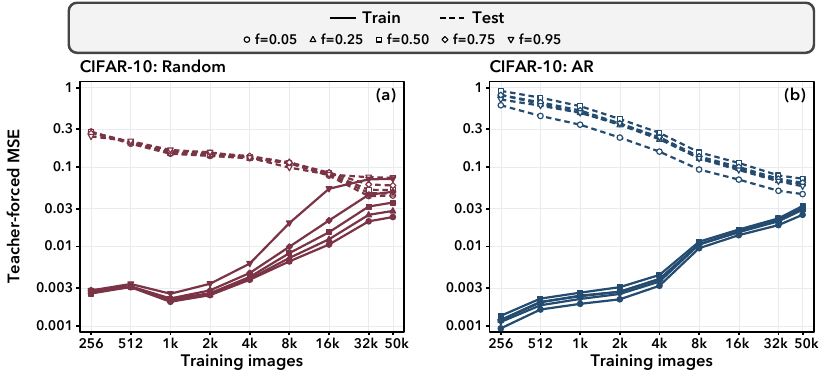}
\caption{Counterpart of \Cref{fig:mse-tiny}(a,\,d) on CIFAR-10 at MAR-Base ($206$M): teacher-forcing diffusion MSE on training images (solid) and test images (dashed) as a function of the training-set size, split by the masked fraction $f$, for \textbf{(a)} the random model and \textbf{(b)} the AR model. Same update budget and vertical scale as \Cref{fig:mse-tiny}.}
\label{fig:mse-base}
\end{figure}

\paragraph{Effect of model size.} \Cref{fig:mse-base} repeats \Cref{fig:mse-tiny} at MAR-Base ($206$M), and the same ordering holds one octave to the right. At MAR-Tiny the random model's train and test curves have merged by $16$k images (test/train ratio $1.0$--$1.3$ at every $f$), whereas the AR model needs the full $50$k to reach the same state and is still a factor $1.7$--$2.1$ apart at $16$k; at MAR-Base the random model has merged at $f=0.95$ by $32$k and is within $1.4$--$1.9$ at $50$k, while the AR model is still a factor $1.8$--$2.2$ apart at $50$k. Dividing the parameter count by six thus shifts the transition of both models to the left by roughly a factor of four in data, whereas at either capacity order diversity is worth a factor of about three to four in training images: capacity sets where the transition happens, and order sets how much data it takes to cross it.

Two details of \Cref{fig:mse-tiny,fig:mse-base} are specific to order. The random model's residual train--test gap grows as the masked fraction $f$ decreases (at MAR-Base and $50$k images it is $1.0$ at $f=0.95$ and $1.9$ at $f=0.05$), so its memorization is conditional on having context, as one expects when the conditioning pattern itself is randomized during training; the AR model shows no such dependence because its context is always the same AR prefix. In the small-data regime the AR model's test MSE is \emph{higher} with more context ($f=0.5$) than with less ($f=0.95$): its conditionals are valid only on training prefixes, and an unseen prefix takes it off the learned manifold.

The test loss of every single-order model rises sharply under other inference orders (\Cref{tab:tf}), since its training data do not cover the contexts that arise there. Domain adaptation studies this kind of shift between training and test, and bounds the test error in terms of the training error and the discrepancy between the two distributions~\citep{ben2010theory,shi2023adversarial,shi2025adversarially}.

\FloatBarrier
\subsection{Sample-Level Memorization on Images}
\label{app:img-mem}

\begin{figure}[t]
\centering
\includegraphics[width=\linewidth]{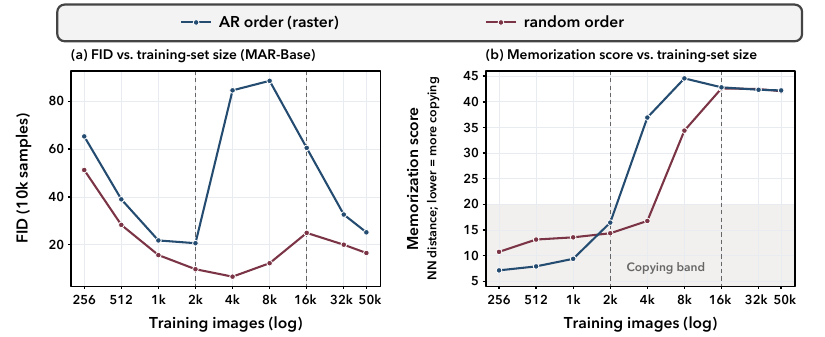}
\caption{Data-regime sweep on CIFAR-10 at fixed capacity (MAR-Base, $156{,}000$ gradient updates per run): \textbf{(a)} FID and \textbf{(b)} memorization score for the AR and random models as the training set grows from $256$ to $50{,}000$ images. The two dashed lines mark the boundaries between the three data regimes discussed in the text; the shaded band is the copying regime calibrated by the small-data runs.}
\label{fig:fid-mem}
\end{figure}

\paragraph{Memorization score.} For each model we draw $10{,}000$ class-balanced samples with the settings used for FID (EMA weights of the best checkpoint, cfg $1.0$, inference order equal to training order), embed them together with the training images by DINOv2 ViT-B/14 (CLS token, $32\to224$ bicubic), and take for every sample the Euclidean distance to its nearest training image. The memorization score is the mean of these distances, so lower means closer to the training set. Its scale is calibrated by the runs themselves: models trained on a few hundred images, whose samples are visibly copies, score $7$--$17$, whereas models that generalize saturate near $42$; the shaded band in \Cref{fig:fid-mem} marks this copying regime. The score is a population statistic and must be read together with FID: a low score with good FID is copying, a high score with good FID is generalization, and a high score with bad FID is drift.

\paragraph{Three data regimes.} \Cref{fig:fid-mem} sweeps the training-set size from $256$ to $50{,}000$ images at a fixed update budget (MAR-Base, $156{,}000$ updates per run); the dashed lines at $2$k and $16$k separate three regimes. (i) \emph{Copying} ($n\le2$k): both models sit inside the copying band, but the AR model sits deeper in it (score $7.1$--$9.4$ against $10.7$--$13.6$ for the random model at $n\le1$k), i.e.\ it replicates its training images more directly. FID does not measure generalization here: it improves with $n$ simply because a larger training subset, reproduced, lies closer to the full training set. (ii) \emph{Transition} ($2$k$<n\le16$k): the AR model leaves the copying band abruptly between $2$k and $4$k (score $16.5\to36.9$) and its FID collapses at the same point ($20.6\to84.6$, and $88.5$ at $8$k), so its samples are neither copies nor good images. The random model stays in the band until $4$k, where its FID of $6.6$ equals the FID of those $4096$ real images against the full training set (it reproduces its training subset rather than generalizing better), and then leaves the band between $4$k and $8$k with only a mild FID bump (peak $24.9$ at $16$k). (iii) \emph{Generalization} ($n\ge16$k): the scores of both models saturate near $42$ and are indistinguishable from each other, while FID improves monotonically with data and the random model stays ahead ($16.5$ vs.\ $25.1$ at $50$k). Random-order training therefore reduces sample-level replication when data are scarce and removes the unstable transition between memorizing and generalizing; on the full training set neither model copies, and the conditional-level overfitting of \Cref{tab:mse} shows up as drift rather than as replication. Training repeatedly on generated samples drives diffusion models through the opposite transition, from generalization to memorization~\citep{shi2026closer}.

\FloatBarrier
\subsection{Image Inference Stage: Response Curves, Spatial Maps, and Caveats}
\label{app:img-infer}

\begin{figure}[t]
\centering
\includegraphics[width=0.85\linewidth]{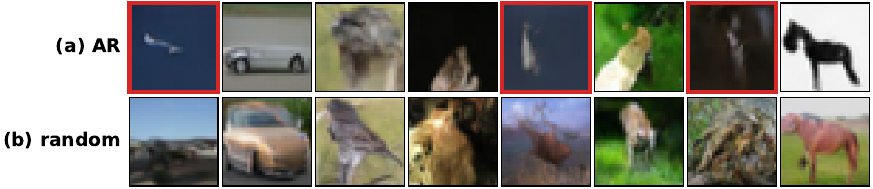}
\caption{Samples of the random-order CIFAR-10 model under \textbf{(a)} AR and \textbf{(b)} random inference order; each column shares the class label and sampling seed. Red frames mark collapsed samples (near-constant images, pixel standard deviation below $25$ on the $0$--$255$ scale).}
\label{fig:samples-order}
\end{figure}

\paragraph{Closed-loop injection.} Two generation trajectories share the same inference order and all diffusion sampling noise (a $\delta=0$ control yields bit-identical trajectories); only the token sampled at one step $t_0$ is perturbed by a small kick $\delta\,\sigma_{\mathrm{data}}\,\bm{\varepsilon}$ with $\delta=0.05$ and $\bm{\varepsilon}\sim\mathcal{N}(\bm{0},\bm{I})$, so any later difference between the two trajectories is caused by the injected shift. The response $R(\Delta)$ is the deviation of the token generated $\Delta$ steps after the injection in units of the kick, $A=\sum_{\Delta\ge1}R(\Delta)$ its total and $\bar R$ its mean per downstream step, averaged over $8$ injection steps and $256$ trajectory pairs. All measurements use the random model, whose conditional quality is order-independent (\Cref{tab:mse}), so differences across inference orders reflect propagation alone.

\begin{table}[t]
\centering
\caption{Full closed-loop injection statistics for the CIFAR-10 random model (MAR-Base) under four inference orders ($\delta=0.05$). $R$: response in units of the kick, averaged over $\Delta=1,\ldots,8$ (immediately after injection) and over the final 8 generation steps; $A$: total response; $\bar R$: mean response per downstream step; excess corr.: mean off-diagonal inter-token correlation of the generated samples minus that of real CIFAR-10 test images ($0.29$). The last column repeats the FID of the same model under the same inference order (from \Cref{tab:fid}): stronger propagation goes with worse FID.}
\label{tab:injection-full}
\begin{tabular}{lcccc|c|c}
\toprule
inference order & $R$ (first 8) & $R$ (final 8) & $A$ & $\bar R$ & excess corr. & FID \\
\midrule
random       & 1.36 & 1.83 & 84.8 & 1.52 & $+0.08$ & 14.26 \\
fixed-random & 1.41 & 1.76 & 82.9 & 1.48 & $+0.07$ & 14.25 \\
reverse      & 3.18 & 6.57 & 236  & 5.40 & $+0.19$ & 28.45 \\
AR       & 3.11 & \textbf{8.45} & \textbf{281} & \textbf{6.50} & $\mathbf{+0.29}$ & \textbf{40.33} \\
\bottomrule
\end{tabular}
\end{table}

\begin{figure}[t]
\centering
\includegraphics[width=0.95\linewidth,trim=0 97 0 0,clip]{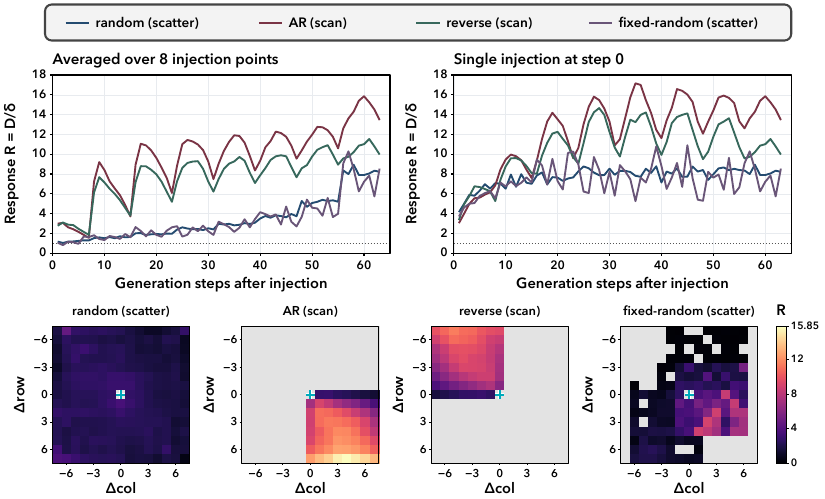}\\
\includegraphics[width=0.95\linewidth]{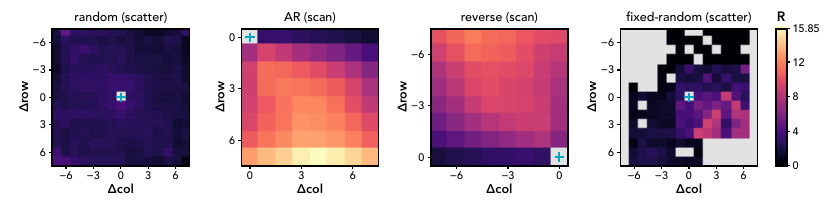}\\[2pt]
\caption{Closed-loop error injection on the CIFAR-10 random model (MAR-Base). \textbf{Top:} response $R(\Delta)$ versus steps after injection --- scan orders amplify the injected error along the generation, scattered orders do not. \textbf{Bottom:} response as a function of the grid offset from the injected cell ($+$); the four maps share one color scale. Every scan-order injection hits the first token generated in a row, so the later tokens lie only below and to the right of it under AR, and only above and to the left under reverse; the maps show only this block. Under AR the influence grows along the scan direction; under random order it is uniform and isotropic. The fixed-random map is uneven because all trajectories share one permutation, so its 8 injections hit only 8 cells (gray: offsets that none of them covers). \Cref{fig:teaser} shows the AR map and the same block of the random map.}
\label{fig:cloop}
\end{figure}

\Cref{fig:cloop} shows the closed-loop response of \Cref{sec:emp-infer} as a function of the number of steps after the injection and of the grid offset from the injected cell. \Cref{tab:injection-full} lists the full statistics: under scan orders the response \emph{grows} along the generation, from about $3$ times the kick immediately after the injection to $6.6$--$8.5$ times in the final steps, whereas under scattered orders it stays flat at $1.4$--$1.8$; the total $A$ orders the four inference orders exactly as FID does. Two caveats apply to these statistics. The response is sublinear in the kick size $\delta$, so $A$ is comparable only at a fixed $\delta$; and it is comparable only across inference orders of the same model, since across models it is confounded with the per-step error magnitude. The excess correlation is computed by standardizing every generated token by the per-position, per-channel mean and standard deviation of the real test images, computing for each channel the $64\times64$ Pearson correlation matrix between token positions, averaging it over channels, and taking the mean of its off-diagonal entries; the value for real test images is $0.29$. Under AR generation the excess is present at every grid distance, including the most distant token pairs.

\FloatBarrier
\subsection{Image Inference Stage: Sensitivity to the Fixed-Random Permutation}
\label{app:perm-sens}

\paragraph{Setup.} The fixed-random order used throughout the paper is a single random permutation $\bar\Pi_0$. To test whether the inference-stage results depend on this particular choice, we generate with the CIFAR-10 random model under five further permutations $\bar\Pi_1,\dots,\bar\Pi_5$, each drawn independently and uniformly from $\mathcal{S}_T$, and under the Halton order~\citep{besnier2025halton}. The Halton order is a structured scattered order: it reveals the cells of the $8\times8$ token grid in the order of the two-dimensional Halton sequence with bases $2$ and $3$, so that the revealed tokens cover the image evenly at every step. \citet{besnier2025halton} proposed it as the token scheduler of MaskGIT~\citep{chang2022maskgit}; here it is used as a fixed position order with one token per step. FID follows the protocol of \Cref{tab:fid} and $\bar R$ the closed-loop injection of \Cref{app:img-infer} ($\delta=0.05$).

\begin{table}[t]
\centering
\caption{Shift accumulation $\bar R$ and FID of the CIFAR-10 random model under six fixed-random permutations and the Halton order. $\bar\Pi_0$ is the permutation used in the rest of the paper; the last three rows repeat \Cref{tab:injection} for reference.}
\label{tab:perm-sens}
\begin{tabular}{lcc}
\toprule
inference order & $\bar R$ & FID \\
\midrule
fixed-random, $\bar\Pi_0$ & 1.48 & 14.25 \\
fixed-random, $\bar\Pi_1$ & 1.62 & 14.69 \\
fixed-random, $\bar\Pi_2$ & 1.52 & 14.44 \\
fixed-random, $\bar\Pi_3$ & 1.67 & 14.82 \\
fixed-random, $\bar\Pi_4$ & 1.73 & 14.70 \\
fixed-random, $\bar\Pi_5$ & 1.53 & 14.27 \\
fixed-random, mean $\pm$ std over $\bar\Pi_0,\dots,\bar\Pi_5$ & $1.59\pm0.10$ & $14.53\pm0.24$ \\
\midrule
Halton~\citep{besnier2025halton} & 1.24 & 14.84 \\
\midrule
random  & 1.52 & 14.26 \\
reverse & 5.40 & 28.45 \\
AR      & 6.50 & 40.33 \\
\bottomrule
\end{tabular}
\end{table}

\paragraph{Results.} \Cref{tab:perm-sens} shows that all six fixed-random permutations fall in a narrow band, with $\bar R$ between $1.48$ and $1.73$ and FID between $14.25$ and $14.82$, whereas the scan orders raise $\bar R$ to $5.4$--$6.5$ and FID to $28$--$40$. The Halton order falls in the same regime as the fixed-random permutations, with $\bar R=1.24$ and FID $14.84$. Generation quality and shift accumulation are therefore not sensitive to the choice of permutation: what matters at inference is the scattered geometry of the order, not the particular permutation.

\FloatBarrier
\subsection{Bidirectional Masked Models: Inference Order and Attention Type}
\label{app:bidir}

\paragraph{Inference orders in a bidirectional masked model.} To test whether the inference-stage findings depend on causal attention, we evaluate the official MAR-L checkpoint~\citep{li2024mar}, a bidirectional masked model trained with random orders on ImageNet $256\times256$, under five inference orders: random, fixed-random, the Halton order of \Cref{app:perm-sens}, AR, and reverse. All orders use the same sampling settings (no classifier-free guidance, $50$k samples); the teacher-forcing MSE and $\bar R$ are measured as in \Cref{tab:mse,tab:injection}.

\begin{table}[h]
\centering
\begin{tabular}{lccc}
\toprule
inference order & teacher-forcing MSE & $\bar R$ & FID \\
\midrule
random       & 0.2580 & 0.54 & 2.68 \\
fixed-random & 0.2585 & 0.60 & 2.72 \\
Halton~\citep{besnier2025halton} & 0.2580 & 0.56 & 2.64 \\
\midrule
AR           & 0.2584 & 3.06 & 4.57 \\
reverse      & 0.2642 & 3.29 & 7.35 \\
\bottomrule
\end{tabular}
\caption{The official bidirectional MAR-L~\citep{li2024mar} on ImageNet $256\times256$ under five inference orders: teacher-forcing MSE, shift accumulation $\bar R$, and FID ($50$k samples, no classifier-free guidance). Compare \Cref{tab:injection}.}
\label{tab:bidir-orders}
\end{table}

\Cref{tab:bidir-orders} shows the same pattern as CIFAR-10. The scattered orders give nearly the same FID ($2.64$--$2.72$), while the scan orders are clearly worse ($4.57$--$7.35$) and have $5$--$6$ times the $\bar R$. AR and random order have almost the same teacher-forcing MSE ($0.2584$ vs.\ $0.2580$), so the FID gap comes from shift accumulation during generation, not from worse conditional predictions. The inference-stage conclusions therefore carry over to bidirectional masked models.

\paragraph{Attention type.} We also train the original bidirectional MAR with exactly the recipe of our causal model (same capacity, data, and training budget; random-order training and generation for both), so that the two models differ only in the attention structure and in how the order is given to the model. \Cref{tab:bidir-attn} reports FID on $50$k samples. The difference caused by the attention type is much smaller than the difference caused by the order: at MAR-Base on CIFAR-10, the attention type changes FID by $3.6$, whereas switching the inference order of the same causal model from random to AR changes it by $26.1$ (\Cref{tab:fid}). To remove the interference of different attention structures, we therefore compare all orders under the same causal attention.

\begin{table}[h]
\centering
\begin{tabular}{lcccc}
\toprule
 & \multicolumn{2}{c}{CIFAR-10} & \multicolumn{2}{c}{FFHQ-32} \\
\cmidrule(lr){2-3}\cmidrule(lr){4-5}
model & bidirectional & causal & bidirectional & causal \\
\midrule
MAR-Tiny ($36$M)  & 15.92 & 20.42 & 6.32 & 6.57 \\
MAR-Base ($206$M) & 10.70 & 14.26 & 4.71 & 5.55 \\
\bottomrule
\end{tabular}
\caption{FID ($50$k samples) of bidirectional and causal MAR trained with the same recipe, both with random-order training and generation.}
\label{tab:bidir-attn}
\end{table}

\FloatBarrier
\subsection{Text Metrics: Generation Perplexity, Sample Entropy, and MAUVE}
\label{app:text-metrics}

\paragraph{Setup details.} Test bpb is measured on $21$M validation tokens; the training-set value uses a random sample of the training documents with the same protocol. For end-to-end quality, every cell draws $128$ unconditional samples of $256$ tokens at temperature $1$ under the given inference order, read back in natural order. The same pattern shown in \Cref{tab:bpb} holds for 12-layer models trained with the same recipe (AR model $0.848$ vs.\ random model $1.156$ under AR; train/val gaps $\le1.4\%$).

Generation perplexity is measured under an independently trained oracle of the same architecture and tokenizer:
\[
\mathrm{PPL}_{\mathrm{gen}}
=\exp\!\left\{
\mathbb{E}_{\bm Y\sim p_{\bm\theta}}
\left[-\frac{1}{T}\log p_{\mathrm{oracle}}(\bm Y)\right]
\right\},
\]
where $T$ is the number of tokens per generated sample. Real validation text scores $16.0$. Its logarithm is the per-token reverse cross-entropy, $\log\mathrm{PPL}_{\mathrm{gen}}=[H(p_{\bm\theta})+\mathrm{KL}(p_{\bm\theta}\Vert p_{\mathrm{oracle}})]/T$, so it pays for the model's own entropy and rewards degeneration. The literature therefore pairs it with the \emph{sample entropy}, the mean unigram Shannon entropy per sample (real text $4.77$). \Cref{tab:genppl} reports both for every cell of the training-order $\times$ generation-order matrix. MAUVE is computed by embedding both sample sets with GPT-2-large, jointly quantizing them into $25$ clusters, and scoring the area under the divergence frontier of the two cluster histograms, averaged over $5$ $k$-means seeds; the reference is the same $128$ held-out chunks throughout, and two further disjoint real sets of that size score $0.893$ and $0.885$ against it. Under a paired $96$-of-$128$ subsampling test, the MAUVE gap between fixed-random and AR generation for the random model is positive in $100\%$ of replicates, and the gap between random and AR in $97\%$. The samples themselves show the failure mode that generation perplexity rewards: the AR samples of the random model have entropy $4.18$ and a $19\%$ $4$-gram repetition rate, against $4.85$--$4.86$ and $0.2\%$ under the scattered orders, and the fixed-random model has entropy $1.2$--$1.5$ under every order.

\begin{table}[t]
\centering
\begin{tabular}{lcccc}
\toprule
 & random & AR & reverse & fixed-random \\
\midrule
random       & 152.3 / 4.85 & 69.7 / 4.18 & 137.6 / 4.55 & 163.5 / 4.86 \\
AR          & 2252 / 4.81 & \textbf{35.1} / 4.81 & 1171 / 4.80 & 2323 / 4.82 \\
reverse      & 2402 / 4.81 & 1230 / 4.81 & \textbf{48.6} / 4.83 & 2572 / 4.83 \\
fixed-random & 14.5$^\dagger$ / 1.51 & 7.8$^\dagger$ / 1.19 & 8.4$^\dagger$ / 1.30 & 12.6$^\dagger$ / 1.40 \\
\bottomrule
\end{tabular}
\caption{Generation perplexity / sample entropy of text samples from the 24-layer ClimbMix models (rows: training order; columns: inference order). Perplexity is measured under an independent oracle; entropy is the mean per-sample unigram entropy in nats. Real validation text: $16.0$ / $4.77$. $^\dagger$The fixed-random model degenerates into repetition under every order (entropy $1.2$--$1.5$), so its low perplexity does not indicate quality.}
\label{tab:genppl}
\end{table}

\FloatBarrier

\subsection{Inference Stage on Text: Shift Accumulation and a Second Two-Sample Distance}
\label{app:text-infer}
\label{sec:text-infer}

\Cref{sec:emp-infer} measures shift accumulation on images. This section runs the same injection experiment on the
24-layer text models and asks what accounts for the MAUVE ordering of \Cref{tab:text-mauve}. Throughout, the
model is the random-order one, whose teacher-forcing bpb is flat across inference orders
($0.907$--$0.939$, first row of \Cref{tab:bpb}), so its per-step conditional quality is order-independent
and any terminal difference must come from what happens to an error after it is made. In brief, the experiment reproduces the two-tier split of the image result: one flipped token changes $82$--$86$ of the $256$ tokens under a scan order against $24$--$25$ under a scattered order. On text, however, the AR order is the causal order of the data itself, so part of this amplification is intrinsic to language and the number of changed tokens no longer orders the end-to-end metric; the damage of an error, scored by an oracle, does. The rest of this section gives the details.

\paragraph{Closed-loop injection.}
Discreteness replaces the shared diffusion noise by a maximal coupling: at every step both chains' conditionals
are known, so the same token is drawn with probability $1-\mathrm{TV}$ and the two chains otherwise draw from
the residuals. Identical histories therefore give identical tokens --- a no-injection control is bit-identical,
the analogue of the $\delta=0$ check --- and $R(\Delta)=\mathbb{E}[\mathrm{TV}]$ is exactly the probability that the
token generated $\Delta$ steps after the injection differs. At step $t_0$ the perturbed chain resamples from the
full conditional. We report $A=\sum_{\Delta\ge1}R(\Delta)$, the expected number of the $256$ tokens changed by
one injected error, over $8$ injection positions.

\paragraph{Propagation reproduces the image result, but $A$ is the wrong summary on text.}
\Cref{tab:text-infer} shows the same two-tier split as \Cref{tab:injection}: one flipped token changes
$82$--$86$ tokens under a scan order against $24$--$25$ under a scattered order, and under a scan order the two
chains diverge at the very next step (median lag $1$) whereas under a scattered order they stay identical for
$15$--$20$ steps and $14\%$ of pairs never diverge at all. But $A$ does not order the four cells the way the
end-to-end metric does: it ranks reverse ($85.9$) marginally \emph{worse} than AR ($82.3$). This is expected on
text and is not a defect of the measurement. $A$ is a property of the sampler's dynamics under the given order,
and the AR order is the causal order of the data, so a large response there is a property of language itself --- an exact
model would propagate under AR too. On images, where no scan direction is causal, the two coincide and $A$
alone orders the FID column; on text they must be separated.

\paragraph{The damage of an error, not the number of tokens it changes.}
We therefore score the \emph{cost} of a propagated error rather than its extent. Both completed texts are read
back in natural order and scored by the same independent oracle used for generation perplexity, and we sum the
per-position NLL difference over the whole text:
\[
 \Delta\mathrm{NLL}=\sum_{\text{natural positions }t}\Big[-\log p_{\mathrm{oracle}}({\bm{x}}^{+}_t\mid {\bm{x}}^{+}_{<t})
 +\log p_{\mathrm{oracle}}(\bm x_t\mid {\bm{x}}_{<t})\Big],
\]
averaged over injection positions and trajectory pairs, where ${\bm{x}}^{+}$ is the perturbed rollout. $A$ counts how
many tokens one error changes; $\Delta\mathrm{NLL}$ measures how much worse it makes the sample. It separates
AR from reverse by a factor of two and spans a factor of $16$ across the row, and its ordering ---
random $0.54$, fixed-random $2.40$, reverse $4.25$, AR $8.72$ --- is the ordering of the MAUVE column of
\Cref{tab:text-mauve} up to the two scattered cells, which MAUVE cannot separate at $n=128$ (their paired
difference is positive in only $85\%$ of subsampling replicates). The damage is visible in the samples as
degeneration: the $4$-gram repetition rate rises from $0.2\%$ under the scattered orders to $7\%$ under reverse
and $19\%$ under AR.

\paragraph{A second two-sample distance.}
Because MAUVE quantizes the feature space before taking a divergence, we check the end-to-end ordering with a
metric that does not: the unbiased $\mathrm{MMD}^2$~\citep{gretton2012mmd} on the same GPT-2-large features, with
an RBF kernel whose bandwidth is the median pairwise distance \emph{within the real set} and is therefore fixed
across cells. Unlike an $f$-divergence it is an integral probability metric, so it charges absolute displacement
of the generated distribution instead of whitening it by the data covariance; two disjoint real sets score
$0.6$ and $1.2$ against the reference, which is the floor at this sample size. Its ordering of the four cells is
exactly that of $\Delta\mathrm{NLL}$, including the two scattered cells that MAUVE leaves tied.
\Cref{tab:text-mmd} gives the full matrix, which agrees with \Cref{tab:text-mauve} everywhere:
single-order models near the floor on their own order ($4.3$ and $2.1$) and collapsed off it ($53$--$66$), and the
fixed-random model degenerates under every order ($28$--$32$).

Reading the two modalities together: scan orders amplify a single error in both, and this is what the framework
of \Cref{sec:framework} predicts. What differs is the terminal cost. On images the amplification is
itself the whole cost and $A$ alone orders the FID column. On text part of the amplification is the data's own
causal structure, and only the damaging part reaches the sample, where it shows up as degeneration into
repetition loops --- which a likelihood-type score rewards and a two-sample distance penalizes. This is why
\Cref{tab:genppl} and \Cref{tab:text-mauve} disagree on the random model's row.
\begin{table}[t]
\centering
\resizebox{\columnwidth}{!}{%
\begin{tabular}{lccc|cc|ccc}
\toprule
inference order
& $A$ & median lag & never
& $\Delta\mathrm{NLL}$ & rep-$4$
& $\mathrm{MMD}^2\!\times\!10^3$ & MAUVE & gen ppl \\
\midrule
random
& 24.4 & 15 & 0.15
& \textbf{0.54} & 0.002
& \textbf{10.0} & 0.653 & 152.3 \\
fixed-random
& 25.3 & 20 & 0.14
& 2.40 & 0.001
& 10.6 & \textbf{0.764} & 163.5 \\
reverse
& 85.9 & 1 & 0.05
& 4.25 & 0.073
& 14.5 & 0.661 & 137.6 \\
AR
& 82.3 & 1 & 0.10
& 8.72 & 0.191
& 17.6 & 0.315 & \textbf{69.7} \\
\bottomrule
\end{tabular}%
}
\caption{Closed-loop injection on the 24-layer random-order text model under four inference orders. $A$: expected
number of the $256$ tokens changed by one injected error; median lag: generation steps until the two chains
first differ; never: fraction of pairs that never diverge; $\Delta\mathrm{NLL}$: total oracle NLL damage of one
injected error, in nats; rep-$4$: fraction of repeated $4$-grams in the samples of that cell. The last three
columns repeat the $\mathrm{MMD}^2$ of \Cref{tab:text-mmd}, the MAUVE of \Cref{tab:text-mauve} and the
generation perplexity of \Cref{tab:genppl} for the same cells. $\Delta\mathrm{NLL}$ orders the two
two-sample distances; $A$ does not, and generation perplexity runs the other way.}
\label{tab:text-infer}
\end{table}

\begin{table}[t]
\centering
\begin{tabular}{lcccc}
\toprule
 & random & AR & reverse & fixed-random \\
\midrule
random       & \textbf{10.0} & 17.6 & 14.5 & 10.6 \\
AR          & 65.6 & \textbf{4.3} & 53.5 & 63.1 \\
reverse      & 63.9 & 58.4 & \textbf{2.1} & 60.0 \\
fixed-random & 28.3 & 31.9 & 30.1 & 30.9 \\
\bottomrule
\end{tabular}
\caption{Unbiased $\mathrm{MMD}^2$ ($\times10^{3}$, lower is better) between generated and real ClimbMix text (24-layer models)
(rows: training order; columns: inference order), the check on \Cref{tab:text-mauve}. GPT-2-large
features, RBF kernel with a bandwidth fixed across all cells. Two disjoint real sets of the same size score
$0.6$ and $1.2$ against the reference, so that range is the floor at $n=128$, not $0$.}
\label{tab:text-mmd}
\end{table}
\FloatBarrier
\subsection{Inference Stage on Text: Confidence-Based Decoding}
\label{app:text-confidence}

\paragraph{Setup.} Diffusion language models trained with random masking are often decoded by confidence instead of in a random order. We decode the 24-layer random-order text model in this way: at each step, the model predicts every empty position, fills the position whose predicted distribution has the largest top-$1$ probability, and samples its token at temperature $1$. One position is filled per step, as for the other inference orders, so only the order adapts to the sample. We compare it with random decoding of the same model and use the AR model decoded in AR order as the reference. Samples and metrics follow \Cref{app:text-metrics}. $A$ follows the closed-loop injection of \Cref{app:text-infer}; since the two chains may choose different positions after the injection, $A$ counts the positions whose final tokens differ. Teacher-forcing bpb uses the confidence order chosen on the true prefix. Because this order costs $T^2$ queries per sequence, bpb is measured on the first $512$ validation sequences ($1.05$M tokens); both rows of \Cref{tab:conf-infer} use these sequences and the same code.

\begin{table}[t]
\centering
\caption{Generation quality of the random-order text model under random and confidence-based decoding, with the AR model decoded in AR order as the reference. Entropy is the mean per-sample unigram entropy in nats. Bold: best model; italic: the better of the two decodings of the random model. The random and AR rows repeat \Cref{tab:text-mauve} and \Cref{app:text-metrics}.}
\label{tab:conf-quality}
\begin{tabular}{llccc}
\toprule
training order & inference order & MAUVE ($\uparrow$) & gen.\ ppl ($\downarrow$) & entropy \\
\midrule
random & random     & \textit{0.653} & 152.3 & 4.85 \\
random & confidence & 0.539 & \textit{111.6} & 4.54 \\
AR     & AR         & \textbf{0.868} & \textbf{35.1} & 4.81 \\
\midrule
real text & -- & 0.893 & 16.0 & 4.77 \\
\bottomrule
\end{tabular}
\end{table}

\begin{table}[t]
\centering
\caption{Teacher-forcing bpb and closed-loop injection of the random-order text model under random and confidence-based decoding. $A$: expected number of the $256$ tokens changed by one injected error.}
\label{tab:conf-infer}
\begin{tabular}{lcc}
\toprule
inference order & teacher-forcing bpb ($\downarrow$) & $A$ \\
\midrule
random     & 0.894 & 23.7 \\
confidence & 0.889 & 118.1 \\
\bottomrule
\end{tabular}
\end{table}

\paragraph{Generation quality.} \Cref{tab:conf-quality} shows that the two metrics rank the two decodings oppositely: confidence decoding is better on generation perplexity ($111.6$ vs.\ $152.3$), random decoding on MAUVE ($0.653$ vs.\ $0.539$). Generation perplexity mainly measures the coherence between tokens. By committing the most confident position first, confidence decoding avoids local errors as far as possible, but it is prone to collapse: its diversity (entropy $4.54$ vs.\ $4.77$ for real text) and its global distribution deviate from those of real text~\citep{zheng2025masked,ni2026flexibility}. MAUVE instead measures quality at the level of the distribution. Random decoding avoids shift accumulation and thereby keeps the global statistics of its samples consistent with real text.

\paragraph{Error propagation.} \Cref{tab:conf-infer} makes this concrete. Confidence decoding propagates errors far more strongly: one wrong token changes $118.1$ of the $256$ tokens, five times as many as under random decoding. This is because confidence decoding nearly degenerates into AR generation, as also observed by \citet{ni2026flexibility}: $57\%$ of its steps fill the position next to the previous one. It therefore retains the error propagation of AR generation.

\paragraph{The AR model remains better under either order.} It is the best on both MAUVE and generation perplexity, and its teacher-forcing bpb is $0.706$ against $0.907$--$0.939$ for the random model (\Cref{tab:bpb}), a gap that the $0.005$ bpb gain of confidence decoding cannot close. This is consistent with \Cref{tab:text-mauve}: on language, the random model does not reach the AR model under any inference order.

\paragraph{When would confidence decoding beat random decoding?} Since confidence decoding reduces the per-step error but may cause extra error propagation, we expect it to have an advantage when:
\begin{enumerate}[leftmargin=*,topsep=0pt,itemsep=0pt]
    \item \textit{The per-step difficulty depends strongly on the order.} On Sudoku, for example, adaptive decoding raises the accuracy from below $7\%$ to about $90\%$~\citep{kim2025train}; on text, however, the gain is only $0.005$ bpb.
    \item \textit{The confident positions are spread over the sequence}, so that the order stays scattered and errors stay local. On images, for example, replacing the confidence scheduler of MaskGIT with the spatially uniform Halton order lowers FID~\citep{besnier2025halton}.
\end{enumerate}

\FloatBarrier
\subsection{Training Stage on Text: Heavy Data Reuse}
\label{app:text-reuse}

\paragraph{Setup.} The image models see each training image $800$ times, whereas the text models of \Cref{app:setup} see the corpus only about once. To test whether the image--text difference comes from this difference in data reuse rather than from the dependency structure, we retrain the four $24$-layer text models on a $225$M-token subset of ClimbMix for $40$ passes ($8{,}600$ steps with a batch of $2^{20}$ tokens, $9.0$B tokens in total, about as many as in the main runs). Apart from the training data and the number of steps, the recipe is that of \Cref{app:setup}. After every pass we measure the validation and training bpb of each model under its training order, and we evaluate each model at its best checkpoint, selected by the validation bpb: after $21$ passes for random, $2$ for AR and reverse, and $3$ for fixed-random. The bpb follows \Cref{tab:bpb}, and MAUVE and generation perplexity follow \Cref{app:text-metrics}.

\begin{table}[t]
\centering
\caption{MAUVE ($\uparrow$) of the $24$-layer text models trained for $40$ passes on a $225$M-token ClimbMix subset, at their best checkpoints (rows: training order; columns: inference order). Compare \Cref{tab:text-mauve}.}
\label{tab:reuse-mauve}
\begin{tabular}{lcccc}
\toprule
 & \multicolumn{4}{c}{inference order} \\
\cmidrule(lr){2-5}
training order & random & AR & reverse & fixed-random \\
\midrule
random       & 0.692 & 0.343 & 0.254 & 0.634 \\
AR           & 0.008 & \textbf{0.739} & 0.014 & 0.011 \\
reverse      & 0.012 & 0.026 & \textbf{0.837} & 0.014 \\
fixed-random & 0.053 & 0.029 & 0.047 & 0.039 \\
\bottomrule
\end{tabular}
\end{table}

\begin{table}[t]
\centering
\caption{Generation perplexity ($\downarrow$) of the same models (rows: training order; columns: inference order). Real text scores $16.0$. The fixed-random model degenerates into repetition under every order, which explains its low perplexity.}
\label{tab:reuse-genppl}
\begin{tabular}{lcccc}
\toprule
 & \multicolumn{4}{c}{inference order} \\
\cmidrule(lr){2-5}
training order & random & AR & reverse & fixed-random \\
\midrule
random       & 278.0 & 313.8 & 367.4 & 260.5 \\
AR           & 1720.0 & \textbf{76.4} & 1166.4 & 1782.6 \\
reverse      & 1896.0 & 707.6 & \textbf{80.8} & 2010.5 \\
fixed-random & 22.5 & 10.6 & 11.7 & 25.7 \\
\bottomrule
\end{tabular}
\end{table}

\begin{table}[t]
\centering
\caption{Training and validation bpb of the same models under their own training orders, at their best checkpoints. Gap: validation minus training bpb.}
\label{tab:reuse-gap}
\begin{tabular}{lcccc}
\toprule
training order & training bpb & validation bpb & gap ($\downarrow$) & passes at best \\
\midrule
random       & 0.920 & 1.058 & 0.138 & 21 \\
AR           & 0.851 & 0.938 & 0.086 & 2 \\
reverse      & 0.872 & 0.954 & 0.082 & 2 \\
fixed-random & 1.093 & 1.180 & 0.088 & 3 \\
\bottomrule
\end{tabular}
\end{table}

\begin{figure}[t]
\centering
\includegraphics[width=\linewidth]{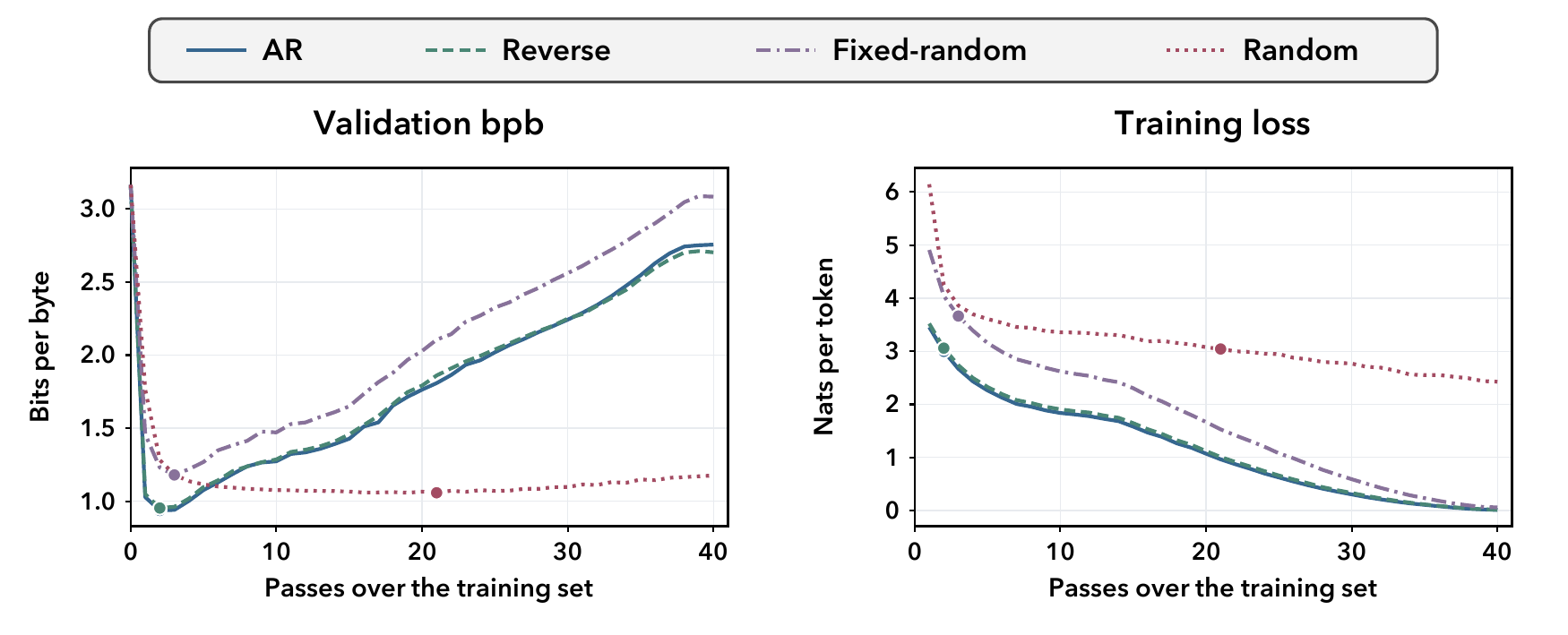}
\caption{Validation bpb (left) and training loss (right; exponential moving average of the per-step loss, in nats per token) of the four text models over $40$ passes on the $225$M-token ClimbMix subset, each under its own training order. Dots mark the best checkpoints, selected by the validation bpb.}
\label{fig:text-reuse-curves}
\end{figure}

\paragraph{End-to-end quality.} As in \Cref{tab:text-mauve}, the scan orders still beat the random order. Under their own orders, the AR and reverse models reach MAUVE $0.739$ and $0.837$ (\Cref{tab:reuse-mauve}) and generation perplexity $76.4$ and $80.8$ (\Cref{tab:reuse-genppl}), against $0.692$ and $278.0$ for the random model. The fixed-random model degenerates into repetition under every order: its sample entropy is $1.5$--$2.0$ nats, against $4.77$ for real text.

\paragraph{Generalization gap.} Under heavy reuse the models do overfit, yet the random model does not have a smaller gap than the single-order models: its gap is the largest of the four ($0.138$, against $0.082$--$0.088$; \Cref{tab:reuse-gap}). On CIFAR-10, by contrast, random-order training shrinks the gap and acts as data augmentation (\Cref{tab:mse}).

\paragraph{Convergence.} Every model reaches its best validation bpb well within the $40$ passes and degrades afterwards while its training loss keeps falling (\Cref{fig:text-reuse-curves}), so $40$ passes suffice for every order to fully exploit the data. The AR and reverse models overfit after $2$ passes, whereas the random model keeps improving until pass $21$. Even so, the best random model ($1.058$) is worse than the AR model after a single pass ($1.029$).

Under heavy data reuse, our observations on language therefore remain unchanged: the scan orders still beat the random order, and random-order training brings no augmentation benefit. The image--text difference comes from the dependency structure, not from data reuse.

\FloatBarrier
\subsection{Shuffled LDS with multiple data permutations}
\label{app:multiple-data-permutations}

\paragraph{Setup.}
The shuffled LDS of~\Cref{subsec:data-order} uses one data permutation shared across
all sequences. Here we fix a pool of $M$ permutations, with
$M\in\{1,5,10,100,1000,10000,50000\}$.
When constructing each data split, each sequence independently draws
$\pi$ uniformly from the pool and is reordered as
$\bm{x}^{\mathrm{shuf}}_t=\bm{x}_{\pi(t)}$.
These assignments remain fixed during training.
The data permutation $\pi$ is hidden from the model and is distinct from
the training and inference order $\Pi$.
We use $T=16$, $d=12$, $50{,}000$ training sequences, and $8{,}192$
sequences for each of validation and test.
We sweep ten model capacities from $13$k to $21.1$M parameters and
train for up to $5{,}000$ epochs, with checkpoints selected by validation
NLL under each model's training order and early stopping after $100$
epochs without improvement.
Both models are evaluated under the AR order.
We report teacher-forcing test NLL per token, since the observed
distribution is a mixture over data permutations and its entropy
is not evaluated exactly.

\begin{figure}[t]
\centering
\includegraphics[width=\linewidth]{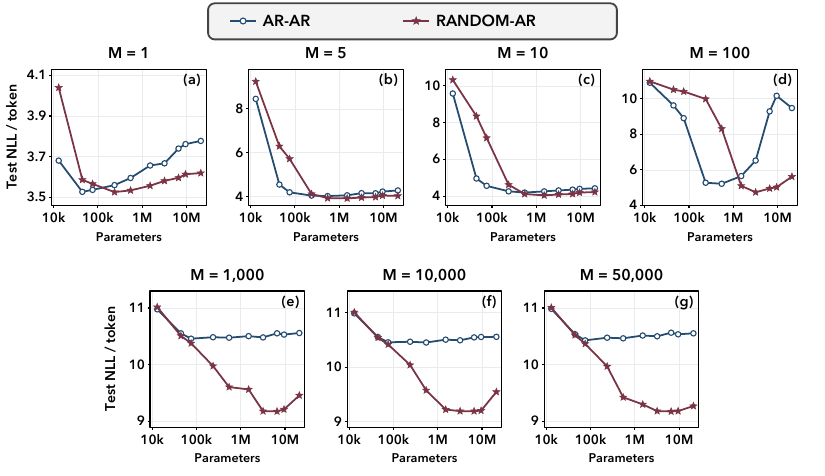}
\caption{Teacher-forcing test NLL per token versus model capacity on
shuffled LDS with $M$ data permutations. Both models are evaluated under
the AR order: AR--AR denotes AR training and RANDOM--AR denotes
random-order training. Each panel corresponds to one pool size and uses
its own vertical scale. Each configuration is a single run.}
\label{fig:lds-multiple-data-permutations}
\end{figure}

\paragraph{Results.}
\Cref{fig:lds-multiple-data-permutations} shows that random-order
training attains lower test NLL at larger capacities for every pool
size, while AR training can be better for smaller models.
At $3.2$M parameters and $M=100$, random-order training achieves
$4.744$ versus $6.525$ for AR; for $M\geq1000$, its advantage at this
capacity is about $1.3$ nats per token.
For $M=1$, however, the lowest test NLL across the tested capacities
is nearly identical for the two methods ($3.527$ for AR and $3.526$
for random order).
The training benefit therefore extends beyond a single shared data
permutation, but remains dependent on model capacity and the
permutation pool.

\section{Proofs for the controlled LDS analysis}
\label{app:lds-theory}

This section compares AR and random training under the same conditional
distribution, error measure, and bias constraint. We first establish a
common error lower bound determined by the information in the observations,
then compare the information induced by the two orders, and finally
discuss extensions to exact KL and joint KL.

\subsection{Proof of Theorem~\ref{thm:main}}
\label{app:lds-proofs}

\subsubsection{Definition of conditional KL}
\label{app:lds-conditional-kl}

Both training methods estimate the same $q_k$ and are therefore
evaluated under the same true input distribution.
Let $\bm{C}_t=\operatorname{Cov}(\bm{x}_t)$. Then
\begin{equation}
\bm{C}_0=\bm{I}_d,
\qquad
\bm{C}_t
=
\bm{F}\bm{C}_{t-1}\bm{F}^\top
+
\sigma^2\bm{I}_d.
\end{equation}
For the fitted distribution
$\widehat p_k(\cdot\mid\bm{x})
=\mathcal N(\widehat{\bm{B}}_k\bm{x},
\widehat{\bm{S}}_k)$,
where $\widehat{\bm{S}}_k\succ0$, define
\begin{equation}
K_k
=
\frac1{T-k}
\sum_{t=0}^{T-k-1}
\mathbb E_{\bm{x}\sim\mathcal N(\bm{0},\bm{C}_t)}
\operatorname{KL}\!\left(
q_k(\cdot\mid\bm{x})
\,\Vert\,
\widehat p_k(\cdot\mid\bm{x})
\right).
\label{eq:risk}
\end{equation}
The evaluation inputs are independent of the training set.
The expected conditional forward KL is
\[
\mathcal K_{\mathrm{fwd}}^{k}
=
\mathbb E_{\mathrm{train}}[K_k],
\]
where the expectation includes the training data and training
orders; for shuffled LDS, it also averages over the uniformly
sampled data permutation $\pi$, held fixed across sequences
and epochs.

\subsubsection{Bounded bias derivative}
\label{app:lds-bias}

To state the bias condition, arrange all entries of $\bm{B}_k$ and the distinct entries of the
symmetric matrix $\bm{S}_k$ into a parameter vector
$\bm{\theta}$, with true value $\bm{\theta}_0$
and estimator $\widehat{\bm{\theta}}$.
The vector $\bm{\theta}$ represents the conditional distribution
parameters to be estimated, rather than neural network weights. Define
\begin{equation}
\bm{b}(\bm{\theta})
=
\mathbb E_{\bm{\theta}}
[\widehat{\bm{\theta}}]
-
\bm{\theta},
\qquad
\dot{\bm{b}}
=
\left.
\frac{\partial\bm{b}(\bm{\theta})}
{\partial\bm{\theta}}
\right|_{\bm{\theta}=\bm{\theta}_0}.
\end{equation}
Here, $\bm{b}$ is the bias averaged over the training data and
orders, and $\dot{\bm{b}}$ is its derivative with respect to
the true parameter.
For the conditional forward KL $K_k$ defined in
\Cref{app:lds-conditional-kl}, write
\begin{equation}
\bm{G}_k
=
\left.
\nabla_{\widehat{\bm{\theta}}}^{\,2}
K_k(\widehat{\bm{\theta}})
\right|_{\widehat{\bm{\theta}}=\bm{\theta}_0},
\qquad
\|\bm{v}\|_{\bm{G}_k}
=
\sqrt{\bm{v}^\top\bm{G}_k\bm{v}}.
\label{eq:gdefinition}
\end{equation}
The matrix $\bm{G}_k$ is the Hessian of KL with respect to the
fitted parameters; its positive definiteness is established in
\Cref{app:lds-quadratic}.
Assume that both training methods satisfy the same relative bound
$0\le\eta<1$:
\begin{equation}
\|\dot{\bm{b}}\bm{v}\|_{\bm{G}_k}
\le
\eta\|\bm{v}\|_{\bm{G}_k}
\qquad
\text{for all }\bm{v}.
\label{eq:biascondition}
\end{equation}
This condition limits the rate of change of the bias while allowing
$\bm{b}(\bm{\theta}_0)\ne\bm{0}$.

\subsubsection{The quadratic term of KL}
\label{app:lds-quadratic}

To express the conditional KL in terms of parameter errors, write
$\Delta\bm{B}=\widehat{\bm{B}}_k-\bm{B}_k$
and
$\Delta\bm{S}=\widehat{\bm{S}}_k-\bm{S}_k$.
By the Gaussian KL formula, for a fixed input $\bm{x}$,
\begin{equation}
\begin{aligned}
&\operatorname{KL}\!\left(
q_k(\cdot\mid\bm{x})
\,\Vert\,
\widehat p_k(\cdot\mid\bm{x})
\right)
\\
&\quad=
\frac12\left[
\log\frac{\det\widehat{\bm{S}}_k}{\det\bm{S}_k}
-d
+\operatorname{tr}
(\widehat{\bm{S}}_k^{-1}\bm{S}_k)
+\bm{x}^\top\Delta\bm{B}^\top
\widehat{\bm{S}}_k^{-1}
\Delta\bm{B}\bm{x}
\right].
\end{aligned}
\label{eq:fixedinput}
\end{equation}
Average the input covariances $\bm{C}_t$ over all available
starting times, and denote the result by
\begin{equation}
\overline{\bm{C}}_k
=
\frac1{T-k}
\sum_{t=0}^{T-k-1}\bm{C}_t.
\end{equation}
Averaging \Cref{eq:fixedinput} gives
\begin{equation}
K_k
=
\frac12\left[
\log\frac{\det\widehat{\bm{S}}_k}{\det\bm{S}_k}
-d
+\operatorname{tr}
(\widehat{\bm{S}}_k^{-1}\bm{S}_k)
+\operatorname{tr}\!\left(
\widehat{\bm{S}}_k^{-1}
\Delta\bm{B}\overline{\bm{C}}_k
\Delta\bm{B}^\top
\right)
\right].
\label{eq:exact}
\end{equation}
Expand \Cref{eq:exact} to second order in the fitted parameters
$\widehat{\bm{\theta}}$ around the true value
$\bm{\theta}_0$.
Both KL and its first derivative vanish at the true value, and the
quadratic term is
\begin{equation}
\begin{aligned}
\mathcal Q_k
&=
\frac12\operatorname{tr}\!\left(
\bm{S}_k^{-1}\Delta\bm{B}
\overline{\bm{C}}_k\Delta\bm{B}^\top
\right)
+
\frac14\operatorname{tr}\!\left(
\bm{S}_k^{-1}\Delta\bm{S}
\bm{S}_k^{-1}\Delta\bm{S}
\right)
\\
&=
\frac12
(\widehat{\bm{\theta}}-\bm{\theta}_0)^\top
\bm{G}_k
(\widehat{\bm{\theta}}-\bm{\theta}_0).
\end{aligned}
\label{eq:q}
\end{equation}
Since $\bm{S}_k,\overline{\bm{C}}_k\succ0$, we have
$\bm{G}_k\succ0$. Near the true parameter,
\begin{equation}
K_k
=
\mathcal Q_k
+
O(\|\widehat{\bm{\theta}}
-\bm{\theta}_0\|^3).
\label{eq:local}
\end{equation}
In a sufficiently small neighborhood, the remainder is bounded by a
constant times the cube of the parameter error.
We next establish a finite-sample lower bound on
$\mathbb E_{\mathrm{train}}\mathcal Q_k$, then connect it to exact KL
in \Cref{app:lds-exact-kl}.

\subsubsection{Joint Fisher information and a common lower bound}
\label{app:lds-information}

The training methods differ in the observations available to them.
We represent these observations through joint Fisher information
and derive a common lower bound.

\paragraph{Parameter space and regularity conditions.}
To define derivatives in all directions of
$\bm{\theta}=(\bm{B}_k,\bm{S}_k)$,
allow the noise covariance near the true value to vary from
$\sigma^2\bm{I}_d$ to a general positive definite matrix
$\bm{\Omega}$, and require the mapping
\begin{equation}
(\bm{F},\bm{\Omega})
\longmapsto
\left(
\bm{F}^k,
\sum_{r=0}^{k-1}
\bm{F}^r\bm{\Omega}(\bm{F}^r)^\top
\right)
=
(\bm{B}_k,\bm{S}_k)
\label{eq:family}
\end{equation}
to have an invertible derivative matrix at the true value.
Thus, nearby conditional parameters uniquely determine a nearby
joint LDS distribution.
For $k=1$, we have $\bm{B}_1=\bm{F}$ and
$\bm{S}_1=\bm{\Omega}$, so this condition holds
automatically; for general $k$, the results require it as an
additional condition.
For example, when $\bm{F}=a\bm{I}_d$ and $0<|a|<1$,
the derivative matrix is block lower triangular, with diagonal blocks
$\bm{H}\mapsto ka^{k-1}\bm{H}$
and
$\bm{L}\mapsto
(\sum_{r=0}^{k-1}a^{2r})\bm{L}$,
both of which are invertible.
Here, $\bm{H}$ is a perturbation direction of $\bm{F}$,
and $\bm{L}$ is a symmetric perturbation direction of
$\bm{\Omega}$.

Unlike the expansion in \Cref{app:lds-quadratic} with respect
to the fitted parameters, Fisher information differentiates along
the true LDS parameter family above.
We assume that the estimator is a fixed function of the training
observations, does not depend on the unknown true value, has finite
second moments, and permits differentiation under the integral.
The assumption in \Cref{eq:biascondition} is imposed on this parameter
space; all information matrices and bias derivatives are evaluated
at $\bm{\theta}_0$.
If the estimator uses additional restrictions, such as a known noise
covariance, the lower bound must be recomputed in the corresponding
parameter space.

\paragraph{Exposure sets and their information.}
We retain the single-token conditioning and fixed-lag observation
assumptions from the main text.
Fix $k$ and $E$, let $\bm{x}_t^{(n)}$ denote token $t$ of
sequence $n$, and define
\begin{equation}
C_n
=
\bigcup_{e=1}^{E}
\bigl\{
(t,t+k):
\ \bm{x}_t^{(n)}
\to\bm{x}_{t+k}^{(n)}
\text{ are adjacent in epoch }e
\bigr\},
\label{eq:exposure}
\end{equation}
where $0\le t<T-k$ and the arrow requires the indicated forward
direction.
The set $C_n$ contains the pairs of original indices exposed in
sequence $n$, with repeated pairs recorded only once.
Below, $C$ denotes such a set for a single sequence; it is distinct
from the covariance matrix $\bm{C}_t$.
Concatenate the values at the endpoints in $C$ in original time
order, removing duplicates, to form $\bm{w}_C$;
let $\bm{w}_n$ denote the values selected by $C_n$ from
sequence $n$.
Even when different sequences have the same $C_n$, their values
remain distinct samples.
Only these indices and endpoint values are used to estimate $q_k$;
no observations of other tokens are additionally used.

Write the joint density of a nonempty $\bm{w}_C$ as
$f_{\bm{\theta}}(\bm{w}_C)$.
Its Gaussian covariance is determined by
\begin{equation}
\operatorname{Cov}(\bm{x}_t,\bm{x}_{t'})
=
\bm{C}_t(\bm{F}^{t'-t})^\top
\quad(t\le t'),
\qquad
\bm{C}_t
=
\bm{F}^t(\bm{F}^t)^\top
+
\sum_{r=0}^{t-1}
\bm{F}^r\bm{\Omega}(\bm{F}^r)^\top
\end{equation}
and thus retains shared tokens and correlations between different
pairs. Define the score and joint Fisher information as
\begin{equation}
\bm{u}_C
=
\nabla_{\bm{\theta}}
\log f_{\bm{\theta}}(\bm{w}_C),
\qquad
\bm{J}_k(C)
=
\mathbb E[\bm{u}_C\bm{u}_C^\top],
\qquad
\bm{u}_{\varnothing}=\bm{0},
\quad
\bm{J}_k(\varnothing)=\bm{0}.
\label{eq:fisher}
\end{equation}
The score is the derivative of the observed log density with respect
to the true parameter; $\bm{J}_k(C)$ is its second moment.
Under a random design, the average information from one sequence is
$\bm{J}=\mathbb E_C[\bm{J}_k(C)]$.

\paragraph{The biased Cram\'er--Rao inequality and a common lower bound.}
Let $s\in\{\mathrm{ordinary},\mathrm{shuf}\}$ denote the data setting
and $o\in\{\mathrm{AR},\mathrm{rand}\}$ the training method.
For $\bm{J}$ and $\mathcal B$, subscripts indicate the lag and
data setting, and superscripts indicate the training method.

\begin{proposition}[Common error lower bound]
\label{prop:lds-common-bound}
For $N$ independent training sequences, under the assumptions and
regularity conditions above, if $\bm{J}_{k,s}^{o}(E)\succ0$, then
\begin{equation}
\mathbb E_{\mathrm{train}}\mathcal Q_{k,s,o}(E)
\ge
\mathcal B_{k,s}^{o}(E),
\qquad
\mathcal B_{k,s}^{o}(E)
=
\frac{(1-\eta)^2}{2N}
\operatorname{tr}\!\left(
\bm{G}_k\bm{J}_{k,s}^{o}(E)^{-1}
\right).
\label{eq:bound}
\end{equation}
\end{proposition}
The two training methods share $\bm{G}_k$ and $\eta$;
their lower bounds differ through the average joint information
$\bm{J}_{k,s}^{o}(E)$.

\begin{proof}
For $N$ independent training sequences, their observed values are
conditionally independent given all exposure sets.
The total score is therefore
\begin{equation}
\bm{u}
=
\nabla_{\bm{\theta}}
\log\prod_{n=1}^N
f_{\bm{\theta}}(\bm{w}_n\mid C_n)
=
\sum_{n=1}^N\bm{u}_n,
\qquad
\bm{u}_n
=
\nabla_{\bm{\theta}}
\log f_{\bm{\theta}}(\bm{w}_n\mid C_n).
\end{equation}
For any fixed observation set, the density integrates to $1$, so
\[
\mathbb E_{\bm{\theta}}\bm{u}_C
=
\int
\nabla_{\bm{\theta}}
\log f_{\bm{\theta}}(\bm{w}_C)
f_{\bm{\theta}}(\bm{w}_C)
\,d\bm{w}_C
=
\nabla_{\bm{\theta}}
\int f_{\bm{\theta}}(\bm{w}_C)
\,d\bm{w}_C
=
\bm{0}.
\]
Thus, when $n\ne m$, we have
$\mathbb E[
\bm{u}_n\bm{u}_m^\top
\mid C_1,\ldots,C_N
]=\bm{0}$, and hence
\begin{equation}
\mathbb E\bm{u}=\bm{0},
\qquad
\operatorname{Cov}(\bm{u})
=
\sum_{n=1}^N
\mathbb E[\bm{u}_n\bm{u}_n^\top]
=
N\bm{J}.
\label{eq:total}
\end{equation}
This identity also holds when all sequences share a random $\pi$:
first condition on the design, then average over it.
The number of training epochs $E$ affects $\bm{J}$ through
the exposure sets; it does not provide $NE$ independent sequences.

Denote all observations and the design collectively by $\bm{w}$;
the integrals below include summation over the discrete design.
Since the estimation rule does not depend on the unknown true value,
\begin{equation}
\begin{aligned}
\frac{\partial}{\partial\bm{\theta}}
\mathbb E_{\bm{\theta}}
[\widehat{\bm{\theta}}]
&=
\int
\widehat{\bm{\theta}}(\bm{w})
\bigl(
\nabla_{\bm{\theta}}
f_{\bm{\theta}}(\bm{w})
\bigr)^\top
\,d\bm{w}
\\
&=
\mathbb E_{\bm{\theta}}
[\widehat{\bm{\theta}}\bm{u}^\top]
=
\operatorname{Cov}
(\widehat{\bm{\theta}},\bm{u})
=
\bm{I}+\dot{\bm{b}}.
\end{aligned}
\label{eq:scoreidentity}
\end{equation}
The last step follows from
$\mathbb E_{\bm{\theta}}
\widehat{\bm{\theta}}
=
\bm{\theta}+\bm{b}(\bm{\theta})$.
Let $\bm{A}=\bm{I}+\dot{\bm{b}}$ and temporarily assume
$\bm{J}\succ0$; positive definiteness of the information matrices
being compared is verified in
\Cref{app:lds-order-information}.
Taking $\bm{M}=\bm{A}(N\bm{J})^{-1}$ gives
\[
\operatorname{Cov}\!\left(
\widehat{\bm{\theta}}
-\mathbb E\widehat{\bm{\theta}}
-\bm{M}\bm{u},
\bm{u}
\right)
=
\bm{A}-\bm{M}(N\bm{J})
=
\bm{0}.
\]
Define the residual vector
\[
\bm{r}
=
\widehat{\bm{\theta}}
-\mathbb E\widehat{\bm{\theta}}
-\bm{A}(N\bm{J})^{-1}\bm{u}.
\]
Using
$\operatorname{Cov}
(\widehat{\bm{\theta}},\bm{u})=\bm{A}$
and
$\operatorname{Cov}(\bm{u})=N\bm{J}$,
the full expansion is
\begin{equation}
\begin{aligned}
\operatorname{Cov}(\bm{r})
={}&
\operatorname{Cov}(\widehat{\bm{\theta}})
-
\operatorname{Cov}
(\widehat{\bm{\theta}},\bm{u})
(N\bm{J})^{-1}\bm{A}^\top
\\
&-
\bm{A}(N\bm{J})^{-1}
\operatorname{Cov}
(\bm{u},\widehat{\bm{\theta}})
+
\bm{A}(N\bm{J})^{-1}
\operatorname{Cov}(\bm{u})
(N\bm{J})^{-1}\bm{A}^\top
\\
={}&
\operatorname{Cov}(\widehat{\bm{\theta}})
-
\bm{A}(N\bm{J})^{-1}\bm{A}^\top
-
\bm{A}(N\bm{J})^{-1}\bm{A}^\top
\\
&+
\bm{A}(N\bm{J})^{-1}
(N\bm{J})
(N\bm{J})^{-1}\bm{A}^\top
\\
={}&
\operatorname{Cov}(\widehat{\bm{\theta}})
-
\frac1N
\bm{A}\bm{J}^{-1}\bm{A}^\top
\succeq\bm{0}.
\end{aligned}
\label{eq:cr}
\end{equation}
The last step uses the positive semidefiniteness of covariance
matrices. Thus,
\[
\operatorname{Cov}(\widehat{\bm{\theta}})
\succeq
\frac1N
(\bm{I}+\dot{\bm{b}})
\bm{J}^{-1}
(\bm{I}+\dot{\bm{b}})^\top.
\]
By the assumption in \Cref{eq:biascondition},
\begin{equation}
\begin{aligned}
\|(\bm{I}+\dot{\bm{b}})\bm{v}\|_{\bm{G}_k}
&\ge
\|\bm{v}\|_{\bm{G}_k}
-
\|\dot{\bm{b}}\bm{v}\|_{\bm{G}_k}
\ge
(1-\eta)\|\bm{v}\|_{\bm{G}_k},
\\
(\bm{I}+\dot{\bm{b}})^\top
\bm{G}_k
(\bm{I}+\dot{\bm{b}})
&\succeq
(1-\eta)^2\bm{G}_k.
\end{aligned}
\end{equation}
Combining this with the bias--variance decomposition yields
\begin{equation}
\begin{aligned}
\mathbb E_{\mathrm{train}}\mathcal Q_k
&=
\frac12
\bm{b}(\bm{\theta}_0)^\top
\bm{G}_k
\bm{b}(\bm{\theta}_0)
+
\frac12\operatorname{tr}\!\left(
\bm{G}_k
\operatorname{Cov}(\widehat{\bm{\theta}})
\right)
\\
&\ge
\frac1{2N}
\operatorname{tr}\!\left[
\bm{J}^{-1}
(\bm{I}+\dot{\bm{b}})^\top
\bm{G}_k
(\bm{I}+\dot{\bm{b}})
\right]
\\
&\ge
\frac{(1-\eta)^2}{2N}
\operatorname{tr}(\bm{G}_k\bm{J}^{-1}).
\label{eq:boundproof}
\end{aligned}
\end{equation}
\end{proof}

\subsubsection{Comparing information in LDS and shuffled LDS}
\label{app:lds-order-information}

\Cref{eq:bound} reduces the comparison of lower bounds to a
comparison of information matrices.
We first show that additional observations do not decrease
information, then use random orders to show that the average
information increases strictly.

\begin{lemma}[Additional observations do not decrease information]
\label{lem:lds-information-monotonicity}
If $C\subseteq C'$, then
\[
\bm{J}_k(C')\succeq\bm{J}_k(C).
\]
\end{lemma}

\begin{proof}
Denote the additional endpoint values by $\bm{v}$.
By marginalization and interchange of differentiation and integration,
\begin{equation}
\begin{aligned}
\bm{u}_C
&=
\frac{
\nabla_{\bm{\theta}}
\int
f_{\bm{\theta}}(\bm{w}_C,\bm{v})
\,d\bm{v}
}{
f_{\bm{\theta}}(\bm{w}_C)
}
\\
&=
\int
\nabla_{\bm{\theta}}
\log f_{\bm{\theta}}(\bm{w}_C,\bm{v})
\,f_{\bm{\theta}}(\bm{v}\mid\bm{w}_C)
\,d\bm{v}
=
\mathbb E[\bm{u}_{C'}\mid\bm{w}_C].
\end{aligned}
\end{equation}
Thus
$\mathbb E[
\bm{u}_{C'}-\bm{u}_C
\mid\bm{w}_C
]=\bm{0}$,
so the cross terms vanish and
\begin{equation}
\begin{aligned}
\bm{J}_k(C')-\bm{J}_k(C)
&=
\mathbb E[
(\bm{u}_{C'}-\bm{u}_C)
(\bm{u}_{C'}-\bm{u}_C)^\top
]
\\
&=
\mathbb E[
\operatorname{Cov}(\bm{u}_{C'}\mid\bm{w}_C)
]
\succeq\bm{0}.
\end{aligned}
\label{eq:moreinfo}
\end{equation}
\end{proof}
This identity allows correlated observations and allows additional
pairs to provide no additional information. For a fixed directed pair $(t,t+k)$, the probability that a random
order makes it adjacent in one round is $(T-1)!/T!=1/T$.
In particular, the joint information of the pair $(0,k)$ in a nonzero
direction $(\bm{H},\bm{L})$ is
\[
\operatorname{tr}
(\bm{S}_k^{-1}\bm{H}\bm{H}^\top)
+
\tfrac12\operatorname{tr}
(\bm{S}_k^{-1}\bm{L}\bm{S}_k^{-1}\bm{L})
>0,
\]
where $\bm{H}$ and the symmetric matrix $\bm{L}$ are
perturbation directions of $\bm{B}_k,\bm{S}_k$, respectively,
and the distribution of $\bm{x}_0$ does not depend on the
parameters. By \Cref{eq:moreinfo},
\[
\bm{J}_{k,\mathrm{shuf}}^{\mathrm{rand}}(1)
\succeq
T^{-1}\bm{J}_k(\{(0,k)\})
\succ\bm{0}.
\]

Let $r_k\in(0,1)$ be the probability that no forward lag-$k$ pair is
exposed in one round, $C_E$ the exposure set from the first $E$ rounds,
and $C^{\mathrm{new}}$ the exposure set from the independent next round.
The reverse chronological order ensures $r_k>0$, while an order
exposing $(0,k)$ ensures $r_k<1$.
The event $C_E=\varnothing$ has probability $r_k^E$; on this event,
the conditional mean of the additional information equals the
average information from one round.
On all other events, the increment is nonnegative by
\Cref{eq:moreinfo}, and hence
\begin{equation}
\begin{aligned}
&
\bm{J}_{k,\mathrm{shuf}}^{\mathrm{rand}}(E+1)
-
\bm{J}_{k,\mathrm{shuf}}^{\mathrm{rand}}(E)
\\
&\quad=
\mathbb E[
\bm{J}_k(C_E\cup C^{\mathrm{new}})
-
\bm{J}_k(C_E)
]
\succeq
r_k^E\bm{J}_{k,\mathrm{shuf}}^{\mathrm{rand}}(1)
\succ\bm{0}.
\end{aligned}
\label{eq:strict}
\end{equation}
Here, the event of an empty exposure set only means that the
lag-$k$ restricted estimator has no available observations.
Given a fixed $\pi$, the orders $\pi\circ\Pi_e$ remain independent
and uniform, so the above information under random training is
identical in the two data settings; shuffled AR always repeats
the same order.
Averaging over $\pi$ drawn uniformly once and shared throughout gives
\[
\bm{J}_{k,\mathrm{shuf}}^{\mathrm{AR}}
=
\bm{J}_{k,\mathrm{shuf}}^{\mathrm{rand}}(1).
\]
The exposure set of AR does not change with the number of rounds,
so $E$ is omitted from its information and lower-bound notation.

\subsubsection{The two lower-bound comparisons}
\label{app:lds-bound-comparisons}

We retain the observation restrictions, bias conditions, and
regularity conditions above, with a common $\eta<1$ for both
training protocols.

\begin{proposition}[Shuffled LDS case]
\label{prop:lds-shuffled-case}
Suppose $T\ge3$, $E>1$, $1\le k<T$, and the mapping in
\Cref{eq:family} is locally invertible near the true value;
this condition holds automatically when $k=1$.
Averaging over $\pi$ drawn uniformly once and fixed throughout,
\[
\mathcal B_{k,\mathrm{shuf}}^{\mathrm{rand}}(E)
<
\mathcal B_{k,\mathrm{shuf}}^{\mathrm{AR}}.
\]
\end{proposition}

\begin{proof}
By \Cref{eq:strict}, for $E>1$,
\[
\bm{J}_{k,\mathrm{shuf}}^{\mathrm{rand}}(E)
\succ
\bm{J}_{k,\mathrm{shuf}}^{\mathrm{AR}}
\quad\Longrightarrow\quad
\bm{J}_{k,\mathrm{shuf}}^{\mathrm{rand}}(E)^{-1}
\prec
\bigl(
\bm{J}_{k,\mathrm{shuf}}^{\mathrm{AR}}
\bigr)^{-1}.
\]
Taking the trace against the common $\bm{G}_k\succ0$ and
substituting into \Cref{eq:bound} proves the claim.
\end{proof}

\paragraph{Negative lags in shuffled LDS.}
\label{app:lds-negative-lags}
Let $k=-h$, where $1\le h<T$. Keep the original initialization
$\bm C_0=\bm I_d$. Gaussian conditioning gives, for $h\le t<T$,
\begin{equation}
\begin{aligned}
q_{t,-h}(\cdot\mid\bm x_t)
&=\mathcal N(\bm B_{t,-h}\bm x_t,\bm S_{t,-h}),\\
\bm B_{t,-h}
&=\bm C_{t-h}(\bm F^h)^\top\bm C_t^{-1},\\
\bm S_{t,-h}
&=\bm C_{t-h}-\bm C_{t-h}(\bm F^h)^\top
\bm C_t^{-1}\bm F^h\bm C_{t-h}.
\end{aligned}
\label{eq:lds-negative-conditional}
\end{equation}
These parameters may depend on $t$. We therefore obtain all fitted
reverse conditionals from one shared LDS estimate, rather than estimating
unrelated parameters at each position. Define
\begin{equation}
\begin{aligned}
K_{-h}
&=\frac1{T-h}\sum_{t=h}^{T-1}
\mathbb E_{\bm x\sim\mathcal N(\bm0,\bm C_t)}
\operatorname{KL}\!\left(
q_{t,-h}(\cdot\mid\bm x)\,\Vert\,
\widehat p_{t,-h}(\cdot\mid\bm x)\right),\\
\mathcal K_{\mathrm{fwd}}^{-h}
&=\mathbb E_{\mathrm{train}}K_{-h}.
\end{aligned}
\label{eq:lds-negative-risk}
\end{equation}
The evaluation inputs are independent of training. Here, ``forward KL''
still means true distribution versus fitted distribution; the negative
lag specifies the direction in original time.

Assume $\bm F$ is invertible and the mapping in \Cref{eq:family}
with $k=h$ is locally invertible. To retain the same parameter dimension,
use the conditional parameters at $t=h$:
$\bm A=\bm B_{h,-h}$ and $\bm R=\bm S_{h,-h}$.
Writing $\bm V=\bm B_h\bm B_h^\top+\bm S_h=\bm C_h$, we have
\begin{equation}
\begin{aligned}
\bm A&=\bm B_h^\top\bm V^{-1},
&\bm R&=\bm I_d-\bm A\bm B_h,\\
\bm B_h&=\bm A^{-1}(\bm I_d-\bm R),
&\bm S_h&=\bm A^{-1}(\bm R-\bm R^2)\bm A^{-\top}.
\end{aligned}
\label{eq:lds-negative-parameters}
\end{equation}
Thus $(\bm A,\bm R)$ locally determines the shared LDS and all
conditionals in \Cref{eq:lds-negative-conditional}.
The fitted reverse conditionals are taken in this local LDS family.
For this extension, let $\bm\theta$ contain the entries of $\bm A$
and the distinct entries of $\bm R$. Define $\bm G_{-h}$ as the
Hessian of $K_{-h}$ in these fitted parameters at the true value,
and $\mathcal Q_{-h}$ as its quadratic Taylor term, as in
\Cref{eq:gdefinition,eq:q}. The $t=h$ conditional alone gives a
positive definite Hessian because $\bm C_h,\bm R\succ0$;
the other terms have positive semidefinite Hessians. Hence
$\bm G_{-h}\succ0$. Impose the same regularity conditions and
the common bias-derivative bound in \Cref{eq:biascondition}, now
in the $\bm G_{-h}$ metric. This is a condition on the reverse
estimator, not a consequence of its forward-lag counterpart.

Only exposed pairs $(t,t-h)$ are used. Define their exposure sets,
joint information $\bm J_{-h,\mathrm{shuf}}^o(E)$, and bound
$\mathcal B_{-h,\mathrm{shuf}}^o(E)$ by
\Cref{eq:exposure,eq:fisher,eq:bound}, with these directed pairs
and the reverse parameterization above. The common-bound proof yields
\[
\mathbb E_{\mathrm{train}}\mathcal Q_{-h}
\ge\mathcal B_{-h,\mathrm{shuf}}^o(E).
\]
To compare information, a specified reverse pair is adjacent with
probability $1/T$ in one uniform order. The pair $(h,0)$ observes
the same values as $(0,h)$; its conditional density
$\bm x_0\mid\bm x_h\sim\mathcal N(\bm A\bm x_h,\bm R)$
has positive definite information in $(\bm A,\bm R)$.
Consequently, the average one-round joint information is positive
definite. A chronological order exposes no negative-lag pairs,
whereas an order containing $(h,0)$ exposes at least one, so the
probability of an empty exposure set is strictly between zero and one.
The argument in \Cref{eq:moreinfo,eq:strict} therefore applies unchanged.
Averaging over the shared uniform data permutation $\pi$ gives
\[
\bm J_{-h,\mathrm{shuf}}^{\mathrm{AR}}
=\bm J_{-h,\mathrm{shuf}}^{\mathrm{rand}}(1)
\prec\bm J_{-h,\mathrm{shuf}}^{\mathrm{rand}}(E),
\qquad E>1.
\]
Taking inverses and the trace against $\bm G_{-h}\succ0$ proves
\begin{equation}
\mathcal B_{-h,\mathrm{shuf}}^{\mathrm{rand}}(E)
<\mathcal B_{-h,\mathrm{shuf}}^{\mathrm{AR}}.
\label{eq:lds-negative-bound}
\end{equation}
This extends the quadratic-bound comparison. The expected-remainder
condition in \Cref{prop:lds-exact-remainder} also gives the corresponding
exact-KL asymptotic bound when imposed on $K_{-h},\mathcal Q_{-h}$.
The covariance-control and joint-KL formulas below retain their
original forward-lag scope.

\begin{proposition}[Ordinary LDS case]
\label{prop:lds-ordinary-case}
Suppose $T\ge3$. For lag-$1$ conditional estimation, every finite
$E\ge1$ satisfies
\[
\mathcal B_{1,\mathrm{ordinary}}^{\mathrm{AR}}
<
\mathcal B_{1,\mathrm{ordinary}}^{\mathrm{rand}}(E).
\]
\end{proposition}

\begin{proof}
Natural-order AR exposes all lag-$1$ pairs, whose endpoints cover
the entire sequence.
The observations available under random training form at most a
subset of these and are empty with probability $r_1^E$.
By \Cref{eq:moreinfo},
\begin{equation}
\bm{J}_{1,\mathrm{ordinary}}^{\mathrm{rand}}(E)
\preceq
(1-r_1^E)\bm{J}_{1,\mathrm{ordinary}}^{\mathrm{AR}}
\prec
\bm{J}_{1,\mathrm{ordinary}}^{\mathrm{AR}}.
\label{eq:ordinaryinfo}
\end{equation}
Taking inverses and substituting into \Cref{eq:bound} proves
the claim.
As $E\to\infty$, random training almost surely covers all pairs,
so its lower bound converges to that of AR.
\end{proof}

\subsubsection{Lower bounds for the exact conditional KL}
\label{app:lds-exact-kl}

We retain the conditions of \Cref{prop:lds-common-bound} and abbreviate its lower
bound as $\mathcal B_k$.

\begin{proposition}[Exact conditional KL: remainder control]
\label{prop:lds-exact-remainder}
Fix $T,E$. If, in addition,
$\mathbb E_{\mathrm{train}}
|K_k-\mathcal Q_k|=o(N^{-1})$, then
\[
\mathcal K_{\mathrm{fwd}}^{k}
\ge \mathcal B_k-o(N^{-1}).
\]
\end{proposition}

\begin{proof}
\begin{equation}
\mathcal K_{\mathrm{fwd}}^{k}
\ge
\mathbb E_{\mathrm{train}}\mathcal Q_k
-
\mathbb E_{\mathrm{train}}|K_k-\mathcal Q_k|
\ge
\mathcal B_k-o(N^{-1}).
\label{eq:asymptotic}
\end{equation}
By \Cref{eq:local}, a sufficient set of conditions is that
the estimates lie in a fixed bounded region near the true value,
the smallest eigenvalue of $\widehat{\bm{S}}_k$ has a uniform
positive lower bound, and
$\mathbb E\|
\widehat{\bm{\theta}}-\bm{\theta}_0
\|^3=o(N^{-1})$.
\end{proof}
The shared $\pi$ in shuffled AR exposes no lag-$k$ observations
with a fixed positive probability; increasing $N$ therefore cannot
guarantee the small-error conditions throughout a parameter
neighborhood, and the above remainder control must be assumed
separately.

\begin{proposition}[Exact conditional KL: covariance control]
\label{prop:lds-exact-covariance}
Suppose that both training protocols
satisfy, almost surely, for a common constant $\beta\ge1$,
\begin{equation}
\bm{0}
\prec
\widehat{\bm{S}}_k
\preceq
\beta\bm{S}_k.
\label{eq:cap}
\end{equation}
Then
\begin{equation}
K_k\ge\beta^{-2}\mathcal Q_k,
\qquad
\mathcal K_{\mathrm{fwd}}^{k}
\ge\beta^{-2}\mathcal B_k.
\label{eq:finite}
\end{equation}
\end{proposition}

\begin{proof}
Let $\lambda_j$ be the eigenvalues of
$\bm{S}_k^{-1/2}
\widehat{\bm{S}}_k
\bm{S}_k^{-1/2}$,
so $0<\lambda_j\le\beta$.
The covariance terms in the exact KL and $\mathcal Q_k$ are
$\frac12\sum_j(\log\lambda_j+\lambda_j^{-1}-1)$
and
$\frac14\sum_j(\lambda_j-1)^2$,
respectively.
Since
\begin{equation}
\log\lambda+\lambda^{-1}-1
=
\begin{cases}
\displaystyle
\int_1^\lambda\frac{u-1}{u^2}\,du,
&\lambda\ge1,
\\[3pt]
\displaystyle
\int_\lambda^1\frac{1-u}{u^2}\,du,
&\lambda<1,
\end{cases}
\quad\ge
\frac{(\lambda-1)^2}{2\beta^2},
\end{equation}
and
$\widehat{\bm{S}}_k^{-1}
\succeq\beta^{-1}\bm{S}_k^{-1}$,
\Cref{eq:exact} and $\beta^{-1}\ge\beta^{-2}$ imply
\Cref{eq:finite}.
\end{proof}

This is a finite-sample inequality requiring no small-error
approximation; the common factor $\beta^{-2}$ preserves
the ordering of lower bounds in both cases of
\Cref{thm:main}.

\subsubsection{Extension to joint KL}
\label{app:lds-kl-decomposition}

Given an inference order $\Pi$, let
$\bm{z}_t=\bm{y}_{\Pi(t)}$,
and let the single-token model be
\[
\widehat p^\Pi(\bm{z}_{0:T-1})
=
\widehat p_0(\bm{z}_0)
\prod_{t=1}^{T-1}
\widehat p_t(\bm{z}_t\mid\bm{z}_{t-1}).
\]
Denote the true joint density by $q$. Decomposing each term as
\[
\log
\frac{
q(\bm{z}_t\mid\bm{z}_{0:t-1})
}{
\widehat p_t(\bm{z}_t\mid\bm{z}_{t-1})
}
=
\log
\frac{
q(\bm{z}_t\mid\bm{z}_{0:t-1})
}{
q(\bm{z}_t\mid\bm{z}_{t-1})
}
+
\log
\frac{
q(\bm{z}_t\mid\bm{z}_{t-1})
}{
\widehat p_t(\bm{z}_t\mid\bm{z}_{t-1})
},
\]
and taking expectations under the true distribution yields
\begin{equation}
\begin{aligned}
\operatorname{KL}(q\Vert \widehat p^\Pi)
&=
\mathcal A_{\pi,\Pi}
+
\operatorname{KL}(q_{\bm{z}_0}\Vert \widehat p_0)
\\
&\quad+
\sum_{t=1}^{T-1}
\mathbb E_{\bm{z}_{t-1}}
\operatorname{KL}\!\left(
q(\bm{z}_t\mid\bm{z}_{t-1})
\Vert
\widehat p_t(\bm{z}_t\mid\bm{z}_{t-1})
\right),
\end{aligned}
\label{eq:chain}
\end{equation}
where $\mathcal A_{\pi,\Pi}$ is the sum of the expected log ratios
from the first term of the above decomposition.
Each term can be written as a conditional KL and is therefore
nonnegative and independent of the fitted parameters;
$\bm{z}_{0:t-1}$ denotes the full prefix.

The term $\mathcal A_{\pi,\Pi}$ captures the irreducible
error incurred by conditioning only on the preceding token
rather than the full prefix. It depends only on the true
data distribution and the inference order, and is therefore
shared by both training protocols under the same evaluation
rule. We denote its expectation over the data permutation
$\pi$ and inference order $\Pi$ by
\[
\overline{\mathcal A}
=\mathbb E_{\pi,\Pi}\mathcal A_{\pi,\Pi}.
\]

\begin{corollary}[Joint-KL lower bounds]
\label{cor:lds-joint-kl}
Assume that $\widehat p_{k,o}$ for the same forward lag is shared across
positions and inference orders, that both training protocols
use the same evaluation rule, and that \Cref{eq:cap} holds
with a common $\beta$ for all relevant lags.
For ordinary LDS in natural order,
\begin{equation}
\mathbb E_{\mathrm{train}}
\operatorname{KL}(q\Vert \widehat p_o^{\mathrm{AR}})
\ge
\frac{T-1}{\beta^2}
\mathcal B_{1,\mathrm{ordinary}}^{o}.
\label{eq:joint-ordinary}
\end{equation}
For shuffled LDS, $\Pi$ is drawn independently and uniformly
after training.
If the above conditions hold for every lag, then
\begin{equation}
\mathbb E_{\mathrm{train},\Pi}
\operatorname{KL}(q\Vert \widehat p_o^\Pi)
\ge
\overline{\mathcal A}
+
\frac1{\beta^2}
\sum_{k=1}^{T-1}
\frac{T-k}{T}
\mathcal B_{k,\mathrm{shuf}}^{o}.
\label{eq:joint}
\end{equation}
If the conditions hold only for $k=1$, retaining this term gives
\[
\mathbb E_{\mathrm{train},\Pi}
\operatorname{KL}(q\Vert \widehat p_o^\Pi)
\ge
\overline{\mathcal A}
+
\frac{T-1}{T\beta^2}
\mathcal B_{1,\mathrm{shuf}}^{o}.
\]
\end{corollary}

\begin{proof}
For ordinary LDS in natural order, $\mathcal A_{\pi,\Pi}=0$,
and the expected sum of conditional errors is $(T-1)\mathcal K^{1}_{\mathrm{fwd}}$, yielding
\Cref{eq:joint-ordinary}.
Given the training process and $\pi$, each directed pair
$(t,t+k)$ appears with probability $1/T$, so, in expectation over training, the order average
of its total lag-$k$ contribution is
\[
\mathbb E_{\mathrm{train}}\frac1T
\sum_{t=0}^{T-k-1}
\mathbb E_{\bm{x}_t}
\operatorname{KL}\!\left(
q_k(\cdot\mid\bm{x}_t)
\Vert
\widehat p_{k,o}(\cdot\mid\bm{x}_t)
\right)
=
\frac{T-k}{T}\mathcal K^{k}_{\mathrm{fwd}}.
\]
Dropping the nonnegative initial term and reverse conditional
errors gives \Cref{eq:joint}; if the conditions hold only
for $k=1$, retain that term.
\end{proof}

All weights are positive, so the corresponding common lower bounds
preserve the orderings in both cases of \Cref{thm:main}.
If \Cref{eq:asymptotic} is used instead, with $T,E$ fixed and
the remainder conditions satisfied for every retained term,
the above lower bounds omit $\beta^{-2}$ and subtract $o(N^{-1})$;
the joint KL lower bounds per token are further divided by $T$.
\end{document}

%% file: math_commands.tex
\usepackage{amsmath,amsfonts,bm}

\def\eqref#1{equation~\ref{#1}}

\def\1{\bm{1}}

\DeclareMathAlphabet{\mathsfit}{\encodingdefault}{\sfdefault}{m}{sl}
\SetMathAlphabet{\mathsfit}{bold}{\encodingdefault}{\sfdefault}{bx}{n}













%% file: main.bbl
\begin{thebibliography}{80}
\providecommand{\natexlab}[1]{#1}
\providecommand{\url}[1]{\texttt{#1}}
\expandafter\ifx\csname urlstyle\endcsname\relax
  \providecommand{\doi}[1]{doi: #1}\else
  \providecommand{\doi}{doi: \begingroup \urlstyle{rm}\Url}\fi

\bibitem[Austin et~al.(2021)Austin, Johnson, Ho, Tarlow, and Van Den~Berg]{austin2021d3pm}
Jacob Austin, Daniel~D Johnson, Jonathan Ho, Daniel Tarlow, and Rianne Van Den~Berg.
\newblock Structured denoising diffusion models in discrete state-spaces.
\newblock \emph{Advances in neural information processing systems}, 34:\penalty0 17981--17993, 2021.

\bibitem[Ben-David et~al.(2010)Ben-David, Blitzer, Crammer, Kulesza, Pereira, and Vaughan]{ben2010theory}
Shai Ben-David, John Blitzer, Koby Crammer, Alex Kulesza, Fernando Pereira, and Jennifer~Wortman Vaughan.
\newblock A theory of learning from different domains.
\newblock \emph{Machine learning}, 79\penalty0 (1):\penalty0 151--175, 2010.

\bibitem[Bengio et~al.(2015)Bengio, Vinyals, Jaitly, and Shazeer]{bengio2015scheduled}
Samy Bengio, Oriol Vinyals, Navdeep Jaitly, and Noam Shazeer.
\newblock Scheduled sampling for sequence prediction with recurrent neural networks.
\newblock \emph{Advances in neural information processing systems}, 28, 2015.

\bibitem[Bengio et~al.(2009)Bengio, Louradour, Collobert, and Weston]{bengio2009curriculum}
Yoshua Bengio, J{\'e}r{\^o}me Louradour, Ronan Collobert, and Jason Weston.
\newblock Curriculum learning.
\newblock In \emph{Proceedings of the 26th annual international conference on machine learning}, pp.\  41--48, 2009.

\bibitem[Besnier et~al.(2025)Besnier, Chen, Hurych, Valle, and Cord]{besnier2025halton}
Victor Besnier, Mickael Chen, David Hurych, Eduardo Valle, and Matthieu Cord.
\newblock Halton scheduler for masked generative image transformer.
\newblock In \emph{International Conference on Learning Representations}, volume 2025, pp.\  83027--83047, 2025.

\bibitem[Bonnaire et~al.(2026)Bonnaire, Urfin, Biroli, and M{\'e}zard]{bonnaire2026diffusion}
Tony Bonnaire, Rapha{\"e}l Urfin, Giulio Biroli, and Marc M{\'e}zard.
\newblock Why diffusion models don't memorize: The role of implicit dynamical regularization in training.
\newblock \emph{Advances in Neural Information Processing Systems}, 38:\penalty0 141266--141286, 2026.

\bibitem[Borsos et~al.(2023)Borsos, Sharifi, Vincent, Kharitonov, Zeghidour, and Tagliasacchi]{borsos2023soundstorm}
Zal{\'a}n Borsos, Matt Sharifi, Damien Vincent, Eugene Kharitonov, Neil Zeghidour, and Marco Tagliasacchi.
\newblock {SoundStorm}: Efficient parallel audio generation.
\newblock \emph{arXiv preprint arXiv:2305.09636}, 2023.

\bibitem[Brown et~al.(2020)Brown, Mann, Ryder, Subbiah, Kaplan, Dhariwal, Neelakantan, Shyam, Sastry, Askell, et~al.]{brown2020gpt3}
Tom Brown, Benjamin Mann, Nick Ryder, Melanie Subbiah, Jared~D Kaplan, Prafulla Dhariwal, Arvind Neelakantan, Pranav Shyam, Girish Sastry, Amanda Askell, et~al.
\newblock Language models are few-shot learners.
\newblock \emph{Advances in neural information processing systems}, 33:\penalty0 1877--1901, 2020.

\bibitem[Chang et~al.(2022)Chang, Zhang, Jiang, Liu, and Freeman]{chang2022maskgit}
Huiwen Chang, Han Zhang, Lu~Jiang, Ce~Liu, and William~T Freeman.
\newblock {MaskGIT}: Masked generative image transformer.
\newblock In \emph{2022 IEEE/CVF Conference on Computer Vision and Pattern Recognition (CVPR)}, pp.\  11305--11315. IEEE, 2022.

\bibitem[Chang et~al.(2023)Chang, Zhang, Barber, Maschinot, Lezama, Jiang, Yang, Murphy, Freeman, Rubinstein, et~al.]{chang2023muse}
Huiwen Chang, Han Zhang, Jarred Barber, AJ~Maschinot, Jose Lezama, Lu~Jiang, Ming-Hsuan Yang, Kevin Murphy, William~T Freeman, Michael Rubinstein, et~al.
\newblock Muse: Text-to-image generation via masked generative transformers.
\newblock \emph{arXiv preprint arXiv:2301.00704}, 2023.

\bibitem[Chen et~al.(2024)Chen, Mart{\'\i}~Mons{\'o}, Du, Simchowitz, Tedrake, and Sitzmann]{chen2024diffusionforcing}
Boyuan Chen, Diego Mart{\'\i}~Mons{\'o}, Yilun Du, Max Simchowitz, Russ Tedrake, and Vincent Sitzmann.
\newblock Diffusion forcing: Next-token prediction meets full-sequence diffusion.
\newblock \emph{Advances in Neural Information Processing Systems}, 37:\penalty0 24081--24125, 2024.

\bibitem[Chen et~al.(2026{\natexlab{a}})Chen, Zhang, Bai, Hu, and Wang]{chen2026demystifying}
Michael~K Chen, Xikun Zhang, Fan Bai, Zhengding Hu, and Zhen Wang.
\newblock Demystifying training-time augmentation for data-constrained language model pretraining.
\newblock \emph{arXiv preprint arXiv:2606.16246}, 2026{\natexlab{a}}.

\bibitem[Chen et~al.(2026{\natexlab{b}})Chen, Jia, Qu, Sun, and Fessler]{chen2026flowdas}
Siyi Chen, Yixuan Jia, Qing Qu, He~Sun, and Jeffrey~A Fessler.
\newblock {FlowDAS}: A stochastic interpolant-based framework for data assimilation.
\newblock \emph{Advances in Neural Information Processing Systems}, 38:\penalty0 103061--103102, 2026{\natexlab{b}}.

\bibitem[Copet et~al.(2023)Copet, Kreuk, Gat, Remez, Kant, Synnaeve, Adi, and D{\'e}fossez]{copet2023musicgen}
Jade Copet, Felix Kreuk, Itai Gat, Tal Remez, David Kant, Gabriel Synnaeve, Yossi Adi, and Alexandre D{\'e}fossez.
\newblock Simple and controllable music generation.
\newblock \emph{Advances in neural information processing systems}, 36:\penalty0 47704--47720, 2023.

\bibitem[Dauparas et~al.(2022)Dauparas, Anishchenko, Bennett, Bai, Ragotte, Milles, Wicky, Courbet, de~Haas, Bethel, et~al.]{dauparas2022proteinmpnn}
Justas Dauparas, Ivan Anishchenko, Nathaniel Bennett, Hua Bai, Robert~J Ragotte, Lukas~F Milles, Basile~IM Wicky, Alexis Courbet, Rob~J de~Haas, Neville Bethel, et~al.
\newblock Robust deep learning--based protein sequence design using {ProteinMPNN}.
\newblock \emph{Science}, 378\penalty0 (6615):\penalty0 49--56, 2022.

\bibitem[Deng et~al.(2009)Deng, Dong, Socher, Li, Li, and Fei-Fei]{deng2009imagenet}
Jia Deng, Wei Dong, Richard Socher, Li-Jia Li, Kai Li, and Li~Fei-Fei.
\newblock {ImageNet}: A large-scale hierarchical image database.
\newblock In \emph{2009 IEEE conference on computer vision and pattern recognition}, pp.\  248--255. IEEE, 2009.

\bibitem[Diao et~al.(2026)Diao, Yang, Fu, Dong, Su, Kliegl, Chen, Belcak, Suhara, Yin, et~al.]{diao2025climb}
Shizhe Diao, Yu~Yang, Yonggan Fu, Xin Dong, Dan Su, Markus Kliegl, Zijia Chen, Peter Belcak, Yoshi Suhara, Hongxu Yin, et~al.
\newblock {Nemotron-CLIMB}: Clustering-based iterative data mixture bootstrapping for language model pre-training.
\newblock \emph{Advances in Neural Information Processing Systems}, 38, 2026.

\bibitem[Esser et~al.(2021)Esser, Rombach, and Ommer]{esser2021taming}
Patrick Esser, Robin Rombach, and Bjorn Ommer.
\newblock Taming transformers for high-resolution image synthesis.
\newblock In \emph{Proceedings of the IEEE/CVF conference on computer vision and pattern recognition}, pp.\  12873--12883, 2021.

\bibitem[Fan et~al.(2025)Fan, Li, Qin, Li, Sun, Rubinstein, Sun, He, and Tian]{fan2025fluid}
Lijie Fan, Tianhong Li, Siyang Qin, Yuanzhen Li, Chen Sun, Michael Rubinstein, Deqing Sun, Kaiming He, and Yonglong Tian.
\newblock Fluid: Scaling autoregressive text-to-image generative models with continuous tokens.
\newblock In \emph{International Conference on Learning Representations}, volume 2025, pp.\  100218--100231, 2025.

\bibitem[Feng et~al.(2026)Feng, Geng, Guan, Wu, Wang, and He]{feng2025mdmtheory}
Guhao Feng, Yihan Geng, Jian Guan, Wei Wu, Liwei Wang, and Di~He.
\newblock Theoretical benefit and limitation of diffusion language model.
\newblock \emph{Advances in Neural Information Processing Systems}, 38:\penalty0 24415--24459, 2026.

\bibitem[Fraij \& Dauncey(2025)Fraij and Dauncey]{fraij2025doubledescent}
Ahmad Fraij and Sam Dauncey.
\newblock Double descent as a lens for sample efficiency in autoregressive vs. discrete diffusion models.
\newblock \emph{arXiv preprint arXiv:2509.24974}, 2025.

\bibitem[Fu et~al.(2026)Fu, Whalen, Garg, Wu, Khadkevich, Oswald, Xie, Egert, Sreenivas, Diao, et~al.]{fu2026nemotron}
Yonggan Fu, Lexington Whalen, Abhinav Garg, Chengyue Wu, Maksim Khadkevich, Nicolai Oswald, Enze Xie, Daniel Egert, Sharath~Turuvekere Sreenivas, Shizhe Diao, et~al.
\newblock {Nemotron-Labs-Diffusion}: A tri-mode language model unifying autoregressive, diffusion, and self-speculation decoding.
\newblock \emph{arXiv preprint arXiv:2607.05722}, 2026.

\bibitem[Gong et~al.(2025)Gong, Agarwal, Zhang, Ye, Zheng, Li, An, Zhao, Bi, Han, et~al.]{gong2024diffullama}
Shansan Gong, Shivam Agarwal, Yizhe Zhang, Jiacheng Ye, Lin Zheng, Mukai Li, Chenxin An, Peilin Zhao, Wei Bi, Jiawei Han, et~al.
\newblock Scaling diffusion language models via adaptation from autoregressive models.
\newblock In \emph{International Conference on Learning Representations}, volume 2025, pp.\  5046--5073, 2025.

\bibitem[Gretton et~al.(2012)Gretton, Borgwardt, Rasch, Sch{\"o}lkopf, and Smola]{gretton2012mmd}
Arthur Gretton, Karsten~M Borgwardt, Malte~J Rasch, Bernhard Sch{\"o}lkopf, and Alexander Smola.
\newblock A kernel two-sample test.
\newblock \emph{The journal of machine learning research}, 13:\penalty0 723--773, 2012.

\bibitem[He et~al.(2025)He, Zeng, and Jiang]{he2025pre}
Yanjin He, Qingkai Zeng, and Meng Jiang.
\newblock Pre-trained models perform the best when token distributions follow {Zipf}'s law.
\newblock In \emph{Proceedings of the 2025 Conference on Empirical Methods in Natural Language Processing}, pp.\  28009--28021, 2025.

\bibitem[He et~al.(2026)He, Shen, Lei, Li, Lan, Liu, Tang, and Qu]{he2026swift}
Yanjin He, Cuifeng Shen, Wanzhou Lei, Maohua Li, Tao Lan, Kan Liu, Hanlin Tang, and Qing Qu.
\newblock Swift: Self-guided weak-to-strong diffusion models via target extrapolation.
\newblock \emph{arXiv preprint arXiv:2610.25844}, 2026.

\bibitem[Hong et~al.(2026{\natexlab{a}})Hong, Lee, Lai, Hayakawa, Takida, Mitsufuji, Kim, and Ye]{hong2026understanding}
Chunsan Hong, Sanghyun Lee, Chieh-Hsin Lai, Satoshi Hayakawa, Yuhta Takida, Yuki Mitsufuji, Seungryong Kim, and Jong~Chul Ye.
\newblock Understanding and accelerating the training of masked diffusion language models.
\newblock \emph{arXiv preprint arXiv:2605.13026}, 2026{\natexlab{a}}.

\bibitem[Hong et~al.(2026{\natexlab{b}})Hong, Lee, and Ye]{hong2026unifying}
Chunsan Hong, Sanghyun Lee, and Jong~Chul Ye.
\newblock Unifying masked diffusion models with various generation orders and beyond.
\newblock \emph{arXiv preprint arXiv:2602.02112}, 2026{\natexlab{b}}.

\bibitem[Hoogeboom et~al.(2021)Hoogeboom, Gritsenko, Bastings, Poole, Berg, and Salimans]{hoogeboom2022ardm}
Emiel Hoogeboom, Alexey~A Gritsenko, Jasmijn Bastings, Ben Poole, Rianne van~den Berg, and Tim Salimans.
\newblock Autoregressive diffusion models.
\newblock \emph{arXiv preprint arXiv:2110.02037}, 2021.

\bibitem[Jia et~al.(2026)Jia, Chen, Pan, Li, Shi, Jung, Yuan, Alkhouri, Wu, Ravishankar, et~al.]{jia2026forcingdas}
Yixuan Jia, Siyi Chen, Yida Pan, Xiao Li, Lianghe Shi, Chanyong Jung, Haijie Yuan, Ismail Alkhouri, Yue~Cynthia Wu, Saiprasad Ravishankar, et~al.
\newblock {ForcingDAS}: Unified and robust data assimilation via diffusion forcing.
\newblock \emph{arXiv preprint arXiv:2605.14285}, 2026.

\bibitem[Jun et~al.(2020)Jun, Child, Chen, Schulman, Ramesh, Radford, and Sutskever]{jun2020distribution}
Heewoo Jun, Rewon Child, Mark Chen, John Schulman, Aditya Ramesh, Alec Radford, and Ilya Sutskever.
\newblock Distribution augmentation for generative modeling.
\newblock In \emph{International Conference on Machine Learning}, pp.\  5006--5019. PMLR, 2020.

\bibitem[Kadkhodaie et~al.(2024)Kadkhodaie, Guth, Simoncelli, and Mallat]{kadkhodaie2024generalization}
Zahra Kadkhodaie, Florentin Guth, Eero~P Simoncelli, and St{\'e}phane Mallat.
\newblock Generalization in diffusion models arises from geometry-adaptive harmonic representations.
\newblock In \emph{International Conference on Learning Representations}, volume 2024, pp.\  46543--46567, 2024.

\bibitem[Karras et~al.(2019)Karras, Laine, and Aila]{karras2019style}
Tero Karras, Samuli Laine, and Timo Aila.
\newblock A style-based generator architecture for generative adversarial networks.
\newblock In \emph{2019 IEEE/CVF conference on computer vision and pattern recognition (CVPR)}, pp.\  4396--4405. IEEE, 2019.

\bibitem[Kim et~al.(2025)Kim, Shah, Kontonis, Kakade, and Chen]{kim2025train}
Jaeyeon Kim, Kulin Shah, Vasilis Kontonis, Sham Kakade, and Sitan Chen.
\newblock Train for the worst, plan for the best: Understanding token ordering in masked diffusions.
\newblock \emph{arXiv preprint arXiv:2502.06768}, 2025.

\bibitem[Li et~al.(2026{\natexlab{a}})Li, Yang, Li, and Wang]{li2026autoregressive}
Haopeng Li, Jinyue Yang, Guoqi Li, and Huan Wang.
\newblock Autoregressive image generation with randomized parallel decoding.
\newblock In \emph{International Conference on Learning Representations}, volume 2026, pp.\  22589--22607, 2026{\natexlab{a}}.

\bibitem[Li et~al.(2024{\natexlab{a}})Li, Tian, Li, Deng, and He]{li2024mar}
Tianhong Li, Yonglong Tian, He~Li, Mingyang Deng, and Kaiming He.
\newblock Autoregressive image generation without vector quantization.
\newblock \emph{Advances in Neural Information Processing Systems}, 37:\penalty0 56424--56445, 2024{\natexlab{a}}.

\bibitem[Li et~al.(2022)Li, Thickstun, Gulrajani, Liang, and Hashimoto]{li2022diffusion}
Xiang Li, John Thickstun, Ishaan Gulrajani, Percy~S Liang, and Tatsunori~B Hashimoto.
\newblock {Diffusion-LM} improves controllable text generation.
\newblock \emph{Advances in neural information processing systems}, 35:\penalty0 4328--4343, 2022.

\bibitem[Li et~al.(2024{\natexlab{b}})Li, Dai, and Qu]{li2024understanding}
Xiang Li, Yixiang Dai, and Qing Qu.
\newblock Understanding generalizability of diffusion models requires rethinking the hidden {Gaussian} structure.
\newblock \emph{Advances in Neural Information Processing Systems}, 37:\penalty0 57499--57538, 2024{\natexlab{b}}.

\bibitem[Li et~al.(2026{\natexlab{b}})Li, Wang, and Qu]{li2026towards}
Xiang Li, Rongrong Wang, and Qing Qu.
\newblock Towards understanding the mechanisms of classifier-free guidance.
\newblock \emph{Advances in Neural Information Processing Systems}, 38:\penalty0 62835--62889, 2026{\natexlab{b}}.

\bibitem[Li et~al.(2026{\natexlab{c}})Li, Jia, Zhang, Li, Shi, Zhou, Zhu, Shen, and Qu]{li2026evaluating}
Xiao Li, Yixuan Jia, Zekai Zhang, Xiang Li, Lianghe Shi, Jinxin Zhou, Zhihui Zhu, Liyue Shen, and Qing Qu.
\newblock Evaluating the representation space of diffusion models via self-supervised principles.
\newblock In \emph{International Conference on Machine Learning}, pp.\  67615--67639. PMLR, 2026{\natexlab{c}}.

\bibitem[Li et~al.(2024{\natexlab{c}})Li, Kirchmeyer, Mehta, Qin, Dadachev, Papineni, Kumar, and Risteski]{li2024promises}
Yuchen Li, Alexandre Kirchmeyer, Aashay Mehta, Yilong Qin, Boris Dadachev, Kishore Papineni, Sanjiv Kumar, and Andrej Risteski.
\newblock Promises and pitfalls of generative masked language modeling: Theoretical framework and practical guidelines.
\newblock \emph{arXiv preprint arXiv:2407.21046}, 2024{\natexlab{c}}.

\bibitem[Liu et~al.(2024)Liu, Zhuo, Xin, Xia, Gao, and Yue]{liu2024customize}
Wenze Liu, Le~Zhuo, Yi~Xin, Sheng Xia, Peng Gao, and Xiangyu Yue.
\newblock Customize your visual autoregressive recipe with set autoregressive modeling.
\newblock \emph{arXiv preprint arXiv:2410.10511}, 2024.

\bibitem[Lou et~al.(2023)Lou, Meng, and Ermon]{lou2024sedd}
Aaron Lou, Chenlin Meng, and Stefano Ermon.
\newblock Discrete diffusion modeling by estimating the ratios of the data distribution.
\newblock \emph{arXiv preprint arXiv:2310.16834}, 2023.

\bibitem[Nguyen et~al.(2026)Nguyen, Pham, Arcomano, Kotamarthi, Foster, Madireddy, and Grover]{nguyen2026omnicast}
Tung Nguyen, Tuan Pham, Troy Arcomano, Rao Kotamarthi, Ian Foster, Sandeep Madireddy, and Aditya Grover.
\newblock {OmniCast}: A masked latent diffusion model for weather forecasting across time scales.
\newblock \emph{Advances in Neural Information Processing Systems}, 38:\penalty0 172182--172212, 2026.

\bibitem[Ni et~al.(2025)Ni, Liu, Dou, Du, Wang, Yan, Pang, and Shieh]{ni2025diffusion}
Jinjie Ni, Qian Liu, Longxu Dou, Chao Du, Zili Wang, Hang Yan, Tianyu Pang, and Michael~Qizhe Shieh.
\newblock Diffusion language models are super data learners.
\newblock \emph{arXiv preprint arXiv:2511.03276}, 2025.

\bibitem[Ni et~al.(2026)Ni, Wang, Yue, Yu, Zhao, Hua, Chen, Song, Yu, Zheng, et~al.]{ni2026flexibility}
Zanlin Ni, Shenzhi Wang, Yang Yue, Tianyu Yu, Weilin Zhao, Yeguo Hua, Tianyi Chen, Jun Song, Cheng Yu, Bo~Zheng, et~al.
\newblock The flexibility trap: Rethinking the value of arbitrary order in diffusion language models.
\newblock \emph{arXiv preprint arXiv:2601.15165}, 2026.

\bibitem[Nie et~al.(2026)Nie, Zhu, You, Zhang, Ou, Hu, Zhou, Lin, Wen, and Li]{nie2025llada}
Shen Nie, Fengqi Zhu, Zebin You, Xiaolu Zhang, Jingyang Ou, Jun Hu, Jun Zhou, Yankai Lin, Ji-Rong Wen, and Chongxuan Li.
\newblock Large language diffusion models.
\newblock \emph{Advances in Neural Information Processing Systems}, 38:\penalty0 50608--50646, 2026.

\bibitem[Pang et~al.(2025)Pang, Zhang, Luan, Man, Tan, Zhang, Freeman, and Wang]{pang2025randar}
Ziqi Pang, Tianyuan Zhang, Fujun Luan, Yunze Man, Hao Tan, Kai Zhang, William~T Freeman, and Yu-Xiong Wang.
\newblock Randar: Decoder-only autoregressive visual generation in random orders.
\newblock In \emph{2025 IEEE/CVF Conference on Computer Vision and Pattern Recognition (CVPR)}, pp.\  45--55. IEEE, 2025.

\bibitem[Pannatier et~al.(2024)Pannatier, Courdier, and Fleuret]{pannatier2024sigma}
Arnaud Pannatier, Evann Courdier, and Fran{\c{c}}ois Fleuret.
\newblock $\sigma$-gpts: A new approach to autoregressive models.
\newblock In \emph{Joint European conference on machine learning and knowledge discovery in databases}, pp.\  143--159. Springer, 2024.

\bibitem[Pillutla et~al.(2021)Pillutla, Swayamdipta, Zellers, Thickstun, Welleck, Choi, and Harchaoui]{pillutla2021mauve}
Krishna Pillutla, Swabha Swayamdipta, Rowan Zellers, John Thickstun, Sean Welleck, Yejin Choi, and Zaid Harchaoui.
\newblock {MAUVE}: Measuring the gap between neural text and human text using divergence frontiers.
\newblock \emph{Advances in Neural Information Processing Systems}, 34:\penalty0 4816--4828, 2021.

\bibitem[Prabhudesai et~al.(2026)Prabhudesai, Wu, Zadeh, Fragkiadaki, and Pathak]{prabhudesai2026diffusion}
Mihir Prabhudesai, Mengning Wu, Amir Zadeh, Katerina Fragkiadaki, and Deepak Pathak.
\newblock Diffusion beats autoregressive in data-constrained settings.
\newblock \emph{Advances in Neural Information Processing Systems}, 38:\penalty0 10581--10606, 2026.

\bibitem[Radford et~al.(2019)Radford, Wu, Child, Luan, Amodei, Sutskever, et~al.]{radford2019gpt2}
Alec Radford, Jeffrey Wu, Rewon Child, David Luan, Dario Amodei, Ilya Sutskever, et~al.
\newblock Language models are unsupervised multitask learners.
\newblock \emph{OpenAI blog}, 1\penalty0 (8):\penalty0 9, 2019.

\bibitem[Ren et~al.(2025)Ren, Yu, He, Shen, Yuille, and Chen]{ren2025nextx}
Sucheng Ren, Qihang Yu, Ju~He, Xiaohui Shen, Alan Yuille, and Liang-Chieh Chen.
\newblock Beyond next-token: {Next-X} prediction for autoregressive visual generation.
\newblock In \emph{2025 IEEE/CVF International Conference on Computer Vision (ICCV)}, pp.\  15781--15791. IEEE, 2025.

\bibitem[Sahoo et~al.(2024)Sahoo, Arriola, Schiff, Gokaslan, Marroquin, Chiu, Rush, and Kuleshov]{sahoo2024mdlm}
Subham~S Sahoo, Marianne Arriola, Yair Schiff, Aaron Gokaslan, Edgar Marroquin, Justin~T Chiu, Alexander Rush, and Volodymyr Kuleshov.
\newblock Simple and effective masked diffusion language models.
\newblock \emph{Advances in Neural Information Processing Systems}, 37:\penalty0 130136--130184, 2024.

\bibitem[Samuel \& Charpentier(2026)Samuel and Charpentier]{samuel2026dual}
David Samuel and Lucas Georges~Gabriel Charpentier.
\newblock Dual-objective language models: Training efficiency without overfitting.
\newblock In \emph{International Conference on Learning Representations}, volume 2026, pp.\  121762--121786, 2026.

\bibitem[Shi \& Liu(2023)Shi and Liu]{shi2023adversarial}
Lianghe Shi and Weiwei Liu.
\newblock Adversarial self-training improves robustness and generalization for gradual domain adaptation.
\newblock \emph{Advances in Neural Information Processing Systems}, 36:\penalty0 37321--37333, 2023.

\bibitem[Shi \& Liu(2024)Shi and Liu]{shi2024closer}
Lianghe Shi and Weiwei Liu.
\newblock A closer look at curriculum adversarial training: From an online perspective.
\newblock In \emph{Proceedings of the AAAI Conference on Artificial Intelligence}, volume~38, pp.\  14973--14981, 2024.

\bibitem[Shi \& Liu(2025)Shi and Liu]{shi2025adversarially}
Lianghe Shi and Weiwei Liu.
\newblock Adversarially robust unsupervised domain adaptation.
\newblock \emph{Artificial Intelligence}, 347:\penalty0 104383, 2025.

\bibitem[Shi et~al.(2026)Shi, Wu, Zhang, Zhang, Tao, and Qu]{shi2026closer}
Lianghe Shi, Meng Wu, Huijie Zhang, Zekai Zhang, Molei Tao, and Qing Qu.
\newblock A closer look at model collapse: From a generalization-to-memorization perspective.
\newblock \emph{Advances in Neural Information Processing Systems}, 38:\penalty0 40658--40691, 2026.

\bibitem[Siddiqui et~al.(2024)Siddiqui, Alliegro, Artemov, Tommasi, Sirigatti, Rosov, Dai, and Nie{\ss}ner]{siddiqui2024meshgpt}
Yawar Siddiqui, Antonio Alliegro, Alexey Artemov, Tatiana Tommasi, Daniele Sirigatti, Vladislav Rosov, Angela Dai, and Matthias Nie{\ss}ner.
\newblock {MeshGPT}: Generating triangle meshes with decoder-only transformers.
\newblock In \emph{2024 IEEE/CVF Conference on Computer Vision and Pattern Recognition (CVPR)}, pp.\  19615--19625. IEEE, 2024.

\bibitem[Sun et~al.(2024)Sun, Jiang, Chen, Zhang, Peng, Luo, and Yuan]{sun2024llamagen}
Peize Sun, Yi~Jiang, Shoufa Chen, Shilong Zhang, Bingyue Peng, Ping Luo, and Zehuan Yuan.
\newblock Autoregressive model beats diffusion: {Llama} for scalable image generation.
\newblock \emph{arXiv preprint arXiv:2406.06525}, 2024.

\bibitem[Tian et~al.(2024)Tian, Jiang, Yuan, Peng, and Wang]{tian2024var}
Keyu Tian, Yi~Jiang, Zehuan Yuan, Bingyue Peng, and Liwei Wang.
\newblock Visual autoregressive modeling: Scalable image generation via next-scale prediction.
\newblock \emph{Advances in neural information processing systems}, 37:\penalty0 84839--84865, 2024.

\bibitem[Tian et~al.(2020)Tian, Krishnan, and Isola]{tian2020contrastive}
Yonglong Tian, Dilip Krishnan, and Phillip Isola.
\newblock Contrastive multiview coding.
\newblock In \emph{European conference on computer vision}, pp.\  776--794. Springer, 2020.

\bibitem[Touvron et~al.(2023)Touvron, Lavril, Izacard, Martinet, Lachaux, Lacroix, Rozière, Goyal, Hambro, Azhar, Rodriguez, Joulin, Grave, and Lample]{touvron2023llama}
Hugo Touvron, Thibaut Lavril, Gautier Izacard, Xavier Martinet, Marie-Anne Lachaux, Timothée Lacroix, Baptiste Rozière, Naman Goyal, Eric Hambro, Faisal Azhar, Aurelien Rodriguez, Armand Joulin, Edouard Grave, and Guillaume Lample.
\newblock {LLaMA}: Open and efficient foundation language models, 2023.
\newblock URL \url{https://arxiv.org/abs/2302.13971}.

\bibitem[Uria et~al.(2014)Uria, Murray, and Larochelle]{uria2014deep}
Benigno Uria, Iain Murray, and Hugo Larochelle.
\newblock A deep and tractable density estimator.
\newblock In \emph{International Conference on Machine Learning}, pp.\  467--475. PMLR, 2014.

\bibitem[Van Den~Oord et~al.(2016{\natexlab{a}})Van Den~Oord, Dieleman, Zen, Simonyan, Vinyals, Graves, Kalchbrenner, Senior, Kavukcuoglu, et~al.]{vandenoord2016wavenet}
Aaron Van Den~Oord, Sander Dieleman, Heiga Zen, Karen Simonyan, Oriol Vinyals, Alex Graves, Nal Kalchbrenner, Andrew Senior, Koray Kavukcuoglu, et~al.
\newblock {WaveNet}: A generative model for raw audio.
\newblock \emph{arXiv preprint arXiv:1609.03499}, 12\penalty0 (1), 2016{\natexlab{a}}.

\bibitem[Van Den~Oord et~al.(2016{\natexlab{b}})Van Den~Oord, Kalchbrenner, and Kavukcuoglu]{vandenoord2016pixelrnn}
A{\"a}ron Van Den~Oord, Nal Kalchbrenner, and Koray Kavukcuoglu.
\newblock Pixel recurrent neural networks.
\newblock In \emph{International conference on machine learning}, pp.\  1747--1756. PMLR, 2016{\natexlab{b}}.

\bibitem[Vinyals et~al.(2015)Vinyals, Bengio, and Kudlur]{vinyals2015order}
Oriol Vinyals, Samy Bengio, and Manjunath Kudlur.
\newblock Order matters: Sequence to sequence for sets.
\newblock \emph{arXiv preprint arXiv:1511.06391}, 2015.

\bibitem[Von~R{\"u}tte et~al.(2026)Von~R{\"u}tte, Fluri, Pooladzandi, Sch{\"o}lkopf, Hofmann, and Orvieto]{vonrutte2025scaling}
Dimitri Von~R{\"u}tte, Janis Fluri, Omead Pooladzandi, Bernhard Sch{\"o}lkopf, Thomas Hofmann, and Antonio Orvieto.
\newblock Scaling behavior of discrete diffusion language models.
\newblock In \emph{International Conference on Learning Representations}, volume 2026, pp.\  36638--36663, 2026.

\bibitem[Wang et~al.(2026)Wang, Zhang, Zhang, Chen, Ma, and Qu]{wang2026breaking}
Peng Wang, Huijie Zhang, Zekai Zhang, Siyi Chen, Yi~Ma, and Qing Qu.
\newblock Breaking the curse of dimensionality: Diffusion models efficiently learn low-dimensional distributions.
\newblock \emph{Journal of Machine Learning Research}, 27\penalty0 (179):\penalty0 1--50, 2026.

\bibitem[Wu et~al.(2023)Wu, Fan, Liu, Zheng, Gong, Jiao, Li, Guo, Duan, Chen, et~al.]{wu2023ardiffusion}
Tong Wu, Zhihao Fan, Xiao Liu, Hai-Tao Zheng, Yeyun Gong, Jian Jiao, Juntao Li, Jian Guo, Nan Duan, Weizhu Chen, et~al.
\newblock {AR-Diffusion}: Auto-regressive diffusion model for text generation.
\newblock \emph{Advances in Neural Information Processing Systems}, 36:\penalty0 39957--39974, 2023.

\bibitem[Xue et~al.(2026)Xue, Xie, Hu, Feng, Sun, Kawaguchi, Li, and Ma]{xue2026any}
Shuchen Xue, Tianyu Xie, Tianyang Hu, Zijin Feng, Jiacheng Sun, Kenji Kawaguchi, Zhenguo Li, and Zhi-Ming Ma.
\newblock Any-order {GPT} as masked diffusion model: Decoupling formulation and architecture.
\newblock In \emph{International Conference on Machine Learning}, pp.\  143299--143319. PMLR, 2026.

\bibitem[Yang et~al.(2019)Yang, Dai, Yang, Carbonell, Salakhutdinov, and Le]{yang2019xlnet}
Zhilin Yang, Zihang Dai, Yiming Yang, Jaime Carbonell, Russ~R Salakhutdinov, and Quoc~V Le.
\newblock {XLNet}: Generalized autoregressive pretraining for language understanding.
\newblock \emph{Advances in neural information processing systems}, 32, 2019.

\bibitem[Ye et~al.(2025)Ye, Gao, Gong, Zheng, Jiang, Li, and Kong]{ye2024beyond}
Jiacheng Ye, Jiahui Gao, Shansan Gong, Lin Zheng, Xin Jiang, Zhenguo Li, and Lingpeng Kong.
\newblock Beyond autoregression: Discrete diffusion for complex reasoning and planning.
\newblock In \emph{International Conference on Learning Representations}, volume 2025, pp.\  77875--77898, 2025.

\bibitem[Yu et~al.(2025)Yu, He, Deng, Shen, and Chen]{yu2025randomized}
Qihang Yu, Ju~He, Xueqing Deng, Xiaohui Shen, and Liang-Chieh Chen.
\newblock Randomized autoregressive visual generation.
\newblock In \emph{2025 IEEE/CVF International Conference on Computer Vision (ICCV)}, pp.\  18431--18441. IEEE, 2025.

\bibitem[Zhang et~al.(2024)Zhang, Zhou, Lu, Guo, Wang, Shen, and Qu]{zhang2024emergence}
Huijie Zhang, Jinfan Zhou, Yifu Lu, Minzhe Guo, Peng Wang, Liyue Shen, and Qing Qu.
\newblock The emergence of reproducibility and consistency in diffusion models.
\newblock In \emph{Forty-first international conference on machine learning}, 2024.

\bibitem[Zhang et~al.(2026{\natexlab{a}})Zhang, Yu, Brekelmans, Tang, Asif, and Steeg]{zhang2026genorder}
Shaorong Zhang, Longxuan Yu, Rob Brekelmans, Luhan Tang, Salman Asif, and Greg~Ver Steeg.
\newblock Generation order and parallel decoding in masked diffusion models: An information-theoretic perspective.
\newblock \emph{arXiv preprint arXiv:2602.00286}, 2026{\natexlab{a}}.

\bibitem[Zhang et~al.(2026{\natexlab{b}})Zhang, Li, Li, Shi, Wu, Tao, and Qu]{zhang2026generalization}
Zekai Zhang, Xiao Li, Xiang Li, Lianghe Shi, Meng Wu, Molei Tao, and Qing Qu.
\newblock Generalization of diffusion models arises with a balanced representation space.
\newblock In \emph{International Conference on Learning Representations}, volume 2026, pp.\  101444--101475, 2026{\natexlab{b}}.

\bibitem[Zhang et~al.(2026{\natexlab{c}})Zhang, Tian, He, Zhang, Zhao, Qu, and Fu]{zhang2026scaling}
Zekai Zhang, Yunjie Tian, Yanjin He, Xiaoyan Zhang, Dongdi Zhao, Qing Qu, and Di~Fu.
\newblock Scaling and distilling text embeddings for better diffusibility.
\newblock \emph{arXiv preprint arXiv:2610.01016}, 2026{\natexlab{c}}.

\bibitem[Zheng et~al.(2025)Zheng, Chen, Mao, Liu, Zhu, and Zhang]{zheng2025masked}
Kaiwen Zheng, Yongxin Chen, Hanzi Mao, Ming-Yu Liu, Jun Zhu, and Qinsheng Zhang.
\newblock Masked diffusion models are secretly time-agnostic masked models and exploit inaccurate categorical sampling.
\newblock In \emph{International Conference on Learning Representations}, volume 2025, pp.\  63186--63227, 2025.

\end{thebibliography}
